\documentclass[10pt,letterpaper]{article}
\usepackage[margin=1in,footskip=0.5in]{geometry}

\usepackage{amsmath,amssymb}

\usepackage{changepage}

\usepackage{textcomp,marvosym}

\usepackage{cite}

\usepackage{nameref,hyperref}

\usepackage[nopatch=eqnum]{microtype}
\DisableLigatures[f]{encoding = *, family = * }

\usepackage[table]{xcolor}

\usepackage{array}

\newcolumntype{+}{!{\vrule width 2pt}}

\newlength\savedwidth

\usepackage{setspace}
\raggedright
\usepackage[aboveskip=1pt,labelfont=bf,labelsep=period,justification=raggedright,singlelinecheck=off]{caption}

\makeatletter
\renewcommand{\@biblabel}[1]{\quad#1.}
\makeatother

\usepackage{lastpage,fancyhdr,graphicx}
\usepackage{epstopdf}
\usepackage{booktabs}
\usepackage{adjustbox}
\hypersetup{hidelinks}

\newcommand{\res}[2]{\ifcsname res@#1@#2\endcsname\csname res@#1@#2\endcsname\else\textbf{??}\fi}
\providecommand{\bestmodel}{\textbf{BEST}}
\providecommand{\worstmodel}{\textbf{WORST}}
\providecommand{\res}[2]{\csname res@#1@#2\endcsname}
\expandafter\def\csname res@data@n_images\endcsname{9{,}548}
\expandafter\def\csname res@data@n_classes\endcsname{5}
\expandafter\def\csname res@data@n_groups\endcsname{323}
\expandafter\def\csname res@data@n_test_images\endcsname{45}
\expandafter\def\csname res@data@n_dev_images\endcsname{296}
\expandafter\def\csname res@data@n_test_images_with_copies\endcsname{1{,}260}
\expandafter\def\csname res@data@n_dev_images_with_copies\endcsname{8{,}288}
\expandafter\def\csname res@data@n_folds\endcsname{5}
\expandafter\def\csname res@data@mc_samples\endcsname{30}
\expandafter\def\csname res@data@n_multi_image_groups\endcsname{323}
\expandafter\def\csname res@data@images_in_multi_image_groups\endcsname{9{,}548}
\expandafter\def\csname res@data@max_group_size\endcsname{140}
\expandafter\def\csname res@data@links_from_filenames\endcsname{9{,}207}
\expandafter\def\csname res@data@links_from_hashes\endcsname{18}
\expandafter\def\csname res@data@links_from_flips_rotations\endcsname{12}
\expandafter\def\csname res@data@border_cropped_images\endcsname{358}
\expandafter\def\csname res@data@groups_with_conflicting_labels\endcsname{1}
\expandafter\def\csname res@data@original_images\endcsname{341}
\expandafter\def\csname res@data@augmented_copies\endcsname{9{,}207}
\expandafter\def\csname res@data@augmentation_families\endcsname{341}
\expandafter\def\csname res@data@hash_threshold_bits\endcsname{8}
\expandafter\def\csname res@ResNet50@test_accuracy\endcsname{86.7}
\expandafter\def\csname res@ResNet50@test_balanced_accuracy\endcsname{84.7}
\expandafter\def\csname res@ResNet50@test_f1_macro\endcsname{84.3}
\expandafter\def\csname res@ResNet50@test_auc_macro_ovr\endcsname{97.6}
\expandafter\def\csname res@ResNet50@test_mcc\endcsname{0.827}
\expandafter\def\csname res@ResNet50@test_kappa\endcsname{0.824}
\expandafter\def\csname res@ResNet50@test_accuracy_ci\endcsname{75.6--95.6}
\expandafter\def\csname res@ResNet50@test_f1_macro_ci\endcsname{64.1--95.3}
\expandafter\def\csname res@ResNet50@test_balanced_accuracy_ci\endcsname{68.9--96.4}
\expandafter\def\csname res@ResNet50@test_mcc_ci\endcsname{0.692--0.942}
\expandafter\def\csname res@ResNet50@ece_det\endcsname{14.5}
\expandafter\def\csname res@ResNet50@ece_mc\endcsname{9.4}
\expandafter\def\csname res@ResNet50@err_auroc_softmax_entropy\endcsname{0.791}
\expandafter\def\csname res@ResNet50@err_auroc_mc_entropy\endcsname{0.861}
\expandafter\def\csname res@ResNet50@err_auroc_mutual_info\endcsname{0.816}
\expandafter\def\csname res@ResNet50@acc_refer_0\endcsname{84.4}
\expandafter\def\csname res@ResNet50@acc_refer_det_0\endcsname{86.7}
\expandafter\def\csname res@ResNet50@acc_refer_5\endcsname{86.0}
\expandafter\def\csname res@ResNet50@acc_refer_det_5\endcsname{88.4}
\expandafter\def\csname res@ResNet50@acc_refer_10\endcsname{92.5}
\expandafter\def\csname res@ResNet50@acc_refer_det_10\endcsname{90.0}
\expandafter\def\csname res@ResNet50@acc_refer_20\endcsname{91.7}
\expandafter\def\csname res@ResNet50@acc_refer_det_20\endcsname{91.7}
\expandafter\def\csname res@ResNet50@acc_refer_30\endcsname{93.5}
\expandafter\def\csname res@ResNet50@acc_refer_det_30\endcsname{93.5}
\expandafter\def\csname res@ResNet50@accuracy_mc\endcsname{84.4}
\expandafter\def\csname res@ResNet50@ece_det_ci\endcsname{7.1--24.1}
\expandafter\def\csname res@ResNet50@ece_mc_ci\endcsname{5.4--20.3}
\expandafter\def\csname res@ResNet50@nll_det\endcsname{0.598}
\expandafter\def\csname res@ResNet50@nll_det_ci\endcsname{0.160--1.194}
\expandafter\def\csname res@ResNet50@nll_mc\endcsname{0.439}
\expandafter\def\csname res@ResNet50@nll_mc_ci\endcsname{0.167--0.794}
\expandafter\def\csname res@ResNet50@brier_det\endcsname{0.231}
\expandafter\def\csname res@ResNet50@brier_det_ci\endcsname{0.087--0.407}
\expandafter\def\csname res@ResNet50@brier_mc\endcsname{0.220}
\expandafter\def\csname res@ResNet50@brier_mc_ci\endcsname{0.092--0.382}
\expandafter\def\csname res@ResNet50@err_auroc_softmax_entropy_ci\endcsname{0.581--0.951}
\expandafter\def\csname res@ResNet50@err_auroc_mc_entropy_ci\endcsname{0.710--0.980}
\expandafter\def\csname res@ResNet50@err_auroc_mutual_info_ci\endcsname{0.665--0.939}
\expandafter\def\csname res@ResNet50@cv_accuracy\endcsname{87.2}
\expandafter\def\csname res@ResNet50@cv_accuracy_sd\endcsname{2.7}
\expandafter\def\csname res@ResNet50@cv_f1_macro\endcsname{85.4}
\expandafter\def\csname res@ResNet50@cv_f1_macro_sd\endcsname{4.4}
\expandafter\def\csname res@ResNet50@cv_balanced_accuracy\endcsname{85.7}
\expandafter\def\csname res@ResNet50@cv_balanced_accuracy_sd\endcsname{4.7}
\expandafter\def\csname res@ResNet50@params_trainable\endcsname{1{,}182{,}725}
\expandafter\def\csname res@ResNet50@params_total_m\endcsname{24.77}
\expandafter\def\csname res@ResNet50@ms_batched\endcsname{2.1}
\expandafter\def\csname res@EfficientNetB0@test_accuracy\endcsname{88.9}
\expandafter\def\csname res@EfficientNetB0@test_balanced_accuracy\endcsname{86.0}
\expandafter\def\csname res@EfficientNetB0@test_f1_macro\endcsname{84.3}
\expandafter\def\csname res@EfficientNetB0@test_auc_macro_ovr\endcsname{98.2}
\expandafter\def\csname res@EfficientNetB0@test_mcc\endcsname{0.857}
\expandafter\def\csname res@EfficientNetB0@test_kappa\endcsname{0.853}
\expandafter\def\csname res@EfficientNetB0@test_accuracy_ci\endcsname{77.8--97.8}
\expandafter\def\csname res@EfficientNetB0@test_f1_macro_ci\endcsname{65.9--96.1}
\expandafter\def\csname res@EfficientNetB0@test_balanced_accuracy_ci\endcsname{70.5--97.0}
\expandafter\def\csname res@EfficientNetB0@test_mcc_ci\endcsname{0.736--0.969}
\expandafter\def\csname res@EfficientNetB0@ece_det\endcsname{8.2}
\expandafter\def\csname res@EfficientNetB0@ece_mc\endcsname{6.0}
\expandafter\def\csname res@EfficientNetB0@err_auroc_softmax_entropy\endcsname{0.780}
\expandafter\def\csname res@EfficientNetB0@err_auroc_mc_entropy\endcsname{0.791}
\expandafter\def\csname res@EfficientNetB0@err_auroc_mutual_info\endcsname{0.795}
\expandafter\def\csname res@EfficientNetB0@acc_refer_0\endcsname{86.7}
\expandafter\def\csname res@EfficientNetB0@acc_refer_det_0\endcsname{88.9}
\expandafter\def\csname res@EfficientNetB0@acc_refer_5\endcsname{86.0}
\expandafter\def\csname res@EfficientNetB0@acc_refer_det_5\endcsname{88.4}
\expandafter\def\csname res@EfficientNetB0@acc_refer_10\endcsname{87.5}
\expandafter\def\csname res@EfficientNetB0@acc_refer_det_10\endcsname{90.0}
\expandafter\def\csname res@EfficientNetB0@acc_refer_20\endcsname{88.9}
\expandafter\def\csname res@EfficientNetB0@acc_refer_det_20\endcsname{91.7}
\expandafter\def\csname res@EfficientNetB0@acc_refer_30\endcsname{93.5}
\expandafter\def\csname res@EfficientNetB0@acc_refer_det_30\endcsname{96.8}
\expandafter\def\csname res@EfficientNetB0@accuracy_mc\endcsname{86.7}
\expandafter\def\csname res@EfficientNetB0@ece_det_ci\endcsname{5.1--18.5}
\expandafter\def\csname res@EfficientNetB0@ece_mc_ci\endcsname{5.7--18.1}
\expandafter\def\csname res@EfficientNetB0@nll_det\endcsname{0.466}
\expandafter\def\csname res@EfficientNetB0@nll_det_ci\endcsname{0.211--0.803}
\expandafter\def\csname res@EfficientNetB0@nll_mc\endcsname{0.454}
\expandafter\def\csname res@EfficientNetB0@nll_mc_ci\endcsname{0.231--0.747}
\expandafter\def\csname res@EfficientNetB0@brier_det\endcsname{0.226}
\expandafter\def\csname res@EfficientNetB0@brier_det_ci\endcsname{0.104--0.384}
\expandafter\def\csname res@EfficientNetB0@brier_mc\endcsname{0.228}
\expandafter\def\csname res@EfficientNetB0@brier_mc_ci\endcsname{0.112--0.376}
\expandafter\def\csname res@EfficientNetB0@err_auroc_softmax_entropy_ci\endcsname{0.628--0.909}
\expandafter\def\csname res@EfficientNetB0@err_auroc_mc_entropy_ci\endcsname{0.643--0.913}
\expandafter\def\csname res@EfficientNetB0@err_auroc_mutual_info_ci\endcsname{0.628--0.940}
\expandafter\def\csname res@EfficientNetB0@cv_accuracy\endcsname{84.4}
\expandafter\def\csname res@EfficientNetB0@cv_accuracy_sd\endcsname{3.2}
\expandafter\def\csname res@EfficientNetB0@cv_f1_macro\endcsname{84.0}
\expandafter\def\csname res@EfficientNetB0@cv_f1_macro_sd\endcsname{2.9}
\expandafter\def\csname res@EfficientNetB0@cv_balanced_accuracy\endcsname{85.0}
\expandafter\def\csname res@EfficientNetB0@cv_balanced_accuracy_sd\endcsname{3.3}
\expandafter\def\csname res@EfficientNetB0@params_trainable\endcsname{659{,}461}
\expandafter\def\csname res@EfficientNetB0@params_total_m\endcsname{4.71}
\expandafter\def\csname res@EfficientNetB0@ms_batched\endcsname{1.5}
\expandafter\def\csname res@DenseNet121@test_accuracy\endcsname{84.4}
\expandafter\def\csname res@DenseNet121@test_balanced_accuracy\endcsname{88.3}
\expandafter\def\csname res@DenseNet121@test_f1_macro\endcsname{86.2}
\expandafter\def\csname res@DenseNet121@test_auc_macro_ovr\endcsname{97.1}
\expandafter\def\csname res@DenseNet121@test_mcc\endcsname{0.800}
\expandafter\def\csname res@DenseNet121@test_kappa\endcsname{0.795}
\expandafter\def\csname res@DenseNet121@test_accuracy_ci\endcsname{73.3--93.3}
\expandafter\def\csname res@DenseNet121@test_f1_macro_ci\endcsname{66.6--94.5}
\expandafter\def\csname res@DenseNet121@test_balanced_accuracy_ci\endcsname{79.5--95.6}
\expandafter\def\csname res@DenseNet121@test_mcc_ci\endcsname{0.649--0.916}
\expandafter\def\csname res@DenseNet121@ece_det\endcsname{14.5}
\expandafter\def\csname res@DenseNet121@ece_mc\endcsname{10.2}
\expandafter\def\csname res@DenseNet121@err_auroc_softmax_entropy\endcsname{0.801}
\expandafter\def\csname res@DenseNet121@err_auroc_mc_entropy\endcsname{0.805}
\expandafter\def\csname res@DenseNet121@err_auroc_mutual_info\endcsname{0.812}
\expandafter\def\csname res@DenseNet121@acc_refer_0\endcsname{84.4}
\expandafter\def\csname res@DenseNet121@acc_refer_det_0\endcsname{84.4}
\expandafter\def\csname res@DenseNet121@acc_refer_5\endcsname{83.7}
\expandafter\def\csname res@DenseNet121@acc_refer_det_5\endcsname{83.7}
\expandafter\def\csname res@DenseNet121@acc_refer_10\endcsname{85.0}
\expandafter\def\csname res@DenseNet121@acc_refer_det_10\endcsname{82.5}
\expandafter\def\csname res@DenseNet121@acc_refer_20\endcsname{88.9}
\expandafter\def\csname res@DenseNet121@acc_refer_det_20\endcsname{88.9}
\expandafter\def\csname res@DenseNet121@acc_refer_30\endcsname{93.5}
\expandafter\def\csname res@DenseNet121@acc_refer_det_30\endcsname{96.8}
\expandafter\def\csname res@DenseNet121@accuracy_mc\endcsname{84.4}
\expandafter\def\csname res@DenseNet121@ece_det_ci\endcsname{8.7--26.2}
\expandafter\def\csname res@DenseNet121@ece_mc_ci\endcsname{6.1--22.4}
\expandafter\def\csname res@DenseNet121@nll_det\endcsname{0.508}
\expandafter\def\csname res@DenseNet121@nll_det_ci\endcsname{0.223--0.861}
\expandafter\def\csname res@DenseNet121@nll_mc\endcsname{0.453}
\expandafter\def\csname res@DenseNet121@nll_mc_ci\endcsname{0.231--0.734}
\expandafter\def\csname res@DenseNet121@brier_det\endcsname{0.268}
\expandafter\def\csname res@DenseNet121@brier_det_ci\endcsname{0.120--0.447}
\expandafter\def\csname res@DenseNet121@brier_mc\endcsname{0.249}
\expandafter\def\csname res@DenseNet121@brier_mc_ci\endcsname{0.119--0.406}
\expandafter\def\csname res@DenseNet121@err_auroc_softmax_entropy_ci\endcsname{0.668--0.915}
\expandafter\def\csname res@DenseNet121@err_auroc_mc_entropy_ci\endcsname{0.673--0.922}
\expandafter\def\csname res@DenseNet121@err_auroc_mutual_info_ci\endcsname{0.658--0.940}
\expandafter\def\csname res@DenseNet121@cv_accuracy\endcsname{84.1}
\expandafter\def\csname res@DenseNet121@cv_accuracy_sd\endcsname{2.8}
\expandafter\def\csname res@DenseNet121@cv_f1_macro\endcsname{82.1}
\expandafter\def\csname res@DenseNet121@cv_f1_macro_sd\endcsname{4.6}
\expandafter\def\csname res@DenseNet121@cv_balanced_accuracy\endcsname{83.8}
\expandafter\def\csname res@DenseNet121@cv_balanced_accuracy_sd\endcsname{4.2}
\expandafter\def\csname res@DenseNet121@params_trainable\endcsname{657{,}413}
\expandafter\def\csname res@DenseNet121@params_total_m\endcsname{7.69}
\expandafter\def\csname res@DenseNet121@ms_batched\endcsname{2.2}
\expandafter\def\csname res@VGG16@test_accuracy\endcsname{80.0}
\expandafter\def\csname res@VGG16@test_balanced_accuracy\endcsname{85.3}
\expandafter\def\csname res@VGG16@test_f1_macro\endcsname{78.7}
\expandafter\def\csname res@VGG16@test_auc_macro_ovr\endcsname{98.1}
\expandafter\def\csname res@VGG16@test_mcc\endcsname{0.751}
\expandafter\def\csname res@VGG16@test_kappa\endcsname{0.741}
\expandafter\def\csname res@VGG16@test_accuracy_ci\endcsname{66.7--91.1}
\expandafter\def\csname res@VGG16@test_f1_macro_ci\endcsname{61.0--90.3}
\expandafter\def\csname res@VGG16@test_balanced_accuracy_ci\endcsname{76.7--93.0}
\expandafter\def\csname res@VGG16@test_mcc_ci\endcsname{0.602--0.888}
\expandafter\def\csname res@VGG16@ece_det\endcsname{8.3}
\expandafter\def\csname res@VGG16@ece_mc\endcsname{14.8}
\expandafter\def\csname res@VGG16@err_auroc_softmax_entropy\endcsname{0.944}
\expandafter\def\csname res@VGG16@err_auroc_mc_entropy\endcsname{0.943}
\expandafter\def\csname res@VGG16@err_auroc_mutual_info\endcsname{0.919}
\expandafter\def\csname res@VGG16@acc_refer_0\endcsname{82.2}
\expandafter\def\csname res@VGG16@acc_refer_det_0\endcsname{80.0}
\expandafter\def\csname res@VGG16@acc_refer_5\endcsname{86.0}
\expandafter\def\csname res@VGG16@acc_refer_det_5\endcsname{83.7}
\expandafter\def\csname res@VGG16@acc_refer_10\endcsname{92.5}
\expandafter\def\csname res@VGG16@acc_refer_det_10\endcsname{90.0}
\expandafter\def\csname res@VGG16@acc_refer_20\endcsname{94.4}
\expandafter\def\csname res@VGG16@acc_refer_det_20\endcsname{94.4}
\expandafter\def\csname res@VGG16@acc_refer_30\endcsname{96.8}
\expandafter\def\csname res@VGG16@acc_refer_det_30\endcsname{96.8}
\expandafter\def\csname res@VGG16@accuracy_mc\endcsname{82.2}
\expandafter\def\csname res@VGG16@ece_det_ci\endcsname{5.7--19.0}
\expandafter\def\csname res@VGG16@ece_mc_ci\endcsname{9.5--22.6}
\expandafter\def\csname res@VGG16@nll_det\endcsname{0.459}
\expandafter\def\csname res@VGG16@nll_det_ci\endcsname{0.194--0.786}
\expandafter\def\csname res@VGG16@nll_mc\endcsname{0.411}
\expandafter\def\csname res@VGG16@nll_mc_ci\endcsname{0.213--0.659}
\expandafter\def\csname res@VGG16@brier_det\endcsname{0.229}
\expandafter\def\csname res@VGG16@brier_det_ci\endcsname{0.106--0.375}
\expandafter\def\csname res@VGG16@brier_mc\endcsname{0.221}
\expandafter\def\csname res@VGG16@brier_mc_ci\endcsname{0.109--0.357}
\expandafter\def\csname res@VGG16@err_auroc_softmax_entropy_ci\endcsname{0.850--1.000}
\expandafter\def\csname res@VGG16@err_auroc_mc_entropy_ci\endcsname{0.835--1.000}
\expandafter\def\csname res@VGG16@err_auroc_mutual_info_ci\endcsname{0.811--0.991}
\expandafter\def\csname res@VGG16@cv_accuracy\endcsname{82.1}
\expandafter\def\csname res@VGG16@cv_accuracy_sd\endcsname{1.8}
\expandafter\def\csname res@VGG16@cv_f1_macro\endcsname{81.1}
\expandafter\def\csname res@VGG16@cv_f1_macro_sd\endcsname{2.7}
\expandafter\def\csname res@VGG16@cv_balanced_accuracy\endcsname{81.9}
\expandafter\def\csname res@VGG16@cv_balanced_accuracy_sd\endcsname{3.1}
\expandafter\def\csname res@VGG16@params_trainable\endcsname{395{,}269}
\expandafter\def\csname res@VGG16@params_total_m\endcsname{15.11}
\expandafter\def\csname res@VGG16@ms_batched\endcsname{2.0}
\expandafter\def\csname res@MobileNetV2@test_accuracy\endcsname{80.0}
\expandafter\def\csname res@MobileNetV2@test_balanced_accuracy\endcsname{80.0}
\expandafter\def\csname res@MobileNetV2@test_f1_macro\endcsname{78.8}
\expandafter\def\csname res@MobileNetV2@test_auc_macro_ovr\endcsname{94.8}
\expandafter\def\csname res@MobileNetV2@test_mcc\endcsname{0.748}
\expandafter\def\csname res@MobileNetV2@test_kappa\endcsname{0.737}
\expandafter\def\csname res@MobileNetV2@test_accuracy_ci\endcsname{68.8--91.1}
\expandafter\def\csname res@MobileNetV2@test_f1_macro_ci\endcsname{56.3--90.4}
\expandafter\def\csname res@MobileNetV2@test_balanced_accuracy_ci\endcsname{63.8--92.1}
\expandafter\def\csname res@MobileNetV2@test_mcc_ci\endcsname{0.601--0.880}
\expandafter\def\csname res@MobileNetV2@ece_det\endcsname{21.1}
\expandafter\def\csname res@MobileNetV2@ece_mc\endcsname{18.1}
\expandafter\def\csname res@MobileNetV2@err_auroc_softmax_entropy\endcsname{0.657}
\expandafter\def\csname res@MobileNetV2@err_auroc_mc_entropy\endcsname{0.648}
\expandafter\def\csname res@MobileNetV2@err_auroc_mutual_info\endcsname{0.688}
\expandafter\def\csname res@MobileNetV2@acc_refer_0\endcsname{80.0}
\expandafter\def\csname res@MobileNetV2@acc_refer_det_0\endcsname{80.0}
\expandafter\def\csname res@MobileNetV2@acc_refer_5\endcsname{79.1}
\expandafter\def\csname res@MobileNetV2@acc_refer_det_5\endcsname{79.1}
\expandafter\def\csname res@MobileNetV2@acc_refer_10\endcsname{77.5}
\expandafter\def\csname res@MobileNetV2@acc_refer_det_10\endcsname{80.0}
\expandafter\def\csname res@MobileNetV2@acc_refer_20\endcsname{77.8}
\expandafter\def\csname res@MobileNetV2@acc_refer_det_20\endcsname{77.8}
\expandafter\def\csname res@MobileNetV2@acc_refer_30\endcsname{80.6}
\expandafter\def\csname res@MobileNetV2@acc_refer_det_30\endcsname{80.6}
\expandafter\def\csname res@MobileNetV2@accuracy_mc\endcsname{80.0}
\expandafter\def\csname res@MobileNetV2@ece_det_ci\endcsname{13.3--32.7}
\expandafter\def\csname res@MobileNetV2@ece_mc_ci\endcsname{12.8--30.9}
\expandafter\def\csname res@MobileNetV2@nll_det\endcsname{0.751}
\expandafter\def\csname res@MobileNetV2@nll_det_ci\endcsname{0.408--1.195}
\expandafter\def\csname res@MobileNetV2@nll_mc\endcsname{0.712}
\expandafter\def\csname res@MobileNetV2@nll_mc_ci\endcsname{0.403--1.111}
\expandafter\def\csname res@MobileNetV2@brier_det\endcsname{0.364}
\expandafter\def\csname res@MobileNetV2@brier_det_ci\endcsname{0.200--0.564}
\expandafter\def\csname res@MobileNetV2@brier_mc\endcsname{0.359}
\expandafter\def\csname res@MobileNetV2@brier_mc_ci\endcsname{0.202--0.552}
\expandafter\def\csname res@MobileNetV2@err_auroc_softmax_entropy_ci\endcsname{0.494--0.814}
\expandafter\def\csname res@MobileNetV2@err_auroc_mc_entropy_ci\endcsname{0.484--0.803}
\expandafter\def\csname res@MobileNetV2@err_auroc_mutual_info_ci\endcsname{0.528--0.833}
\expandafter\def\csname res@MobileNetV2@cv_accuracy\endcsname{82.5}
\expandafter\def\csname res@MobileNetV2@cv_accuracy_sd\endcsname{5.8}
\expandafter\def\csname res@MobileNetV2@cv_f1_macro\endcsname{80.6}
\expandafter\def\csname res@MobileNetV2@cv_f1_macro_sd\endcsname{6.3}
\expandafter\def\csname res@MobileNetV2@cv_balanced_accuracy\endcsname{80.4}
\expandafter\def\csname res@MobileNetV2@cv_balanced_accuracy_sd\endcsname{5.7}
\expandafter\def\csname res@MobileNetV2@params_trainable\endcsname{658{,}437}
\expandafter\def\csname res@MobileNetV2@params_total_m\endcsname{2.92}
\expandafter\def\csname res@MobileNetV2@ms_batched\endcsname{1.3}
\expandafter\def\csname res@CustomCNN@test_accuracy\endcsname{86.7}
\expandafter\def\csname res@CustomCNN@test_balanced_accuracy\endcsname{88.7}
\expandafter\def\csname res@CustomCNN@test_f1_macro\endcsname{85.1}
\expandafter\def\csname res@CustomCNN@test_auc_macro_ovr\endcsname{95.2}
\expandafter\def\csname res@CustomCNN@test_mcc\endcsname{0.833}
\expandafter\def\csname res@CustomCNN@test_kappa\endcsname{0.823}
\expandafter\def\csname res@CustomCNN@test_accuracy_ci\endcsname{75.6--95.6}
\expandafter\def\csname res@CustomCNN@test_f1_macro_ci\endcsname{67.4--95.2}
\expandafter\def\csname res@CustomCNN@test_balanced_accuracy_ci\endcsname{81.6--95.6}
\expandafter\def\csname res@CustomCNN@test_mcc_ci\endcsname{0.715--0.943}
\expandafter\def\csname res@CustomCNN@ece_det\endcsname{14.9}
\expandafter\def\csname res@CustomCNN@ece_mc\endcsname{11.5}
\expandafter\def\csname res@CustomCNN@err_auroc_softmax_entropy\endcsname{0.701}
\expandafter\def\csname res@CustomCNN@err_auroc_mc_entropy\endcsname{0.697}
\expandafter\def\csname res@CustomCNN@err_auroc_mutual_info\endcsname{0.675}
\expandafter\def\csname res@CustomCNN@acc_refer_0\endcsname{86.7}
\expandafter\def\csname res@CustomCNN@acc_refer_det_0\endcsname{86.7}
\expandafter\def\csname res@CustomCNN@acc_refer_5\endcsname{88.4}
\expandafter\def\csname res@CustomCNN@acc_refer_det_5\endcsname{88.4}
\expandafter\def\csname res@CustomCNN@acc_refer_10\endcsname{90.0}
\expandafter\def\csname res@CustomCNN@acc_refer_det_10\endcsname{90.0}
\expandafter\def\csname res@CustomCNN@acc_refer_20\endcsname{91.7}
\expandafter\def\csname res@CustomCNN@acc_refer_det_20\endcsname{91.7}
\expandafter\def\csname res@CustomCNN@acc_refer_30\endcsname{90.3}
\expandafter\def\csname res@CustomCNN@acc_refer_det_30\endcsname{93.5}
\expandafter\def\csname res@CustomCNN@accuracy_mc\endcsname{86.7}
\expandafter\def\csname res@CustomCNN@ece_det_ci\endcsname{10.6--25.6}
\expandafter\def\csname res@CustomCNN@ece_mc_ci\endcsname{9.4--23.5}
\expandafter\def\csname res@CustomCNN@nll_det\endcsname{0.529}
\expandafter\def\csname res@CustomCNN@nll_det_ci\endcsname{0.270--0.852}
\expandafter\def\csname res@CustomCNN@nll_mc\endcsname{0.526}
\expandafter\def\csname res@CustomCNN@nll_mc_ci\endcsname{0.272--0.845}
\expandafter\def\csname res@CustomCNN@brier_det\endcsname{0.249}
\expandafter\def\csname res@CustomCNN@brier_det_ci\endcsname{0.124--0.396}
\expandafter\def\csname res@CustomCNN@brier_mc\endcsname{0.250}
\expandafter\def\csname res@CustomCNN@brier_mc_ci\endcsname{0.126--0.395}
\expandafter\def\csname res@CustomCNN@err_auroc_softmax_entropy_ci\endcsname{0.405--0.939}
\expandafter\def\csname res@CustomCNN@err_auroc_mc_entropy_ci\endcsname{0.405--0.939}
\expandafter\def\csname res@CustomCNN@err_auroc_mutual_info_ci\endcsname{0.430--0.886}
\expandafter\def\csname res@CustomCNN@cv_accuracy\endcsname{81.4}
\expandafter\def\csname res@CustomCNN@cv_accuracy_sd\endcsname{2.6}
\expandafter\def\csname res@CustomCNN@cv_f1_macro\endcsname{80.3}
\expandafter\def\csname res@CustomCNN@cv_f1_macro_sd\endcsname{3.8}
\expandafter\def\csname res@CustomCNN@cv_balanced_accuracy\endcsname{81.0}
\expandafter\def\csname res@CustomCNN@cv_balanced_accuracy_sd\endcsname{3.8}
\expandafter\def\csname res@CustomCNN@params_trainable\endcsname{819{,}573}
\expandafter\def\csname res@CustomCNN@params_total_m\endcsname{0.82}
\expandafter\def\csname res@CustomCNN@ms_batched\endcsname{1.0}
\expandafter\def\csname res@Xception@test_accuracy\endcsname{75.6}
\expandafter\def\csname res@Xception@test_balanced_accuracy\endcsname{80.7}
\expandafter\def\csname res@Xception@test_f1_macro\endcsname{77.1}
\expandafter\def\csname res@Xception@test_auc_macro_ovr\endcsname{94.2}
\expandafter\def\csname res@Xception@test_mcc\endcsname{0.690}
\expandafter\def\csname res@Xception@test_kappa\endcsname{0.674}
\expandafter\def\csname res@Xception@test_accuracy_ci\endcsname{62.2--86.7}
\expandafter\def\csname res@Xception@test_f1_macro_ci\endcsname{57.2--86.8}
\expandafter\def\csname res@Xception@test_balanced_accuracy_ci\endcsname{72.9--88.0}
\expandafter\def\csname res@Xception@test_mcc_ci\endcsname{0.516--0.831}
\expandafter\def\csname res@Xception@ece_det\endcsname{13.6}
\expandafter\def\csname res@Xception@ece_mc\endcsname{13.1}
\expandafter\def\csname res@Xception@err_auroc_softmax_entropy\endcsname{0.703}
\expandafter\def\csname res@Xception@err_auroc_mc_entropy\endcsname{0.727}
\expandafter\def\csname res@Xception@err_auroc_mutual_info\endcsname{0.757}
\expandafter\def\csname res@Xception@acc_refer_0\endcsname{75.6}
\expandafter\def\csname res@Xception@acc_refer_det_0\endcsname{75.6}
\expandafter\def\csname res@Xception@acc_refer_5\endcsname{76.7}
\expandafter\def\csname res@Xception@acc_refer_det_5\endcsname{76.7}
\expandafter\def\csname res@Xception@acc_refer_10\endcsname{77.5}
\expandafter\def\csname res@Xception@acc_refer_det_10\endcsname{77.5}
\expandafter\def\csname res@Xception@acc_refer_20\endcsname{75.0}
\expandafter\def\csname res@Xception@acc_refer_det_20\endcsname{75.0}
\expandafter\def\csname res@Xception@acc_refer_30\endcsname{83.9}
\expandafter\def\csname res@Xception@acc_refer_det_30\endcsname{80.6}
\expandafter\def\csname res@Xception@accuracy_mc\endcsname{75.6}
\expandafter\def\csname res@Xception@ece_det_ci\endcsname{10.1--29.3}
\expandafter\def\csname res@Xception@ece_mc_ci\endcsname{9.4--27.3}
\expandafter\def\csname res@Xception@nll_det\endcsname{0.657}
\expandafter\def\csname res@Xception@nll_det_ci\endcsname{0.401--0.959}
\expandafter\def\csname res@Xception@nll_mc\endcsname{0.611}
\expandafter\def\csname res@Xception@nll_mc_ci\endcsname{0.395--0.867}
\expandafter\def\csname res@Xception@brier_det\endcsname{0.385}
\expandafter\def\csname res@Xception@brier_det_ci\endcsname{0.227--0.570}
\expandafter\def\csname res@Xception@brier_mc\endcsname{0.364}
\expandafter\def\csname res@Xception@brier_mc_ci\endcsname{0.222--0.528}
\expandafter\def\csname res@Xception@err_auroc_softmax_entropy_ci\endcsname{0.531--0.846}
\expandafter\def\csname res@Xception@err_auroc_mc_entropy_ci\endcsname{0.568--0.864}
\expandafter\def\csname res@Xception@err_auroc_mutual_info_ci\endcsname{0.608--0.889}
\expandafter\def\csname res@Xception@cv_accuracy\endcsname{83.1}
\expandafter\def\csname res@Xception@cv_accuracy_sd\endcsname{3.5}
\expandafter\def\csname res@Xception@cv_f1_macro\endcsname{80.0}
\expandafter\def\csname res@Xception@cv_f1_macro_sd\endcsname{2.5}
\expandafter\def\csname res@Xception@cv_balanced_accuracy\endcsname{80.1}
\expandafter\def\csname res@Xception@cv_balanced_accuracy_sd\endcsname{2.3}
\expandafter\def\csname res@Xception@params_trainable\endcsname{1{,}052{,}677}
\expandafter\def\csname res@Xception@params_total_m\endcsname{21.92}
\expandafter\def\csname res@Xception@ms_batched\endcsname{2.3}
\expandafter\def\csname res@InceptionV3@test_accuracy\endcsname{75.6}
\expandafter\def\csname res@InceptionV3@test_balanced_accuracy\endcsname{78.7}
\expandafter\def\csname res@InceptionV3@test_f1_macro\endcsname{74.2}
\expandafter\def\csname res@InceptionV3@test_auc_macro_ovr\endcsname{95.7}
\expandafter\def\csname res@InceptionV3@test_mcc\endcsname{0.689}
\expandafter\def\csname res@InceptionV3@test_kappa\endcsname{0.676}
\expandafter\def\csname res@InceptionV3@test_accuracy_ci\endcsname{62.2--86.7}
\expandafter\def\csname res@InceptionV3@test_f1_macro_ci\endcsname{55.0--86.6}
\expandafter\def\csname res@InceptionV3@test_balanced_accuracy_ci\endcsname{66.1--88.7}
\expandafter\def\csname res@InceptionV3@test_mcc_ci\endcsname{0.528--0.831}
\expandafter\def\csname res@InceptionV3@ece_det\endcsname{11.3}
\expandafter\def\csname res@InceptionV3@ece_mc\endcsname{17.4}
\expandafter\def\csname res@InceptionV3@err_auroc_softmax_entropy\endcsname{0.773}
\expandafter\def\csname res@InceptionV3@err_auroc_mc_entropy\endcsname{0.743}
\expandafter\def\csname res@InceptionV3@err_auroc_mutual_info\endcsname{0.695}
\expandafter\def\csname res@InceptionV3@acc_refer_0\endcsname{75.6}
\expandafter\def\csname res@InceptionV3@acc_refer_det_0\endcsname{75.6}
\expandafter\def\csname res@InceptionV3@acc_refer_5\endcsname{76.7}
\expandafter\def\csname res@InceptionV3@acc_refer_det_5\endcsname{76.7}
\expandafter\def\csname res@InceptionV3@acc_refer_10\endcsname{75.0}
\expandafter\def\csname res@InceptionV3@acc_refer_det_10\endcsname{75.0}
\expandafter\def\csname res@InceptionV3@acc_refer_20\endcsname{80.6}
\expandafter\def\csname res@InceptionV3@acc_refer_det_20\endcsname{80.6}
\expandafter\def\csname res@InceptionV3@acc_refer_30\endcsname{83.9}
\expandafter\def\csname res@InceptionV3@acc_refer_det_30\endcsname{83.9}
\expandafter\def\csname res@InceptionV3@accuracy_mc\endcsname{75.6}
\expandafter\def\csname res@InceptionV3@ece_det_ci\endcsname{9.8--26.3}
\expandafter\def\csname res@InceptionV3@ece_mc_ci\endcsname{11.5--28.7}
\expandafter\def\csname res@InceptionV3@nll_det\endcsname{0.587}
\expandafter\def\csname res@InceptionV3@nll_det_ci\endcsname{0.373--0.849}
\expandafter\def\csname res@InceptionV3@nll_mc\endcsname{0.590}
\expandafter\def\csname res@InceptionV3@nll_mc_ci\endcsname{0.408--0.808}
\expandafter\def\csname res@InceptionV3@brier_det\endcsname{0.347}
\expandafter\def\csname res@InceptionV3@brier_det_ci\endcsname{0.216--0.503}
\expandafter\def\csname res@InceptionV3@brier_mc\endcsname{0.340}
\expandafter\def\csname res@InceptionV3@brier_mc_ci\endcsname{0.226--0.474}
\expandafter\def\csname res@InceptionV3@err_auroc_softmax_entropy_ci\endcsname{0.627--0.897}
\expandafter\def\csname res@InceptionV3@err_auroc_mc_entropy_ci\endcsname{0.591--0.877}
\expandafter\def\csname res@InceptionV3@err_auroc_mutual_info_ci\endcsname{0.500--0.862}
\expandafter\def\csname res@InceptionV3@cv_accuracy\endcsname{80.1}
\expandafter\def\csname res@InceptionV3@cv_accuracy_sd\endcsname{4.9}
\expandafter\def\csname res@InceptionV3@cv_f1_macro\endcsname{78.2}
\expandafter\def\csname res@InceptionV3@cv_f1_macro_sd\endcsname{5.7}
\expandafter\def\csname res@InceptionV3@cv_balanced_accuracy\endcsname{79.2}
\expandafter\def\csname res@InceptionV3@cv_balanced_accuracy_sd\endcsname{6.3}
\expandafter\def\csname res@InceptionV3@params_trainable\endcsname{1{,}051{,}653}
\expandafter\def\csname res@InceptionV3@params_total_m\endcsname{22.85}
\expandafter\def\csname res@InceptionV3@ms_batched\endcsname{1.7}
\expandafter\def\csname res@Ensemble@test_accuracy\endcsname{88.9}
\expandafter\def\csname res@Ensemble@test_balanced_accuracy\endcsname{91.3}
\expandafter\def\csname res@Ensemble@test_f1_macro\endcsname{89.2}
\expandafter\def\csname res@Ensemble@test_auc_macro_ovr\endcsname{98.2}
\expandafter\def\csname res@Ensemble@test_mcc\endcsname{0.859}
\expandafter\def\csname res@Ensemble@test_kappa\endcsname{0.854}
\expandafter\def\csname res@Ensemble@test_accuracy_ci\endcsname{80.0--97.8}
\expandafter\def\csname res@Ensemble@test_f1_macro_ci\endcsname{70.4--97.3}
\expandafter\def\csname res@Ensemble@test_balanced_accuracy_ci\endcsname{84.1--97.8}
\expandafter\def\csname res@Ensemble@test_mcc_ci\endcsname{0.737--0.970}
\expandafter\def\csname res@Ensemble@ece_det\endcsname{10.3}
\expandafter\def\csname res@Ensemble@ece_mc\endcsname{11.4}
\expandafter\def\csname res@Ensemble@err_auroc_softmax_entropy\endcsname{0.855}
\expandafter\def\csname res@Ensemble@err_auroc_mc_entropy\endcsname{0.835}
\expandafter\def\csname res@Ensemble@err_auroc_mutual_info\endcsname{0.865}
\expandafter\def\csname res@Ensemble@acc_refer_0\endcsname{88.9}
\expandafter\def\csname res@Ensemble@acc_refer_det_0\endcsname{88.9}
\expandafter\def\csname res@Ensemble@acc_refer_5\endcsname{88.4}
\expandafter\def\csname res@Ensemble@acc_refer_det_5\endcsname{88.4}
\expandafter\def\csname res@Ensemble@acc_refer_10\endcsname{90.0}
\expandafter\def\csname res@Ensemble@acc_refer_det_10\endcsname{92.5}
\expandafter\def\csname res@Ensemble@acc_refer_20\endcsname{91.7}
\expandafter\def\csname res@Ensemble@acc_refer_det_20\endcsname{94.4}
\expandafter\def\csname res@Ensemble@acc_refer_30\endcsname{100.0}
\expandafter\def\csname res@Ensemble@acc_refer_det_30\endcsname{100.0}
\expandafter\def\csname res@Ensemble@accuracy_mc\endcsname{88.9}
\expandafter\def\csname res@Ensemble@ece_det_ci\endcsname{6.7--19.6}
\expandafter\def\csname res@Ensemble@ece_mc_ci\endcsname{7.5--20.3}
\expandafter\def\csname res@Ensemble@nll_det\endcsname{0.396}
\expandafter\def\csname res@Ensemble@nll_det_ci\endcsname{0.178--0.683}
\expandafter\def\csname res@Ensemble@nll_mc\endcsname{0.384}
\expandafter\def\csname res@Ensemble@nll_mc_ci\endcsname{0.193--0.631}
\expandafter\def\csname res@Ensemble@brier_det\endcsname{0.197}
\expandafter\def\csname res@Ensemble@brier_det_ci\endcsname{0.088--0.332}
\expandafter\def\csname res@Ensemble@brier_mc\endcsname{0.193}
\expandafter\def\csname res@Ensemble@brier_mc_ci\endcsname{0.093--0.317}
\expandafter\def\csname res@Ensemble@err_auroc_softmax_entropy_ci\endcsname{0.721--0.955}
\expandafter\def\csname res@Ensemble@err_auroc_mc_entropy_ci\endcsname{0.703--0.939}
\expandafter\def\csname res@Ensemble@err_auroc_mutual_info_ci\endcsname{0.722--0.976}
\def\bestmodel{ResNet50}
\def\worstmodel{InceptionV3}
\expandafter\def\csname res@summary@best\endcsname{ResNet50}
\expandafter\def\csname res@summary@worst\endcsname{InceptionV3}
\expandafter\def\csname res@summary@members\endcsname{ResNet50, EfficientNetB0, DenseNet121}
\expandafter\def\csname res@summary@n_members\endcsname{3}
\expandafter\def\csname res@summary@friedman_chi2\endcsname{7.87}
\expandafter\def\csname res@summary@friedman_df\endcsname{7}
\expandafter\def\csname res@summary@friedman_p\endcsname{0.344}
\expandafter\def\csname res@summary@nemenyi_cd\endcsname{4.70}
\expandafter\def\csname res@summary@mcnemar_ens_vs_best_p\endcsname{1.000}
\expandafter\def\csname res@summary@n_sig_pairs\endcsname{0}
\expandafter\def\csname res@summary@n_sig_pairs_raw\endcsname{1}
\expandafter\def\csname res@summary@n_pairs\endcsname{36}
\expandafter\def\csname res@summary@mcnemar_ens_vs_best_p_raw\endcsname{1.000}
\expandafter\def\csname res@mcnemar@ResNet50-EfficientNetB0\endcsname{1.000}
\expandafter\def\csname res@mcnemar@EfficientNetB0-ResNet50\endcsname{1.000}
\expandafter\def\csname res@mcnemar@ResNet50-DenseNet121\endcsname{1.000}
\expandafter\def\csname res@mcnemar@DenseNet121-ResNet50\endcsname{1.000}
\expandafter\def\csname res@mcnemar@ResNet50-VGG16\endcsname{0.375}
\expandafter\def\csname res@mcnemar@VGG16-ResNet50\endcsname{0.375}
\expandafter\def\csname res@mcnemar@ResNet50-MobileNetV2\endcsname{0.453}
\expandafter\def\csname res@mcnemar@MobileNetV2-ResNet50\endcsname{0.453}
\expandafter\def\csname res@mcnemar@ResNet50-CustomCNN\endcsname{1.000}
\expandafter\def\csname res@mcnemar@CustomCNN-ResNet50\endcsname{1.000}
\expandafter\def\csname res@mcnemar@ResNet50-Xception\endcsname{0.227}
\expandafter\def\csname res@mcnemar@Xception-ResNet50\endcsname{0.227}
\expandafter\def\csname res@mcnemar@ResNet50-InceptionV3\endcsname{0.267}
\expandafter\def\csname res@mcnemar@InceptionV3-ResNet50\endcsname{0.267}
\expandafter\def\csname res@mcnemar@ResNet50-Ensemble\endcsname{1.000}
\expandafter\def\csname res@mcnemar@Ensemble-ResNet50\endcsname{1.000}
\expandafter\def\csname res@mcnemar@EfficientNetB0-DenseNet121\endcsname{0.625}
\expandafter\def\csname res@mcnemar@DenseNet121-EfficientNetB0\endcsname{0.625}
\expandafter\def\csname res@mcnemar@EfficientNetB0-VGG16\endcsname{0.219}
\expandafter\def\csname res@mcnemar@VGG16-EfficientNetB0\endcsname{0.219}
\expandafter\def\csname res@mcnemar@EfficientNetB0-MobileNetV2\endcsname{0.125}
\expandafter\def\csname res@mcnemar@MobileNetV2-EfficientNetB0\endcsname{0.125}
\expandafter\def\csname res@mcnemar@EfficientNetB0-CustomCNN\endcsname{1.000}
\expandafter\def\csname res@mcnemar@CustomCNN-EfficientNetB0\endcsname{1.000}
\expandafter\def\csname res@mcnemar@EfficientNetB0-Xception\endcsname{0.070}
\expandafter\def\csname res@mcnemar@Xception-EfficientNetB0\endcsname{0.070}
\expandafter\def\csname res@mcnemar@EfficientNetB0-InceptionV3\endcsname{0.109}
\expandafter\def\csname res@mcnemar@InceptionV3-EfficientNetB0\endcsname{0.109}
\expandafter\def\csname res@mcnemar@EfficientNetB0-Ensemble\endcsname{1.000}
\expandafter\def\csname res@mcnemar@Ensemble-EfficientNetB0\endcsname{1.000}
\expandafter\def\csname res@mcnemar@DenseNet121-VGG16\endcsname{0.625}
\expandafter\def\csname res@mcnemar@VGG16-DenseNet121\endcsname{0.625}
\expandafter\def\csname res@mcnemar@DenseNet121-MobileNetV2\endcsname{0.625}
\expandafter\def\csname res@mcnemar@MobileNetV2-DenseNet121\endcsname{0.625}
\expandafter\def\csname res@mcnemar@DenseNet121-CustomCNN\endcsname{1.000}
\expandafter\def\csname res@mcnemar@CustomCNN-DenseNet121\endcsname{1.000}
\expandafter\def\csname res@mcnemar@DenseNet121-Xception\endcsname{0.219}
\expandafter\def\csname res@mcnemar@Xception-DenseNet121\endcsname{0.219}
\expandafter\def\csname res@mcnemar@DenseNet121-InceptionV3\endcsname{0.289}
\expandafter\def\csname res@mcnemar@InceptionV3-DenseNet121\endcsname{0.289}
\expandafter\def\csname res@mcnemar@DenseNet121-Ensemble\endcsname{0.500}
\expandafter\def\csname res@mcnemar@Ensemble-DenseNet121\endcsname{0.500}
\expandafter\def\csname res@mcnemar@VGG16-MobileNetV2\endcsname{1.000}
\expandafter\def\csname res@mcnemar@MobileNetV2-VGG16\endcsname{1.000}
\expandafter\def\csname res@mcnemar@VGG16-CustomCNN\endcsname{0.453}
\expandafter\def\csname res@mcnemar@CustomCNN-VGG16\endcsname{0.453}
\expandafter\def\csname res@mcnemar@VGG16-Xception\endcsname{0.727}
\expandafter\def\csname res@mcnemar@Xception-VGG16\endcsname{0.727}
\expandafter\def\csname res@mcnemar@VGG16-InceptionV3\endcsname{0.727}
\expandafter\def\csname res@mcnemar@InceptionV3-VGG16\endcsname{0.727}
\expandafter\def\csname res@mcnemar@VGG16-Ensemble\endcsname{0.125}
\expandafter\def\csname res@mcnemar@Ensemble-VGG16\endcsname{0.125}
\expandafter\def\csname res@mcnemar@MobileNetV2-CustomCNN\endcsname{0.508}
\expandafter\def\csname res@mcnemar@CustomCNN-MobileNetV2\endcsname{0.508}
\expandafter\def\csname res@mcnemar@MobileNetV2-Xception\endcsname{0.688}
\expandafter\def\csname res@mcnemar@Xception-MobileNetV2\endcsname{0.688}
\expandafter\def\csname res@mcnemar@MobileNetV2-InceptionV3\endcsname{0.688}
\expandafter\def\csname res@mcnemar@InceptionV3-MobileNetV2\endcsname{0.688}
\expandafter\def\csname res@mcnemar@MobileNetV2-Ensemble\endcsname{0.125}
\expandafter\def\csname res@mcnemar@Ensemble-MobileNetV2\endcsname{0.125}
\expandafter\def\csname res@mcnemar@CustomCNN-Xception\endcsname{0.125}
\expandafter\def\csname res@mcnemar@Xception-CustomCNN\endcsname{0.125}
\expandafter\def\csname res@mcnemar@CustomCNN-InceptionV3\endcsname{0.227}
\expandafter\def\csname res@mcnemar@InceptionV3-CustomCNN\endcsname{0.227}
\expandafter\def\csname res@mcnemar@CustomCNN-Ensemble\endcsname{1.000}
\expandafter\def\csname res@mcnemar@Ensemble-CustomCNN\endcsname{1.000}
\expandafter\def\csname res@mcnemar@Xception-InceptionV3\endcsname{1.000}
\expandafter\def\csname res@mcnemar@InceptionV3-Xception\endcsname{1.000}
\expandafter\def\csname res@mcnemar@Xception-Ensemble\endcsname{0.031}
\expandafter\def\csname res@mcnemar@Ensemble-Xception\endcsname{0.031}
\expandafter\def\csname res@mcnemar@InceptionV3-Ensemble\endcsname{0.070}
\expandafter\def\csname res@mcnemar@Ensemble-InceptionV3\endcsname{0.070}
\expandafter\def\csname res@mcdiff@ece\endcsname{1.1}
\expandafter\def\csname res@mcdiff@ece_ci\endcsname{$-$5.6 to 7.6}
\expandafter\def\csname res@mcdiff@nll\endcsname{$-$0.012}
\expandafter\def\csname res@mcdiff@nll_ci\endcsname{$-$0.057 to 0.022}
\expandafter\def\csname res@mcdiff@brier\endcsname{$-$0.004}
\expandafter\def\csname res@mcdiff@brier_ci\endcsname{$-$0.019 to 0.007}
\expandafter\def\csname res@mcdiff@auroc_mc_entropy\endcsname{$-$0.020}
\expandafter\def\csname res@mcdiff@auroc_mc_entropy_ci\endcsname{$-$0.118 to 0.058}
\expandafter\def\csname res@mcdiff@auroc_mutual_info\endcsname{0.010}
\expandafter\def\csname res@mcdiff@auroc_mutual_info_ci\endcsname{$-$0.122 to 0.130}
\expandafter\def\csname res@mcdiff@refer20\endcsname{$-$2.8}
\expandafter\def\csname res@mcdiff@refer20_ci\endcsname{$-$8.3 to 5.6}

\providecommand{\res}[2]{\csname res@#1@#2\endcsname}
\expandafter\def\csname res@infl-image@acc_internal\endcsname{96.2}
\expandafter\def\csname res@infl-image@acc_internal_sd\endcsname{2.1}
\expandafter\def\csname res@infl-image@acc_internal_originals\endcsname{99.5}
\expandafter\def\csname res@infl-image@acc_internal_originals_sd\endcsname{0.9}
\expandafter\def\csname res@infl-image@acc_unseen\endcsname{86.4}
\expandafter\def\csname res@infl-image@acc_unseen_sd\endcsname{3.0}
\expandafter\def\csname res@infl-image@gap\endcsname{9.8}
\expandafter\def\csname res@infl-image@gap_sd\endcsname{4.2}
\expandafter\def\csname res@infl-image@gap_originals\endcsname{13.1}
\expandafter\def\csname res@infl-image@gap_originals_sd\endcsname{3.5}
\expandafter\def\csname res@infl-image@internal_test_images_with_photo_in_train\endcsname{100.0}
\expandafter\def\csname res@infl-image@internal_test_images_with_photo_in_train_sd\endcsname{0.0}
\expandafter\def\csname res@infl-hash@acc_internal\endcsname{94.9}
\expandafter\def\csname res@infl-hash@acc_internal_sd\endcsname{2.9}
\expandafter\def\csname res@infl-hash@acc_internal_originals\endcsname{97.9}
\expandafter\def\csname res@infl-hash@acc_internal_originals_sd\endcsname{1.8}
\expandafter\def\csname res@infl-hash@acc_unseen\endcsname{85.2}
\expandafter\def\csname res@infl-hash@acc_unseen_sd\endcsname{3.3}
\expandafter\def\csname res@infl-hash@gap\endcsname{9.7}
\expandafter\def\csname res@infl-hash@gap_sd\endcsname{5.4}
\expandafter\def\csname res@infl-hash@gap_originals\endcsname{12.7}
\expandafter\def\csname res@infl-hash@gap_originals_sd\endcsname{4.6}
\expandafter\def\csname res@infl-hash@internal_test_images_with_photo_in_train\endcsname{100.0}
\expandafter\def\csname res@infl-hash@internal_test_images_with_photo_in_train_sd\endcsname{0.0}
\expandafter\def\csname res@infl-photo@acc_internal\endcsname{76.4}
\expandafter\def\csname res@infl-photo@acc_internal_sd\endcsname{5.5}
\expandafter\def\csname res@infl-photo@acc_internal_originals\endcsname{81.2}
\expandafter\def\csname res@infl-photo@acc_internal_originals_sd\endcsname{5.8}
\expandafter\def\csname res@infl-photo@acc_unseen\endcsname{84.0}
\expandafter\def\csname res@infl-photo@acc_unseen_sd\endcsname{4.0}
\expandafter\def\csname res@infl-photo@gap\endcsname{-7.5}
\expandafter\def\csname res@infl-photo@gap_sd\endcsname{5.3}
\expandafter\def\csname res@infl-photo@gap_originals\endcsname{-2.7}
\expandafter\def\csname res@infl-photo@gap_originals_sd\endcsname{5.6}
\expandafter\def\csname res@infl-photo@internal_test_images_with_photo_in_train\endcsname{0.0}
\expandafter\def\csname res@infl-photo@internal_test_images_with_photo_in_train_sd\endcsname{0.0}
\expandafter\def\csname res@infl-hash-BiomedCLIPprobe@acc_internal\endcsname{87.8}
\expandafter\def\csname res@infl-hash-BiomedCLIPprobe@acc_internal_originals\endcsname{94.6}
\expandafter\def\csname res@infl-hash-BiomedCLIPprobe@acc_unseen\endcsname{82.2}
\expandafter\def\csname res@infl-hash-BiomedCLIPprobe@gap\endcsname{5.6}
\expandafter\def\csname res@infl-hash-BiomedCLIPprobe@gap_originals\endcsname{12.4}
\expandafter\def\csname res@infl-hash-BiomedCLIPprobe@internal_test_images_with_photo_in_train\endcsname{100.0}
\expandafter\def\csname res@infl-hash-CustomCNN@acc_internal\endcsname{98.5}
\expandafter\def\csname res@infl-hash-CustomCNN@acc_internal_originals\endcsname{99.2}
\expandafter\def\csname res@infl-hash-CustomCNN@acc_unseen\endcsname{83.0}
\expandafter\def\csname res@infl-hash-CustomCNN@gap\endcsname{15.5}
\expandafter\def\csname res@infl-hash-CustomCNN@gap_originals\endcsname{16.3}
\expandafter\def\csname res@infl-hash-CustomCNN@internal_test_images_with_photo_in_train\endcsname{100.0}
\expandafter\def\csname res@infl-hash-DINOv2probe@acc_internal\endcsname{97.0}
\expandafter\def\csname res@infl-hash-DINOv2probe@acc_internal_originals\endcsname{100.0}
\expandafter\def\csname res@infl-hash-DINOv2probe@acc_unseen\endcsname{94.8}
\expandafter\def\csname res@infl-hash-DINOv2probe@gap\endcsname{2.2}
\expandafter\def\csname res@infl-hash-DINOv2probe@gap_originals\endcsname{5.2}
\expandafter\def\csname res@infl-hash-DINOv2probe@internal_test_images_with_photo_in_train\endcsname{100.0}
\expandafter\def\csname res@infl-hash-EfficientNetB0@acc_internal\endcsname{92.6}
\expandafter\def\csname res@infl-hash-EfficientNetB0@acc_internal_originals\endcsname{96.9}
\expandafter\def\csname res@infl-hash-EfficientNetB0@acc_unseen\endcsname{86.7}
\expandafter\def\csname res@infl-hash-EfficientNetB0@gap\endcsname{5.9}
\expandafter\def\csname res@infl-hash-EfficientNetB0@gap_originals\endcsname{10.2}
\expandafter\def\csname res@infl-hash-EfficientNetB0@internal_test_images_with_photo_in_train\endcsname{100.0}
\expandafter\def\csname res@infl-hash-ResNet50@acc_internal\endcsname{93.8}
\expandafter\def\csname res@infl-hash-ResNet50@acc_internal_originals\endcsname{97.7}
\expandafter\def\csname res@infl-hash-ResNet50@acc_unseen\endcsname{85.9}
\expandafter\def\csname res@infl-hash-ResNet50@gap\endcsname{7.8}
\expandafter\def\csname res@infl-hash-ResNet50@gap_originals\endcsname{11.7}
\expandafter\def\csname res@infl-hash-ResNet50@internal_test_images_with_photo_in_train\endcsname{100.0}
\expandafter\def\csname res@infl-image-BiomedCLIPprobe@acc_internal\endcsname{89.2}
\expandafter\def\csname res@infl-image-BiomedCLIPprobe@acc_internal_originals\endcsname{99.3}
\expandafter\def\csname res@infl-image-BiomedCLIPprobe@acc_unseen\endcsname{85.2}
\expandafter\def\csname res@infl-image-BiomedCLIPprobe@gap\endcsname{4.1}
\expandafter\def\csname res@infl-image-BiomedCLIPprobe@gap_originals\endcsname{14.1}
\expandafter\def\csname res@infl-image-BiomedCLIPprobe@internal_test_images_with_photo_in_train\endcsname{100.0}
\expandafter\def\csname res@infl-image-CustomCNN@acc_internal\endcsname{98.8}
\expandafter\def\csname res@infl-image-CustomCNN@acc_internal_originals\endcsname{100.0}
\expandafter\def\csname res@infl-image-CustomCNN@acc_unseen\endcsname{85.2}
\expandafter\def\csname res@infl-image-CustomCNN@gap\endcsname{13.7}
\expandafter\def\csname res@infl-image-CustomCNN@gap_originals\endcsname{14.8}
\expandafter\def\csname res@infl-image-CustomCNN@internal_test_images_with_photo_in_train\endcsname{100.0}
\expandafter\def\csname res@infl-image-DINOv2probe@acc_internal\endcsname{98.0}
\expandafter\def\csname res@infl-image-DINOv2probe@acc_internal_originals\endcsname{100.0}
\expandafter\def\csname res@infl-image-DINOv2probe@acc_unseen\endcsname{93.3}
\expandafter\def\csname res@infl-image-DINOv2probe@gap\endcsname{4.7}
\expandafter\def\csname res@infl-image-DINOv2probe@gap_originals\endcsname{6.7}
\expandafter\def\csname res@infl-image-DINOv2probe@internal_test_images_with_photo_in_train\endcsname{100.0}
\expandafter\def\csname res@infl-image-EfficientNetB0@acc_internal\endcsname{94.5}
\expandafter\def\csname res@infl-image-EfficientNetB0@acc_internal_originals\endcsname{98.6}
\expandafter\def\csname res@infl-image-EfficientNetB0@acc_unseen\endcsname{88.1}
\expandafter\def\csname res@infl-image-EfficientNetB0@gap\endcsname{6.4}
\expandafter\def\csname res@infl-image-EfficientNetB0@gap_originals\endcsname{10.5}
\expandafter\def\csname res@infl-image-EfficientNetB0@internal_test_images_with_photo_in_train\endcsname{100.0}
\expandafter\def\csname res@infl-image-ResNet50@acc_internal\endcsname{95.3}
\expandafter\def\csname res@infl-image-ResNet50@acc_internal_originals\endcsname{100.0}
\expandafter\def\csname res@infl-image-ResNet50@acc_unseen\endcsname{85.9}
\expandafter\def\csname res@infl-image-ResNet50@gap\endcsname{9.4}
\expandafter\def\csname res@infl-image-ResNet50@gap_originals\endcsname{14.1}
\expandafter\def\csname res@infl-image-ResNet50@internal_test_images_with_photo_in_train\endcsname{100.0}
\expandafter\def\csname res@infl-photo-BiomedCLIPprobe@acc_internal\endcsname{80.1}
\expandafter\def\csname res@infl-photo-BiomedCLIPprobe@acc_internal_originals\endcsname{91.3}
\expandafter\def\csname res@infl-photo-BiomedCLIPprobe@acc_unseen\endcsname{88.9}
\expandafter\def\csname res@infl-photo-BiomedCLIPprobe@gap\endcsname{-8.8}
\expandafter\def\csname res@infl-photo-BiomedCLIPprobe@gap_originals\endcsname{2.4}
\expandafter\def\csname res@infl-photo-BiomedCLIPprobe@internal_test_images_with_photo_in_train\endcsname{0.0}
\expandafter\def\csname res@infl-photo-CustomCNN@acc_internal\endcsname{70.2}
\expandafter\def\csname res@infl-photo-CustomCNN@acc_internal_originals\endcsname{77.0}
\expandafter\def\csname res@infl-photo-CustomCNN@acc_unseen\endcsname{80.7}
\expandafter\def\csname res@infl-photo-CustomCNN@gap\endcsname{-10.5}
\expandafter\def\csname res@infl-photo-CustomCNN@gap_originals\endcsname{-3.8}
\expandafter\def\csname res@infl-photo-CustomCNN@internal_test_images_with_photo_in_train\endcsname{0.0}
\expandafter\def\csname res@infl-photo-DINOv2probe@acc_internal\endcsname{88.0}
\expandafter\def\csname res@infl-photo-DINOv2probe@acc_internal_originals\endcsname{94.4}
\expandafter\def\csname res@infl-photo-DINOv2probe@acc_unseen\endcsname{92.6}
\expandafter\def\csname res@infl-photo-DINOv2probe@gap\endcsname{-4.6}
\expandafter\def\csname res@infl-photo-DINOv2probe@gap_originals\endcsname{1.9}
\expandafter\def\csname res@infl-photo-DINOv2probe@internal_test_images_with_photo_in_train\endcsname{0.0}
\expandafter\def\csname res@infl-photo-EfficientNetB0@acc_internal\endcsname{79.3}
\expandafter\def\csname res@infl-photo-EfficientNetB0@acc_internal_originals\endcsname{84.1}
\expandafter\def\csname res@infl-photo-EfficientNetB0@acc_unseen\endcsname{86.7}
\expandafter\def\csname res@infl-photo-EfficientNetB0@gap\endcsname{-7.4}
\expandafter\def\csname res@infl-photo-EfficientNetB0@gap_originals\endcsname{-2.5}
\expandafter\def\csname res@infl-photo-EfficientNetB0@internal_test_images_with_photo_in_train\endcsname{0.0}
\expandafter\def\csname res@infl-photo-ResNet50@acc_internal\endcsname{79.8}
\expandafter\def\csname res@infl-photo-ResNet50@acc_internal_originals\endcsname{82.5}
\expandafter\def\csname res@infl-photo-ResNet50@acc_unseen\endcsname{84.4}
\expandafter\def\csname res@infl-photo-ResNet50@gap\endcsname{-4.6}
\expandafter\def\csname res@infl-photo-ResNet50@gap_originals\endcsname{-1.9}
\expandafter\def\csname res@infl-photo-ResNet50@internal_test_images_with_photo_in_train\endcsname{0.0}
\expandafter\def\csname res@infl-image@internal_vs_photo\endcsname{18.3}
\expandafter\def\csname res@infl-hash@internal_vs_photo\endcsname{16.7}
\expandafter\def\csname res@infl-image@train_photos\endcsname{296}
\expandafter\def\csname res@infl-hash@train_photos\endcsname{296}
\expandafter\def\csname res@infl-photo@train_photos\endcsname{211}
\expandafter\def\csname res@infl@n_runs\endcsname{27}
\expandafter\def\csname res@infl@n_seeds\endcsname{3}
\expandafter\def\csname res@infl@n_unseen\endcsname{45}

\expandafter\def\csname res@dedup-dhash@ap\endcsname{0.12}
\expandafter\def\csname res@dedup-dhash@auc\endcsname{0.68}
\expandafter\def\csname res@dedup-dhash@crop_top1\endcsname{20.4}
\expandafter\def\csname res@dedup-dhash@superpixel_top1\endcsname{2.9}
\expandafter\def\csname res@dedup-dhash@families_intact\endcsname{0.0}
\expandafter\def\csname res@dedup-dhash@test_leak\endcsname{100.0}
\expandafter\def\csname res@dedup-phash@ap\endcsname{0.19}
\expandafter\def\csname res@dedup-phash@auc\endcsname{0.67}
\expandafter\def\csname res@dedup-phash@crop_top1\endcsname{20.1}
\expandafter\def\csname res@dedup-phash@superpixel_top1\endcsname{7.9}
\expandafter\def\csname res@dedup-phash@families_intact\endcsname{0.0}
\expandafter\def\csname res@dedup-phash@test_leak\endcsname{100.0}
\expandafter\def\csname res@dedup-dhash+phash@ap\endcsname{0.20}
\expandafter\def\csname res@dedup-dhash+phash@auc\endcsname{0.68}
\expandafter\def\csname res@dedup-dhash+phash@crop_top1\endcsname{20.1}
\expandafter\def\csname res@dedup-dhash+phash@superpixel_top1\endcsname{11.6}
\expandafter\def\csname res@dedup-dhash+phash@families_intact\endcsname{0.0}
\expandafter\def\csname res@dedup-dhash+phash@test_leak\endcsname{100.0}
\expandafter\def\csname res@dedup-resnet50@ap\endcsname{0.22}
\expandafter\def\csname res@dedup-resnet50@auc\endcsname{0.87}
\expandafter\def\csname res@dedup-resnet50@crop_top1\endcsname{58.7}
\expandafter\def\csname res@dedup-resnet50@superpixel_top1\endcsname{0.3}
\expandafter\def\csname res@dedup-resnet50@families_intact\endcsname{0.0}
\expandafter\def\csname res@dedup-resnet50@test_leak\endcsname{100.0}
\expandafter\def\csname res@dedup-dinov2@ap\endcsname{0.34}
\expandafter\def\csname res@dedup-dinov2@auc\endcsname{0.93}
\expandafter\def\csname res@dedup-dinov2@crop_top1\endcsname{78.1}
\expandafter\def\csname res@dedup-dinov2@superpixel_top1\endcsname{3.0}
\expandafter\def\csname res@dedup-dinov2@families_intact\endcsname{0.0}
\expandafter\def\csname res@dedup-dinov2@test_leak\endcsname{100.0}
\expandafter\def\csname res@dedup-sscd@ap\endcsname{0.45}
\expandafter\def\csname res@dedup-sscd@auc\endcsname{0.95}
\expandafter\def\csname res@dedup-sscd@crop_top1\endcsname{94.8}
\expandafter\def\csname res@dedup-sscd@superpixel_top1\endcsname{3.6}
\expandafter\def\csname res@dedup-sscd@families_intact\endcsname{0.0}
\expandafter\def\csname res@dedup-sscd@test_leak\endcsname{100.0}
\expandafter\def\csname res@dedup-all@max_superpixel_top1\endcsname{11.6}
\expandafter\def\csname res@dedup-all@min_test_leak\endcsname{100.0}
\expandafter\def\csname res@dedup-all@n_detectors\endcsname{6}
\expandafter\def\csname res@dedup-all@n_embeddings\endcsname{3}
\expandafter\def\csname res@dedup-filenames@families_intact\endcsname{98.5}
\expandafter\def\csname res@dedup-filenames@test_leak\endcsname{2.4}

\expandafter\def\csname res@leak-BiomedCLIPprobe-0@gap_originals\endcsname{2.4}
\expandafter\def\csname res@leak-BiomedCLIPprobe-0@acc_internal_originals\endcsname{91.3}
\expandafter\def\csname res@leak-BiomedCLIPprobe-0@acc_unseen\endcsname{88.9}
\expandafter\def\csname res@leak-BiomedCLIPprobe-0@acc_leaked_originals\endcsname{--}
\expandafter\def\csname res@leak-BiomedCLIPprobe-0@acc_clean_originals\endcsname{91.3}
\expandafter\def\csname res@leak-BiomedCLIPprobe-0@gap_originals_sd\endcsname{3.5}
\expandafter\def\csname res@leak-BiomedCLIPprobe-0@n_seeds\endcsname{3}
\expandafter\def\csname res@leak-BiomedCLIPprobe-25@gap_originals\endcsname{5.6}
\expandafter\def\csname res@leak-BiomedCLIPprobe-25@acc_internal_originals\endcsname{94.4}
\expandafter\def\csname res@leak-BiomedCLIPprobe-25@acc_unseen\endcsname{88.9}
\expandafter\def\csname res@leak-BiomedCLIPprobe-25@acc_leaked_originals\endcsname{97.6}
\expandafter\def\csname res@leak-BiomedCLIPprobe-25@acc_clean_originals\endcsname{93.5}
\expandafter\def\csname res@leak-BiomedCLIPprobe-25@gap_originals_sd\endcsname{2.6}
\expandafter\def\csname res@leak-BiomedCLIPprobe-25@n_seeds\endcsname{3}
\expandafter\def\csname res@leak-BiomedCLIPprobe-50@gap_originals\endcsname{6.3}
\expandafter\def\csname res@leak-BiomedCLIPprobe-50@acc_internal_originals\endcsname{94.4}
\expandafter\def\csname res@leak-BiomedCLIPprobe-50@acc_unseen\endcsname{88.1}
\expandafter\def\csname res@leak-BiomedCLIPprobe-50@acc_leaked_originals\endcsname{98.2}
\expandafter\def\csname res@leak-BiomedCLIPprobe-50@acc_clean_originals\endcsname{89.8}
\expandafter\def\csname res@leak-BiomedCLIPprobe-50@gap_originals_sd\endcsname{2.2}
\expandafter\def\csname res@leak-BiomedCLIPprobe-50@n_seeds\endcsname{3}
\expandafter\def\csname res@leak-BiomedCLIPprobe-75@gap_originals\endcsname{7.9}
\expandafter\def\csname res@leak-BiomedCLIPprobe-75@acc_internal_originals\endcsname{96.8}
\expandafter\def\csname res@leak-BiomedCLIPprobe-75@acc_unseen\endcsname{88.9}
\expandafter\def\csname res@leak-BiomedCLIPprobe-75@acc_leaked_originals\endcsname{99.0}
\expandafter\def\csname res@leak-BiomedCLIPprobe-75@acc_clean_originals\endcsname{90.0}
\expandafter\def\csname res@leak-BiomedCLIPprobe-75@gap_originals_sd\endcsname{3.5}
\expandafter\def\csname res@leak-BiomedCLIPprobe-75@n_seeds\endcsname{3}
\expandafter\def\csname res@leak-BiomedCLIPprobe-100@gap_originals\endcsname{9.5}
\expandafter\def\csname res@leak-BiomedCLIPprobe-100@acc_internal_originals\endcsname{98.4}
\expandafter\def\csname res@leak-BiomedCLIPprobe-100@acc_unseen\endcsname{88.9}
\expandafter\def\csname res@leak-BiomedCLIPprobe-100@acc_leaked_originals\endcsname{98.4}
\expandafter\def\csname res@leak-BiomedCLIPprobe-100@acc_clean_originals\endcsname{--}
\expandafter\def\csname res@leak-BiomedCLIPprobe-100@gap_originals_sd\endcsname{1.2}
\expandafter\def\csname res@leak-BiomedCLIPprobe-100@n_seeds\endcsname{3}
\expandafter\def\csname res@leak-DINOv2probe-0@gap_originals\endcsname{1.9}
\expandafter\def\csname res@leak-DINOv2probe-0@acc_internal_originals\endcsname{94.4}
\expandafter\def\csname res@leak-DINOv2probe-0@acc_unseen\endcsname{92.6}
\expandafter\def\csname res@leak-DINOv2probe-0@acc_leaked_originals\endcsname{--}
\expandafter\def\csname res@leak-DINOv2probe-0@acc_clean_originals\endcsname{94.4}
\expandafter\def\csname res@leak-DINOv2probe-0@gap_originals_sd\endcsname{0.1}
\expandafter\def\csname res@leak-DINOv2probe-0@n_seeds\endcsname{3}
\expandafter\def\csname res@leak-DINOv2probe-25@gap_originals\endcsname{3.4}
\expandafter\def\csname res@leak-DINOv2probe-25@acc_internal_originals\endcsname{95.2}
\expandafter\def\csname res@leak-DINOv2probe-25@acc_unseen\endcsname{91.9}
\expandafter\def\csname res@leak-DINOv2probe-25@acc_leaked_originals\endcsname{100.0}
\expandafter\def\csname res@leak-DINOv2probe-25@acc_clean_originals\endcsname{93.6}
\expandafter\def\csname res@leak-DINOv2probe-25@gap_originals_sd\endcsname{3.7}
\expandafter\def\csname res@leak-DINOv2probe-25@n_seeds\endcsname{3}
\expandafter\def\csname res@leak-DINOv2probe-50@gap_originals\endcsname{1.9}
\expandafter\def\csname res@leak-DINOv2probe-50@acc_internal_originals\endcsname{94.4}
\expandafter\def\csname res@leak-DINOv2probe-50@acc_unseen\endcsname{92.6}
\expandafter\def\csname res@leak-DINOv2probe-50@acc_leaked_originals\endcsname{100.0}
\expandafter\def\csname res@leak-DINOv2probe-50@acc_clean_originals\endcsname{88.0}
\expandafter\def\csname res@leak-DINOv2probe-50@gap_originals_sd\endcsname{2.5}
\expandafter\def\csname res@leak-DINOv2probe-50@n_seeds\endcsname{3}
\expandafter\def\csname res@leak-DINOv2probe-75@gap_originals\endcsname{5.8}
\expandafter\def\csname res@leak-DINOv2probe-75@acc_internal_originals\endcsname{97.6}
\expandafter\def\csname res@leak-DINOv2probe-75@acc_unseen\endcsname{91.9}
\expandafter\def\csname res@leak-DINOv2probe-75@acc_leaked_originals\endcsname{100.0}
\expandafter\def\csname res@leak-DINOv2probe-75@acc_clean_originals\endcsname{90.0}
\expandafter\def\csname res@leak-DINOv2probe-75@gap_originals_sd\endcsname{1.6}
\expandafter\def\csname res@leak-DINOv2probe-75@n_seeds\endcsname{3}
\expandafter\def\csname res@leak-DINOv2probe-100@gap_originals\endcsname{6.6}
\expandafter\def\csname res@leak-DINOv2probe-100@acc_internal_originals\endcsname{99.2}
\expandafter\def\csname res@leak-DINOv2probe-100@acc_unseen\endcsname{92.6}
\expandafter\def\csname res@leak-DINOv2probe-100@acc_leaked_originals\endcsname{99.2}
\expandafter\def\csname res@leak-DINOv2probe-100@acc_clean_originals\endcsname{--}
\expandafter\def\csname res@leak-DINOv2probe-100@gap_originals_sd\endcsname{0.1}
\expandafter\def\csname res@leak-DINOv2probe-100@n_seeds\endcsname{3}
\expandafter\def\csname res@leak-EfficientNetB0-0@gap_originals\endcsname{-2.5}
\expandafter\def\csname res@leak-EfficientNetB0-0@acc_internal_originals\endcsname{84.1}
\expandafter\def\csname res@leak-EfficientNetB0-0@acc_unseen\endcsname{86.7}
\expandafter\def\csname res@leak-EfficientNetB0-0@acc_leaked_originals\endcsname{--}
\expandafter\def\csname res@leak-EfficientNetB0-0@acc_clean_originals\endcsname{84.1}
\expandafter\def\csname res@leak-EfficientNetB0-0@gap_originals_sd\endcsname{2.9}
\expandafter\def\csname res@leak-EfficientNetB0-0@n_seeds\endcsname{3}
\expandafter\def\csname res@leak-EfficientNetB0-25@gap_originals\endcsname{3.4}
\expandafter\def\csname res@leak-EfficientNetB0-25@acc_internal_originals\endcsname{84.9}
\expandafter\def\csname res@leak-EfficientNetB0-25@acc_unseen\endcsname{81.5}
\expandafter\def\csname res@leak-EfficientNetB0-25@acc_leaked_originals\endcsname{96.7}
\expandafter\def\csname res@leak-EfficientNetB0-25@acc_clean_originals\endcsname{80.8}
\expandafter\def\csname res@leak-EfficientNetB0-25@gap_originals_sd\endcsname{10.2}
\expandafter\def\csname res@leak-EfficientNetB0-25@n_seeds\endcsname{3}
\expandafter\def\csname res@leak-EfficientNetB0-50@gap_originals\endcsname{8.7}
\expandafter\def\csname res@leak-EfficientNetB0-50@acc_internal_originals\endcsname{86.5}
\expandafter\def\csname res@leak-EfficientNetB0-50@acc_unseen\endcsname{77.8}
\expandafter\def\csname res@leak-EfficientNetB0-50@acc_leaked_originals\endcsname{95.0}
\expandafter\def\csname res@leak-EfficientNetB0-50@acc_clean_originals\endcsname{76.7}
\expandafter\def\csname res@leak-EfficientNetB0-50@gap_originals_sd\endcsname{6.9}
\expandafter\def\csname res@leak-EfficientNetB0-50@n_seeds\endcsname{3}
\expandafter\def\csname res@leak-EfficientNetB0-75@gap_originals\endcsname{9.8}
\expandafter\def\csname res@leak-EfficientNetB0-75@acc_internal_originals\endcsname{92.1}
\expandafter\def\csname res@leak-EfficientNetB0-75@acc_unseen\endcsname{82.2}
\expandafter\def\csname res@leak-EfficientNetB0-75@acc_leaked_originals\endcsname{94.8}
\expandafter\def\csname res@leak-EfficientNetB0-75@acc_clean_originals\endcsname{83.3}
\expandafter\def\csname res@leak-EfficientNetB0-75@gap_originals_sd\endcsname{7.2}
\expandafter\def\csname res@leak-EfficientNetB0-75@n_seeds\endcsname{3}
\expandafter\def\csname res@leak-EfficientNetB0-100@gap_originals\endcsname{11.9}
\expandafter\def\csname res@leak-EfficientNetB0-100@acc_internal_originals\endcsname{100.0}
\expandafter\def\csname res@leak-EfficientNetB0-100@acc_unseen\endcsname{88.1}
\expandafter\def\csname res@leak-EfficientNetB0-100@acc_leaked_originals\endcsname{100.0}
\expandafter\def\csname res@leak-EfficientNetB0-100@acc_clean_originals\endcsname{--}
\expandafter\def\csname res@leak-EfficientNetB0-100@gap_originals_sd\endcsname{2.6}
\expandafter\def\csname res@leak-EfficientNetB0-100@n_seeds\endcsname{3}
\expandafter\def\csname res@leak-ResNet50-0@gap_originals\endcsname{-1.9}
\expandafter\def\csname res@leak-ResNet50-0@acc_internal_originals\endcsname{82.5}
\expandafter\def\csname res@leak-ResNet50-0@acc_unseen\endcsname{84.4}
\expandafter\def\csname res@leak-ResNet50-0@acc_leaked_originals\endcsname{--}
\expandafter\def\csname res@leak-ResNet50-0@acc_clean_originals\endcsname{82.5}
\expandafter\def\csname res@leak-ResNet50-0@gap_originals_sd\endcsname{10.4}
\expandafter\def\csname res@leak-ResNet50-0@n_seeds\endcsname{3}
\expandafter\def\csname res@leak-ResNet50-25@gap_originals\endcsname{-1.0}
\expandafter\def\csname res@leak-ResNet50-25@acc_internal_originals\endcsname{85.7}
\expandafter\def\csname res@leak-ResNet50-25@acc_unseen\endcsname{86.7}
\expandafter\def\csname res@leak-ResNet50-25@acc_leaked_originals\endcsname{96.7}
\expandafter\def\csname res@leak-ResNet50-25@acc_clean_originals\endcsname{81.7}
\expandafter\def\csname res@leak-ResNet50-25@gap_originals_sd\endcsname{6.1}
\expandafter\def\csname res@leak-ResNet50-25@n_seeds\endcsname{3}
\expandafter\def\csname res@leak-ResNet50-50@gap_originals\endcsname{3.0}
\expandafter\def\csname res@leak-ResNet50-50@acc_internal_originals\endcsname{89.7}
\expandafter\def\csname res@leak-ResNet50-50@acc_unseen\endcsname{86.7}
\expandafter\def\csname res@leak-ResNet50-50@acc_leaked_originals\endcsname{98.2}
\expandafter\def\csname res@leak-ResNet50-50@acc_clean_originals\endcsname{79.9}
\expandafter\def\csname res@leak-ResNet50-50@gap_originals_sd\endcsname{5.4}
\expandafter\def\csname res@leak-ResNet50-50@n_seeds\endcsname{3}
\expandafter\def\csname res@leak-ResNet50-75@gap_originals\endcsname{11.6}
\expandafter\def\csname res@leak-ResNet50-75@acc_internal_originals\endcsname{96.0}
\expandafter\def\csname res@leak-ResNet50-75@acc_unseen\endcsname{84.4}
\expandafter\def\csname res@leak-ResNet50-75@acc_leaked_originals\endcsname{96.9}
\expandafter\def\csname res@leak-ResNet50-75@acc_clean_originals\endcsname{93.3}
\expandafter\def\csname res@leak-ResNet50-75@gap_originals_sd\endcsname{5.8}
\expandafter\def\csname res@leak-ResNet50-75@n_seeds\endcsname{3}
\expandafter\def\csname res@leak-ResNet50-100@gap_originals\endcsname{11.6}
\expandafter\def\csname res@leak-ResNet50-100@acc_internal_originals\endcsname{96.8}
\expandafter\def\csname res@leak-ResNet50-100@acc_unseen\endcsname{85.2}
\expandafter\def\csname res@leak-ResNet50-100@acc_leaked_originals\endcsname{96.8}
\expandafter\def\csname res@leak-ResNet50-100@acc_clean_originals\endcsname{--}
\expandafter\def\csname res@leak-ResNet50-100@gap_originals_sd\endcsname{3.6}
\expandafter\def\csname res@leak-ResNet50-100@n_seeds\endcsname{3}
\expandafter\def\csname res@leak-BiomedCLIPprobe@leaked_mid\endcsname{98.3}
\expandafter\def\csname res@leak-BiomedCLIPprobe@clean_mid\endcsname{91.1}
\expandafter\def\csname res@leak-DINOv2probe@leaked_mid\endcsname{100.0}
\expandafter\def\csname res@leak-DINOv2probe@clean_mid\endcsname{90.5}
\expandafter\def\csname res@leak-EfficientNetB0@leaked_mid\endcsname{95.5}
\expandafter\def\csname res@leak-EfficientNetB0@clean_mid\endcsname{80.3}
\expandafter\def\csname res@leak-ResNet50@leaked_mid\endcsname{97.3}
\expandafter\def\csname res@leak-ResNet50@clean_mid\endcsname{85.0}
\expandafter\def\csname res@leak@n_internal_originals\endcsname{42}
\expandafter\def\csname res@nn-biomedclip-hash@nn_same_photo\endcsname{81.2}
\expandafter\def\csname res@nn-biomedclip-hash@nn_same_photo_originals\endcsname{96.9}
\expandafter\def\csname res@nn-biomedclip-hash@knn1_acc\endcsname{95.7}
\expandafter\def\csname res@nn-biomedclip-hash@knn1_acc_originals\endcsname{100.0}
\expandafter\def\csname res@nn-biomedclip-hash@knn1_acc_unseen\endcsname{92.6}
\expandafter\def\csname res@nn-biomedclip-image@nn_same_photo\endcsname{89.9}
\expandafter\def\csname res@nn-biomedclip-image@nn_same_photo_originals\endcsname{99.4}
\expandafter\def\csname res@nn-biomedclip-image@knn1_acc\endcsname{97.7}
\expandafter\def\csname res@nn-biomedclip-image@knn1_acc_originals\endcsname{100.0}
\expandafter\def\csname res@nn-biomedclip-image@knn1_acc_unseen\endcsname{93.3}
\expandafter\def\csname res@nn-biomedclip-leak000@nn_same_photo\endcsname{0.0}
\expandafter\def\csname res@nn-biomedclip-leak000@nn_same_photo_originals\endcsname{0.0}
\expandafter\def\csname res@nn-biomedclip-leak000@knn1_acc\endcsname{78.3}
\expandafter\def\csname res@nn-biomedclip-leak000@knn1_acc_originals\endcsname{85.7}
\expandafter\def\csname res@nn-biomedclip-leak000@knn1_acc_unseen\endcsname{94.1}
\expandafter\def\csname res@nn-biomedclip-leak025@nn_same_photo\endcsname{9.4}
\expandafter\def\csname res@nn-biomedclip-leak025@nn_same_photo_originals\endcsname{27.0}
\expandafter\def\csname res@nn-biomedclip-leak025@knn1_acc\endcsname{81.1}
\expandafter\def\csname res@nn-biomedclip-leak025@knn1_acc_originals\endcsname{88.9}
\expandafter\def\csname res@nn-biomedclip-leak025@knn1_acc_unseen\endcsname{94.1}
\expandafter\def\csname res@nn-biomedclip-leak050@nn_same_photo\endcsname{23.2}
\expandafter\def\csname res@nn-biomedclip-leak050@nn_same_photo_originals\endcsname{51.6}
\expandafter\def\csname res@nn-biomedclip-leak050@knn1_acc\endcsname{83.5}
\expandafter\def\csname res@nn-biomedclip-leak050@knn1_acc_originals\endcsname{92.9}
\expandafter\def\csname res@nn-biomedclip-leak050@knn1_acc_unseen\endcsname{94.1}
\expandafter\def\csname res@nn-biomedclip-leak075@nn_same_photo\endcsname{46.1}
\expandafter\def\csname res@nn-biomedclip-leak075@nn_same_photo_originals\endcsname{76.2}
\expandafter\def\csname res@nn-biomedclip-leak075@knn1_acc\endcsname{88.6}
\expandafter\def\csname res@nn-biomedclip-leak075@knn1_acc_originals\endcsname{96.0}
\expandafter\def\csname res@nn-biomedclip-leak075@knn1_acc_unseen\endcsname{94.1}
\expandafter\def\csname res@nn-biomedclip-leak100@nn_same_photo\endcsname{89.9}
\expandafter\def\csname res@nn-biomedclip-leak100@nn_same_photo_originals\endcsname{99.2}
\expandafter\def\csname res@nn-biomedclip-leak100@knn1_acc\endcsname{98.0}
\expandafter\def\csname res@nn-biomedclip-leak100@knn1_acc_originals\endcsname{100.0}
\expandafter\def\csname res@nn-biomedclip-leak100@knn1_acc_unseen\endcsname{94.1}
\expandafter\def\csname res@nn-biomedclip-photo@nn_same_photo\endcsname{0.0}
\expandafter\def\csname res@nn-biomedclip-photo@nn_same_photo_originals\endcsname{0.0}
\expandafter\def\csname res@nn-biomedclip-photo@knn1_acc\endcsname{78.3}
\expandafter\def\csname res@nn-biomedclip-photo@knn1_acc_originals\endcsname{85.7}
\expandafter\def\csname res@nn-biomedclip-photo@knn1_acc_unseen\endcsname{94.1}
\expandafter\def\csname res@nn-dinov2-hash@nn_same_photo\endcsname{91.8}
\expandafter\def\csname res@nn-dinov2-hash@nn_same_photo_originals\endcsname{100.0}
\expandafter\def\csname res@nn-dinov2-hash@knn1_acc\endcsname{98.9}
\expandafter\def\csname res@nn-dinov2-hash@knn1_acc_originals\endcsname{100.0}
\expandafter\def\csname res@nn-dinov2-hash@knn1_acc_unseen\endcsname{82.2}
\expandafter\def\csname res@nn-dinov2-image@nn_same_photo\endcsname{94.2}
\expandafter\def\csname res@nn-dinov2-image@nn_same_photo_originals\endcsname{100.0}
\expandafter\def\csname res@nn-dinov2-image@knn1_acc\endcsname{99.4}
\expandafter\def\csname res@nn-dinov2-image@knn1_acc_originals\endcsname{100.0}
\expandafter\def\csname res@nn-dinov2-image@knn1_acc_unseen\endcsname{81.5}
\expandafter\def\csname res@nn-dinov2-leak000@nn_same_photo\endcsname{0.0}
\expandafter\def\csname res@nn-dinov2-leak000@nn_same_photo_originals\endcsname{0.0}
\expandafter\def\csname res@nn-dinov2-leak000@knn1_acc\endcsname{80.0}
\expandafter\def\csname res@nn-dinov2-leak000@knn1_acc_originals\endcsname{79.4}
\expandafter\def\csname res@nn-dinov2-leak000@knn1_acc_unseen\endcsname{80.7}
\expandafter\def\csname res@nn-dinov2-leak025@nn_same_photo\endcsname{10.0}
\expandafter\def\csname res@nn-dinov2-leak025@nn_same_photo_originals\endcsname{27.0}
\expandafter\def\csname res@nn-dinov2-leak025@knn1_acc\endcsname{83.1}
\expandafter\def\csname res@nn-dinov2-leak025@knn1_acc_originals\endcsname{85.7}
\expandafter\def\csname res@nn-dinov2-leak025@knn1_acc_unseen\endcsname{81.5}
\expandafter\def\csname res@nn-dinov2-leak050@nn_same_photo\endcsname{24.2}
\expandafter\def\csname res@nn-dinov2-leak050@nn_same_photo_originals\endcsname{51.6}
\expandafter\def\csname res@nn-dinov2-leak050@knn1_acc\endcsname{84.2}
\expandafter\def\csname res@nn-dinov2-leak050@knn1_acc_originals\endcsname{90.5}
\expandafter\def\csname res@nn-dinov2-leak050@knn1_acc_unseen\endcsname{82.2}
\expandafter\def\csname res@nn-dinov2-leak075@nn_same_photo\endcsname{48.1}
\expandafter\def\csname res@nn-dinov2-leak075@nn_same_photo_originals\endcsname{76.2}
\expandafter\def\csname res@nn-dinov2-leak075@knn1_acc\endcsname{89.9}
\expandafter\def\csname res@nn-dinov2-leak075@knn1_acc_originals\endcsname{95.2}
\expandafter\def\csname res@nn-dinov2-leak075@knn1_acc_unseen\endcsname{82.2}
\expandafter\def\csname res@nn-dinov2-leak100@nn_same_photo\endcsname{93.9}
\expandafter\def\csname res@nn-dinov2-leak100@nn_same_photo_originals\endcsname{100.0}
\expandafter\def\csname res@nn-dinov2-leak100@knn1_acc\endcsname{99.4}
\expandafter\def\csname res@nn-dinov2-leak100@knn1_acc_originals\endcsname{100.0}
\expandafter\def\csname res@nn-dinov2-leak100@knn1_acc_unseen\endcsname{81.5}
\expandafter\def\csname res@nn-dinov2-photo@nn_same_photo\endcsname{0.0}
\expandafter\def\csname res@nn-dinov2-photo@nn_same_photo_originals\endcsname{0.0}
\expandafter\def\csname res@nn-dinov2-photo@knn1_acc\endcsname{80.0}
\expandafter\def\csname res@nn-dinov2-photo@knn1_acc_originals\endcsname{79.4}
\expandafter\def\csname res@nn-dinov2-photo@knn1_acc_unseen\endcsname{80.7}
\expandafter\def\csname res@nn-sscd-hash@nn_same_photo\endcsname{91.1}
\expandafter\def\csname res@nn-sscd-hash@nn_same_photo_originals\endcsname{100.0}
\expandafter\def\csname res@nn-sscd-hash@knn1_acc\endcsname{97.8}
\expandafter\def\csname res@nn-sscd-hash@knn1_acc_originals\endcsname{100.0}
\expandafter\def\csname res@nn-sscd-hash@knn1_acc_unseen\endcsname{78.5}
\expandafter\def\csname res@nn-sscd-image@nn_same_photo\endcsname{94.8}
\expandafter\def\csname res@nn-sscd-image@nn_same_photo_originals\endcsname{100.0}
\expandafter\def\csname res@nn-sscd-image@knn1_acc\endcsname{98.7}
\expandafter\def\csname res@nn-sscd-image@knn1_acc_originals\endcsname{100.0}
\expandafter\def\csname res@nn-sscd-image@knn1_acc_unseen\endcsname{79.3}
\expandafter\def\csname res@nn-sscd-leak000@nn_same_photo\endcsname{0.0}
\expandafter\def\csname res@nn-sscd-leak000@nn_same_photo_originals\endcsname{0.0}
\expandafter\def\csname res@nn-sscd-leak000@knn1_acc\endcsname{75.6}
\expandafter\def\csname res@nn-sscd-leak000@knn1_acc_originals\endcsname{80.2}
\expandafter\def\csname res@nn-sscd-leak000@knn1_acc_unseen\endcsname{79.3}
\expandafter\def\csname res@nn-sscd-leak025@nn_same_photo\endcsname{10.1}
\expandafter\def\csname res@nn-sscd-leak025@nn_same_photo_originals\endcsname{27.0}
\expandafter\def\csname res@nn-sscd-leak025@knn1_acc\endcsname{79.1}
\expandafter\def\csname res@nn-sscd-leak025@knn1_acc_originals\endcsname{88.1}
\expandafter\def\csname res@nn-sscd-leak025@knn1_acc_unseen\endcsname{79.3}
\expandafter\def\csname res@nn-sscd-leak050@nn_same_photo\endcsname{24.5}
\expandafter\def\csname res@nn-sscd-leak050@nn_same_photo_originals\endcsname{51.6}
\expandafter\def\csname res@nn-sscd-leak050@knn1_acc\endcsname{82.6}
\expandafter\def\csname res@nn-sscd-leak050@knn1_acc_originals\endcsname{92.9}
\expandafter\def\csname res@nn-sscd-leak050@knn1_acc_unseen\endcsname{79.3}
\expandafter\def\csname res@nn-sscd-leak075@nn_same_photo\endcsname{48.4}
\expandafter\def\csname res@nn-sscd-leak075@nn_same_photo_originals\endcsname{76.2}
\expandafter\def\csname res@nn-sscd-leak075@knn1_acc\endcsname{89.0}
\expandafter\def\csname res@nn-sscd-leak075@knn1_acc_originals\endcsname{96.8}
\expandafter\def\csname res@nn-sscd-leak075@knn1_acc_unseen\endcsname{80.0}
\expandafter\def\csname res@nn-sscd-leak100@nn_same_photo\endcsname{94.7}
\expandafter\def\csname res@nn-sscd-leak100@nn_same_photo_originals\endcsname{100.0}
\expandafter\def\csname res@nn-sscd-leak100@knn1_acc\endcsname{98.5}
\expandafter\def\csname res@nn-sscd-leak100@knn1_acc_originals\endcsname{100.0}
\expandafter\def\csname res@nn-sscd-leak100@knn1_acc_unseen\endcsname{79.3}
\expandafter\def\csname res@nn-sscd-photo@nn_same_photo\endcsname{0.0}
\expandafter\def\csname res@nn-sscd-photo@nn_same_photo_originals\endcsname{0.0}
\expandafter\def\csname res@nn-sscd-photo@knn1_acc\endcsname{75.6}
\expandafter\def\csname res@nn-sscd-photo@knn1_acc_originals\endcsname{80.2}
\expandafter\def\csname res@nn-sscd-photo@knn1_acc_unseen\endcsname{79.3}
\expandafter\def\csname res@nnm-biomedclip-BiomedCLIPprobe-hash@acc\endcsname{87.8}
\expandafter\def\csname res@nnm-biomedclip-BiomedCLIPprobe-hash@acc_nn_same_photo\endcsname{89.2}
\expandafter\def\csname res@nnm-biomedclip-BiomedCLIPprobe-hash@acc_nn_other_photo\endcsname{81.8}
\expandafter\def\csname res@nnm-biomedclip-BiomedCLIPprobe-image@acc\endcsname{89.2}
\expandafter\def\csname res@nnm-biomedclip-BiomedCLIPprobe-image@acc_nn_same_photo\endcsname{90.3}
\expandafter\def\csname res@nnm-biomedclip-BiomedCLIPprobe-image@acc_nn_other_photo\endcsname{80.4}
\expandafter\def\csname res@nnm-biomedclip-BiomedCLIPprobe-leak000@acc\endcsname{80.1}
\expandafter\def\csname res@nnm-biomedclip-BiomedCLIPprobe-leak000@acc_nn_same_photo\endcsname{--}
\expandafter\def\csname res@nnm-biomedclip-BiomedCLIPprobe-leak000@acc_nn_other_photo\endcsname{80.1}
\expandafter\def\csname res@nnm-biomedclip-BiomedCLIPprobe-leak025@acc\endcsname{81.3}
\expandafter\def\csname res@nnm-biomedclip-BiomedCLIPprobe-leak025@acc_nn_same_photo\endcsname{87.5}
\expandafter\def\csname res@nnm-biomedclip-BiomedCLIPprobe-leak025@acc_nn_other_photo\endcsname{80.8}
\expandafter\def\csname res@nnm-biomedclip-BiomedCLIPprobe-leak050@acc\endcsname{82.5}
\expandafter\def\csname res@nnm-biomedclip-BiomedCLIPprobe-leak050@acc_nn_same_photo\endcsname{90.1}
\expandafter\def\csname res@nnm-biomedclip-BiomedCLIPprobe-leak050@acc_nn_other_photo\endcsname{80.2}
\expandafter\def\csname res@nnm-biomedclip-BiomedCLIPprobe-leak075@acc\endcsname{85.0}
\expandafter\def\csname res@nnm-biomedclip-BiomedCLIPprobe-leak075@acc_nn_same_photo\endcsname{88.9}
\expandafter\def\csname res@nnm-biomedclip-BiomedCLIPprobe-leak075@acc_nn_other_photo\endcsname{81.6}
\expandafter\def\csname res@nnm-biomedclip-BiomedCLIPprobe-leak100@acc\endcsname{88.1}
\expandafter\def\csname res@nnm-biomedclip-BiomedCLIPprobe-leak100@acc_nn_same_photo\endcsname{89.3}
\expandafter\def\csname res@nnm-biomedclip-BiomedCLIPprobe-leak100@acc_nn_other_photo\endcsname{79.0}
\expandafter\def\csname res@nnm-biomedclip-BiomedCLIPprobe-photo@acc\endcsname{80.1}
\expandafter\def\csname res@nnm-biomedclip-BiomedCLIPprobe-photo@acc_nn_same_photo\endcsname{--}
\expandafter\def\csname res@nnm-biomedclip-BiomedCLIPprobe-photo@acc_nn_other_photo\endcsname{80.1}
\expandafter\def\csname res@nnm-biomedclip-CustomCNN-hash@acc\endcsname{98.5}
\expandafter\def\csname res@nnm-biomedclip-CustomCNN-hash@acc_nn_same_photo\endcsname{99.0}
\expandafter\def\csname res@nnm-biomedclip-CustomCNN-hash@acc_nn_other_photo\endcsname{96.2}
\expandafter\def\csname res@nnm-biomedclip-CustomCNN-image@acc\endcsname{98.8}
\expandafter\def\csname res@nnm-biomedclip-CustomCNN-image@acc_nn_same_photo\endcsname{99.3}
\expandafter\def\csname res@nnm-biomedclip-CustomCNN-image@acc_nn_other_photo\endcsname{94.9}
\expandafter\def\csname res@nnm-biomedclip-CustomCNN-photo@acc\endcsname{70.2}
\expandafter\def\csname res@nnm-biomedclip-CustomCNN-photo@acc_nn_same_photo\endcsname{--}
\expandafter\def\csname res@nnm-biomedclip-CustomCNN-photo@acc_nn_other_photo\endcsname{70.2}
\expandafter\def\csname res@nnm-biomedclip-DINOv2probe-hash@acc\endcsname{97.0}
\expandafter\def\csname res@nnm-biomedclip-DINOv2probe-hash@acc_nn_same_photo\endcsname{98.0}
\expandafter\def\csname res@nnm-biomedclip-DINOv2probe-hash@acc_nn_other_photo\endcsname{92.6}
\expandafter\def\csname res@nnm-biomedclip-DINOv2probe-image@acc\endcsname{98.0}
\expandafter\def\csname res@nnm-biomedclip-DINOv2probe-image@acc_nn_same_photo\endcsname{98.6}
\expandafter\def\csname res@nnm-biomedclip-DINOv2probe-image@acc_nn_other_photo\endcsname{92.7}
\expandafter\def\csname res@nnm-biomedclip-DINOv2probe-leak000@acc\endcsname{88.0}
\expandafter\def\csname res@nnm-biomedclip-DINOv2probe-leak000@acc_nn_same_photo\endcsname{--}
\expandafter\def\csname res@nnm-biomedclip-DINOv2probe-leak000@acc_nn_other_photo\endcsname{88.0}
\expandafter\def\csname res@nnm-biomedclip-DINOv2probe-leak025@acc\endcsname{88.3}
\expandafter\def\csname res@nnm-biomedclip-DINOv2probe-leak025@acc_nn_same_photo\endcsname{97.2}
\expandafter\def\csname res@nnm-biomedclip-DINOv2probe-leak025@acc_nn_other_photo\endcsname{87.5}
\expandafter\def\csname res@nnm-biomedclip-DINOv2probe-leak050@acc\endcsname{88.2}
\expandafter\def\csname res@nnm-biomedclip-DINOv2probe-leak050@acc_nn_same_photo\endcsname{96.9}
\expandafter\def\csname res@nnm-biomedclip-DINOv2probe-leak050@acc_nn_other_photo\endcsname{85.5}
\expandafter\def\csname res@nnm-biomedclip-DINOv2probe-leak075@acc\endcsname{91.6}
\expandafter\def\csname res@nnm-biomedclip-DINOv2probe-leak075@acc_nn_same_photo\endcsname{96.4}
\expandafter\def\csname res@nnm-biomedclip-DINOv2probe-leak075@acc_nn_other_photo\endcsname{87.5}
\expandafter\def\csname res@nnm-biomedclip-DINOv2probe-leak100@acc\endcsname{95.9}
\expandafter\def\csname res@nnm-biomedclip-DINOv2probe-leak100@acc_nn_same_photo\endcsname{96.3}
\expandafter\def\csname res@nnm-biomedclip-DINOv2probe-leak100@acc_nn_other_photo\endcsname{92.2}
\expandafter\def\csname res@nnm-biomedclip-DINOv2probe-photo@acc\endcsname{88.0}
\expandafter\def\csname res@nnm-biomedclip-DINOv2probe-photo@acc_nn_same_photo\endcsname{--}
\expandafter\def\csname res@nnm-biomedclip-DINOv2probe-photo@acc_nn_other_photo\endcsname{88.0}
\expandafter\def\csname res@nnm-biomedclip-EfficientNetB0-hash@acc\endcsname{92.6}
\expandafter\def\csname res@nnm-biomedclip-EfficientNetB0-hash@acc_nn_same_photo\endcsname{94.0}
\expandafter\def\csname res@nnm-biomedclip-EfficientNetB0-hash@acc_nn_other_photo\endcsname{86.3}
\expandafter\def\csname res@nnm-biomedclip-EfficientNetB0-image@acc\endcsname{94.5}
\expandafter\def\csname res@nnm-biomedclip-EfficientNetB0-image@acc_nn_same_photo\endcsname{95.5}
\expandafter\def\csname res@nnm-biomedclip-EfficientNetB0-image@acc_nn_other_photo\endcsname{86.2}
\expandafter\def\csname res@nnm-biomedclip-EfficientNetB0-leak000@acc\endcsname{79.3}
\expandafter\def\csname res@nnm-biomedclip-EfficientNetB0-leak000@acc_nn_same_photo\endcsname{--}
\expandafter\def\csname res@nnm-biomedclip-EfficientNetB0-leak000@acc_nn_other_photo\endcsname{79.3}
\expandafter\def\csname res@nnm-biomedclip-EfficientNetB0-leak025@acc\endcsname{75.7}
\expandafter\def\csname res@nnm-biomedclip-EfficientNetB0-leak025@acc_nn_same_photo\endcsname{92.9}
\expandafter\def\csname res@nnm-biomedclip-EfficientNetB0-leak025@acc_nn_other_photo\endcsname{74.0}
\expandafter\def\csname res@nnm-biomedclip-EfficientNetB0-leak050@acc\endcsname{76.5}
\expandafter\def\csname res@nnm-biomedclip-EfficientNetB0-leak050@acc_nn_same_photo\endcsname{89.2}
\expandafter\def\csname res@nnm-biomedclip-EfficientNetB0-leak050@acc_nn_other_photo\endcsname{72.5}
\expandafter\def\csname res@nnm-biomedclip-EfficientNetB0-leak075@acc\endcsname{81.3}
\expandafter\def\csname res@nnm-biomedclip-EfficientNetB0-leak075@acc_nn_same_photo\endcsname{88.9}
\expandafter\def\csname res@nnm-biomedclip-EfficientNetB0-leak075@acc_nn_other_photo\endcsname{74.8}
\expandafter\def\csname res@nnm-biomedclip-EfficientNetB0-leak100@acc\endcsname{94.3}
\expandafter\def\csname res@nnm-biomedclip-EfficientNetB0-leak100@acc_nn_same_photo\endcsname{95.1}
\expandafter\def\csname res@nnm-biomedclip-EfficientNetB0-leak100@acc_nn_other_photo\endcsname{87.1}
\expandafter\def\csname res@nnm-biomedclip-EfficientNetB0-photo@acc\endcsname{79.3}
\expandafter\def\csname res@nnm-biomedclip-EfficientNetB0-photo@acc_nn_same_photo\endcsname{--}
\expandafter\def\csname res@nnm-biomedclip-EfficientNetB0-photo@acc_nn_other_photo\endcsname{79.3}
\expandafter\def\csname res@nnm-biomedclip-ResNet50-hash@acc\endcsname{93.8}
\expandafter\def\csname res@nnm-biomedclip-ResNet50-hash@acc_nn_same_photo\endcsname{94.8}
\expandafter\def\csname res@nnm-biomedclip-ResNet50-hash@acc_nn_other_photo\endcsname{89.0}
\expandafter\def\csname res@nnm-biomedclip-ResNet50-image@acc\endcsname{95.3}
\expandafter\def\csname res@nnm-biomedclip-ResNet50-image@acc_nn_same_photo\endcsname{96.2}
\expandafter\def\csname res@nnm-biomedclip-ResNet50-image@acc_nn_other_photo\endcsname{87.1}
\expandafter\def\csname res@nnm-biomedclip-ResNet50-leak000@acc\endcsname{79.8}
\expandafter\def\csname res@nnm-biomedclip-ResNet50-leak000@acc_nn_same_photo\endcsname{--}
\expandafter\def\csname res@nnm-biomedclip-ResNet50-leak000@acc_nn_other_photo\endcsname{79.8}
\expandafter\def\csname res@nnm-biomedclip-ResNet50-leak025@acc\endcsname{79.2}
\expandafter\def\csname res@nnm-biomedclip-ResNet50-leak025@acc_nn_same_photo\endcsname{91.0}
\expandafter\def\csname res@nnm-biomedclip-ResNet50-leak025@acc_nn_other_photo\endcsname{78.0}
\expandafter\def\csname res@nnm-biomedclip-ResNet50-leak050@acc\endcsname{80.8}
\expandafter\def\csname res@nnm-biomedclip-ResNet50-leak050@acc_nn_same_photo\endcsname{94.4}
\expandafter\def\csname res@nnm-biomedclip-ResNet50-leak050@acc_nn_other_photo\endcsname{76.4}
\expandafter\def\csname res@nnm-biomedclip-ResNet50-leak075@acc\endcsname{88.0}
\expandafter\def\csname res@nnm-biomedclip-ResNet50-leak075@acc_nn_same_photo\endcsname{93.1}
\expandafter\def\csname res@nnm-biomedclip-ResNet50-leak075@acc_nn_other_photo\endcsname{83.7}
\expandafter\def\csname res@nnm-biomedclip-ResNet50-leak100@acc\endcsname{90.4}
\expandafter\def\csname res@nnm-biomedclip-ResNet50-leak100@acc_nn_same_photo\endcsname{91.7}
\expandafter\def\csname res@nnm-biomedclip-ResNet50-leak100@acc_nn_other_photo\endcsname{79.0}
\expandafter\def\csname res@nnm-biomedclip-ResNet50-photo@acc\endcsname{79.8}
\expandafter\def\csname res@nnm-biomedclip-ResNet50-photo@acc_nn_same_photo\endcsname{--}
\expandafter\def\csname res@nnm-biomedclip-ResNet50-photo@acc_nn_other_photo\endcsname{79.8}
\expandafter\def\csname res@nnm-dinov2-BiomedCLIPprobe-hash@acc\endcsname{87.8}
\expandafter\def\csname res@nnm-dinov2-BiomedCLIPprobe-hash@acc_nn_same_photo\endcsname{88.3}
\expandafter\def\csname res@nnm-dinov2-BiomedCLIPprobe-hash@acc_nn_other_photo\endcsname{82.2}
\expandafter\def\csname res@nnm-dinov2-BiomedCLIPprobe-image@acc\endcsname{89.2}
\expandafter\def\csname res@nnm-dinov2-BiomedCLIPprobe-image@acc_nn_same_photo\endcsname{89.5}
\expandafter\def\csname res@nnm-dinov2-BiomedCLIPprobe-image@acc_nn_other_photo\endcsname{85.0}
\expandafter\def\csname res@nnm-dinov2-BiomedCLIPprobe-leak000@acc\endcsname{80.1}
\expandafter\def\csname res@nnm-dinov2-BiomedCLIPprobe-leak000@acc_nn_same_photo\endcsname{--}
\expandafter\def\csname res@nnm-dinov2-BiomedCLIPprobe-leak000@acc_nn_other_photo\endcsname{80.1}
\expandafter\def\csname res@nnm-dinov2-BiomedCLIPprobe-leak025@acc\endcsname{81.3}
\expandafter\def\csname res@nnm-dinov2-BiomedCLIPprobe-leak025@acc_nn_same_photo\endcsname{87.4}
\expandafter\def\csname res@nnm-dinov2-BiomedCLIPprobe-leak025@acc_nn_other_photo\endcsname{80.8}
\expandafter\def\csname res@nnm-dinov2-BiomedCLIPprobe-leak050@acc\endcsname{82.5}
\expandafter\def\csname res@nnm-dinov2-BiomedCLIPprobe-leak050@acc_nn_same_photo\endcsname{89.7}
\expandafter\def\csname res@nnm-dinov2-BiomedCLIPprobe-leak050@acc_nn_other_photo\endcsname{80.2}
\expandafter\def\csname res@nnm-dinov2-BiomedCLIPprobe-leak075@acc\endcsname{85.0}
\expandafter\def\csname res@nnm-dinov2-BiomedCLIPprobe-leak075@acc_nn_same_photo\endcsname{88.6}
\expandafter\def\csname res@nnm-dinov2-BiomedCLIPprobe-leak075@acc_nn_other_photo\endcsname{81.7}
\expandafter\def\csname res@nnm-dinov2-BiomedCLIPprobe-leak100@acc\endcsname{88.1}
\expandafter\def\csname res@nnm-dinov2-BiomedCLIPprobe-leak100@acc_nn_same_photo\endcsname{88.6}
\expandafter\def\csname res@nnm-dinov2-BiomedCLIPprobe-leak100@acc_nn_other_photo\endcsname{80.9}
\expandafter\def\csname res@nnm-dinov2-BiomedCLIPprobe-photo@acc\endcsname{80.1}
\expandafter\def\csname res@nnm-dinov2-BiomedCLIPprobe-photo@acc_nn_same_photo\endcsname{--}
\expandafter\def\csname res@nnm-dinov2-BiomedCLIPprobe-photo@acc_nn_other_photo\endcsname{80.1}
\expandafter\def\csname res@nnm-dinov2-CustomCNN-hash@acc\endcsname{98.5}
\expandafter\def\csname res@nnm-dinov2-CustomCNN-hash@acc_nn_same_photo\endcsname{98.7}
\expandafter\def\csname res@nnm-dinov2-CustomCNN-hash@acc_nn_other_photo\endcsname{95.0}
\expandafter\def\csname res@nnm-dinov2-CustomCNN-image@acc\endcsname{98.8}
\expandafter\def\csname res@nnm-dinov2-CustomCNN-image@acc_nn_same_photo\endcsname{99.1}
\expandafter\def\csname res@nnm-dinov2-CustomCNN-image@acc_nn_other_photo\endcsname{94.2}
\expandafter\def\csname res@nnm-dinov2-CustomCNN-photo@acc\endcsname{70.2}
\expandafter\def\csname res@nnm-dinov2-CustomCNN-photo@acc_nn_same_photo\endcsname{--}
\expandafter\def\csname res@nnm-dinov2-CustomCNN-photo@acc_nn_other_photo\endcsname{70.2}
\expandafter\def\csname res@nnm-dinov2-DINOv2probe-hash@acc\endcsname{97.0}
\expandafter\def\csname res@nnm-dinov2-DINOv2probe-hash@acc_nn_same_photo\endcsname{97.7}
\expandafter\def\csname res@nnm-dinov2-DINOv2probe-hash@acc_nn_other_photo\endcsname{89.3}
\expandafter\def\csname res@nnm-dinov2-DINOv2probe-image@acc\endcsname{98.0}
\expandafter\def\csname res@nnm-dinov2-DINOv2probe-image@acc_nn_same_photo\endcsname{98.2}
\expandafter\def\csname res@nnm-dinov2-DINOv2probe-image@acc_nn_other_photo\endcsname{94.7}
\expandafter\def\csname res@nnm-dinov2-DINOv2probe-leak000@acc\endcsname{88.0}
\expandafter\def\csname res@nnm-dinov2-DINOv2probe-leak000@acc_nn_same_photo\endcsname{--}
\expandafter\def\csname res@nnm-dinov2-DINOv2probe-leak000@acc_nn_other_photo\endcsname{88.0}
\expandafter\def\csname res@nnm-dinov2-DINOv2probe-leak025@acc\endcsname{88.3}
\expandafter\def\csname res@nnm-dinov2-DINOv2probe-leak025@acc_nn_same_photo\endcsname{97.0}
\expandafter\def\csname res@nnm-dinov2-DINOv2probe-leak025@acc_nn_other_photo\endcsname{87.4}
\expandafter\def\csname res@nnm-dinov2-DINOv2probe-leak050@acc\endcsname{88.2}
\expandafter\def\csname res@nnm-dinov2-DINOv2probe-leak050@acc_nn_same_photo\endcsname{96.4}
\expandafter\def\csname res@nnm-dinov2-DINOv2probe-leak050@acc_nn_other_photo\endcsname{85.5}
\expandafter\def\csname res@nnm-dinov2-DINOv2probe-leak075@acc\endcsname{91.6}
\expandafter\def\csname res@nnm-dinov2-DINOv2probe-leak075@acc_nn_same_photo\endcsname{96.1}
\expandafter\def\csname res@nnm-dinov2-DINOv2probe-leak075@acc_nn_other_photo\endcsname{87.6}
\expandafter\def\csname res@nnm-dinov2-DINOv2probe-leak100@acc\endcsname{95.9}
\expandafter\def\csname res@nnm-dinov2-DINOv2probe-leak100@acc_nn_same_photo\endcsname{95.8}
\expandafter\def\csname res@nnm-dinov2-DINOv2probe-leak100@acc_nn_other_photo\endcsname{96.8}
\expandafter\def\csname res@nnm-dinov2-DINOv2probe-photo@acc\endcsname{88.0}
\expandafter\def\csname res@nnm-dinov2-DINOv2probe-photo@acc_nn_same_photo\endcsname{--}
\expandafter\def\csname res@nnm-dinov2-DINOv2probe-photo@acc_nn_other_photo\endcsname{88.0}
\expandafter\def\csname res@nnm-dinov2-EfficientNetB0-hash@acc\endcsname{92.6}
\expandafter\def\csname res@nnm-dinov2-EfficientNetB0-hash@acc_nn_same_photo\endcsname{93.1}
\expandafter\def\csname res@nnm-dinov2-EfficientNetB0-hash@acc_nn_other_photo\endcsname{86.6}
\expandafter\def\csname res@nnm-dinov2-EfficientNetB0-image@acc\endcsname{94.5}
\expandafter\def\csname res@nnm-dinov2-EfficientNetB0-image@acc_nn_same_photo\endcsname{94.8}
\expandafter\def\csname res@nnm-dinov2-EfficientNetB0-image@acc_nn_other_photo\endcsname{90.3}
\expandafter\def\csname res@nnm-dinov2-EfficientNetB0-leak000@acc\endcsname{79.3}
\expandafter\def\csname res@nnm-dinov2-EfficientNetB0-leak000@acc_nn_same_photo\endcsname{--}
\expandafter\def\csname res@nnm-dinov2-EfficientNetB0-leak000@acc_nn_other_photo\endcsname{79.3}
\expandafter\def\csname res@nnm-dinov2-EfficientNetB0-leak025@acc\endcsname{75.7}
\expandafter\def\csname res@nnm-dinov2-EfficientNetB0-leak025@acc_nn_same_photo\endcsname{93.3}
\expandafter\def\csname res@nnm-dinov2-EfficientNetB0-leak025@acc_nn_other_photo\endcsname{73.8}
\expandafter\def\csname res@nnm-dinov2-EfficientNetB0-leak050@acc\endcsname{76.5}
\expandafter\def\csname res@nnm-dinov2-EfficientNetB0-leak050@acc_nn_same_photo\endcsname{89.0}
\expandafter\def\csname res@nnm-dinov2-EfficientNetB0-leak050@acc_nn_other_photo\endcsname{72.4}
\expandafter\def\csname res@nnm-dinov2-EfficientNetB0-leak075@acc\endcsname{81.3}
\expandafter\def\csname res@nnm-dinov2-EfficientNetB0-leak075@acc_nn_same_photo\endcsname{88.5}
\expandafter\def\csname res@nnm-dinov2-EfficientNetB0-leak075@acc_nn_other_photo\endcsname{74.7}
\expandafter\def\csname res@nnm-dinov2-EfficientNetB0-leak100@acc\endcsname{94.3}
\expandafter\def\csname res@nnm-dinov2-EfficientNetB0-leak100@acc_nn_same_photo\endcsname{94.6}
\expandafter\def\csname res@nnm-dinov2-EfficientNetB0-leak100@acc_nn_other_photo\endcsname{90.6}
\expandafter\def\csname res@nnm-dinov2-EfficientNetB0-photo@acc\endcsname{79.3}
\expandafter\def\csname res@nnm-dinov2-EfficientNetB0-photo@acc_nn_same_photo\endcsname{--}
\expandafter\def\csname res@nnm-dinov2-EfficientNetB0-photo@acc_nn_other_photo\endcsname{79.3}
\expandafter\def\csname res@nnm-dinov2-ResNet50-hash@acc\endcsname{93.8}
\expandafter\def\csname res@nnm-dinov2-ResNet50-hash@acc_nn_same_photo\endcsname{94.3}
\expandafter\def\csname res@nnm-dinov2-ResNet50-hash@acc_nn_other_photo\endcsname{88.3}
\expandafter\def\csname res@nnm-dinov2-ResNet50-image@acc\endcsname{95.3}
\expandafter\def\csname res@nnm-dinov2-ResNet50-image@acc_nn_same_photo\endcsname{95.9}
\expandafter\def\csname res@nnm-dinov2-ResNet50-image@acc_nn_other_photo\endcsname{86.0}
\expandafter\def\csname res@nnm-dinov2-ResNet50-leak000@acc\endcsname{79.8}
\expandafter\def\csname res@nnm-dinov2-ResNet50-leak000@acc_nn_same_photo\endcsname{--}
\expandafter\def\csname res@nnm-dinov2-ResNet50-leak000@acc_nn_other_photo\endcsname{79.8}
\expandafter\def\csname res@nnm-dinov2-ResNet50-leak025@acc\endcsname{79.2}
\expandafter\def\csname res@nnm-dinov2-ResNet50-leak025@acc_nn_same_photo\endcsname{92.3}
\expandafter\def\csname res@nnm-dinov2-ResNet50-leak025@acc_nn_other_photo\endcsname{77.7}
\expandafter\def\csname res@nnm-dinov2-ResNet50-leak050@acc\endcsname{80.8}
\expandafter\def\csname res@nnm-dinov2-ResNet50-leak050@acc_nn_same_photo\endcsname{94.8}
\expandafter\def\csname res@nnm-dinov2-ResNet50-leak050@acc_nn_other_photo\endcsname{76.0}
\expandafter\def\csname res@nnm-dinov2-ResNet50-leak075@acc\endcsname{88.0}
\expandafter\def\csname res@nnm-dinov2-ResNet50-leak075@acc_nn_same_photo\endcsname{93.4}
\expandafter\def\csname res@nnm-dinov2-ResNet50-leak075@acc_nn_other_photo\endcsname{83.1}
\expandafter\def\csname res@nnm-dinov2-ResNet50-leak100@acc\endcsname{90.4}
\expandafter\def\csname res@nnm-dinov2-ResNet50-leak100@acc_nn_same_photo\endcsname{90.9}
\expandafter\def\csname res@nnm-dinov2-ResNet50-leak100@acc_nn_other_photo\endcsname{82.4}
\expandafter\def\csname res@nnm-dinov2-ResNet50-photo@acc\endcsname{79.8}
\expandafter\def\csname res@nnm-dinov2-ResNet50-photo@acc_nn_same_photo\endcsname{--}
\expandafter\def\csname res@nnm-dinov2-ResNet50-photo@acc_nn_other_photo\endcsname{79.8}
\expandafter\def\csname res@nnm-sscd-BiomedCLIPprobe-hash@acc\endcsname{87.8}
\expandafter\def\csname res@nnm-sscd-BiomedCLIPprobe-hash@acc_nn_same_photo\endcsname{88.5}
\expandafter\def\csname res@nnm-sscd-BiomedCLIPprobe-hash@acc_nn_other_photo\endcsname{80.7}
\expandafter\def\csname res@nnm-sscd-BiomedCLIPprobe-image@acc\endcsname{89.2}
\expandafter\def\csname res@nnm-sscd-BiomedCLIPprobe-image@acc_nn_same_photo\endcsname{89.9}
\expandafter\def\csname res@nnm-sscd-BiomedCLIPprobe-image@acc_nn_other_photo\endcsname{77.4}
\expandafter\def\csname res@nnm-sscd-BiomedCLIPprobe-leak000@acc\endcsname{80.1}
\expandafter\def\csname res@nnm-sscd-BiomedCLIPprobe-leak000@acc_nn_same_photo\endcsname{--}
\expandafter\def\csname res@nnm-sscd-BiomedCLIPprobe-leak000@acc_nn_other_photo\endcsname{80.1}
\expandafter\def\csname res@nnm-sscd-BiomedCLIPprobe-leak025@acc\endcsname{81.3}
\expandafter\def\csname res@nnm-sscd-BiomedCLIPprobe-leak025@acc_nn_same_photo\endcsname{88.1}
\expandafter\def\csname res@nnm-sscd-BiomedCLIPprobe-leak025@acc_nn_other_photo\endcsname{80.7}
\expandafter\def\csname res@nnm-sscd-BiomedCLIPprobe-leak050@acc\endcsname{82.5}
\expandafter\def\csname res@nnm-sscd-BiomedCLIPprobe-leak050@acc_nn_same_photo\endcsname{89.9}
\expandafter\def\csname res@nnm-sscd-BiomedCLIPprobe-leak050@acc_nn_other_photo\endcsname{80.1}
\expandafter\def\csname res@nnm-sscd-BiomedCLIPprobe-leak075@acc\endcsname{85.0}
\expandafter\def\csname res@nnm-sscd-BiomedCLIPprobe-leak075@acc_nn_same_photo\endcsname{88.8}
\expandafter\def\csname res@nnm-sscd-BiomedCLIPprobe-leak075@acc_nn_other_photo\endcsname{81.5}
\expandafter\def\csname res@nnm-sscd-BiomedCLIPprobe-leak100@acc\endcsname{88.1}
\expandafter\def\csname res@nnm-sscd-BiomedCLIPprobe-leak100@acc_nn_same_photo\endcsname{89.0}
\expandafter\def\csname res@nnm-sscd-BiomedCLIPprobe-leak100@acc_nn_other_photo\endcsname{71.6}
\expandafter\def\csname res@nnm-sscd-BiomedCLIPprobe-photo@acc\endcsname{80.1}
\expandafter\def\csname res@nnm-sscd-BiomedCLIPprobe-photo@acc_nn_same_photo\endcsname{--}
\expandafter\def\csname res@nnm-sscd-BiomedCLIPprobe-photo@acc_nn_other_photo\endcsname{80.1}
\expandafter\def\csname res@nnm-sscd-CustomCNN-hash@acc\endcsname{98.5}
\expandafter\def\csname res@nnm-sscd-CustomCNN-hash@acc_nn_same_photo\endcsname{99.0}
\expandafter\def\csname res@nnm-sscd-CustomCNN-hash@acc_nn_other_photo\endcsname{92.4}
\expandafter\def\csname res@nnm-sscd-CustomCNN-image@acc\endcsname{98.8}
\expandafter\def\csname res@nnm-sscd-CustomCNN-image@acc_nn_same_photo\endcsname{99.2}
\expandafter\def\csname res@nnm-sscd-CustomCNN-image@acc_nn_other_photo\endcsname{93.0}
\expandafter\def\csname res@nnm-sscd-CustomCNN-photo@acc\endcsname{70.2}
\expandafter\def\csname res@nnm-sscd-CustomCNN-photo@acc_nn_same_photo\endcsname{--}
\expandafter\def\csname res@nnm-sscd-CustomCNN-photo@acc_nn_other_photo\endcsname{70.2}
\expandafter\def\csname res@nnm-sscd-DINOv2probe-hash@acc\endcsname{97.0}
\expandafter\def\csname res@nnm-sscd-DINOv2probe-hash@acc_nn_same_photo\endcsname{97.6}
\expandafter\def\csname res@nnm-sscd-DINOv2probe-hash@acc_nn_other_photo\endcsname{91.3}
\expandafter\def\csname res@nnm-sscd-DINOv2probe-image@acc\endcsname{98.0}
\expandafter\def\csname res@nnm-sscd-DINOv2probe-image@acc_nn_same_photo\endcsname{98.3}
\expandafter\def\csname res@nnm-sscd-DINOv2probe-image@acc_nn_other_photo\endcsname{92.5}
\expandafter\def\csname res@nnm-sscd-DINOv2probe-leak000@acc\endcsname{88.0}
\expandafter\def\csname res@nnm-sscd-DINOv2probe-leak000@acc_nn_same_photo\endcsname{--}
\expandafter\def\csname res@nnm-sscd-DINOv2probe-leak000@acc_nn_other_photo\endcsname{88.0}
\expandafter\def\csname res@nnm-sscd-DINOv2probe-leak025@acc\endcsname{88.3}
\expandafter\def\csname res@nnm-sscd-DINOv2probe-leak025@acc_nn_same_photo\endcsname{97.4}
\expandafter\def\csname res@nnm-sscd-DINOv2probe-leak025@acc_nn_other_photo\endcsname{87.4}
\expandafter\def\csname res@nnm-sscd-DINOv2probe-leak050@acc\endcsname{88.2}
\expandafter\def\csname res@nnm-sscd-DINOv2probe-leak050@acc_nn_same_photo\endcsname{96.5}
\expandafter\def\csname res@nnm-sscd-DINOv2probe-leak050@acc_nn_other_photo\endcsname{85.4}
\expandafter\def\csname res@nnm-sscd-DINOv2probe-leak075@acc\endcsname{91.6}
\expandafter\def\csname res@nnm-sscd-DINOv2probe-leak075@acc_nn_same_photo\endcsname{96.1}
\expandafter\def\csname res@nnm-sscd-DINOv2probe-leak075@acc_nn_other_photo\endcsname{87.5}
\expandafter\def\csname res@nnm-sscd-DINOv2probe-leak100@acc\endcsname{95.9}
\expandafter\def\csname res@nnm-sscd-DINOv2probe-leak100@acc_nn_same_photo\endcsname{96.2}
\expandafter\def\csname res@nnm-sscd-DINOv2probe-leak100@acc_nn_other_photo\endcsname{92.4}
\expandafter\def\csname res@nnm-sscd-DINOv2probe-photo@acc\endcsname{88.0}
\expandafter\def\csname res@nnm-sscd-DINOv2probe-photo@acc_nn_same_photo\endcsname{--}
\expandafter\def\csname res@nnm-sscd-DINOv2probe-photo@acc_nn_other_photo\endcsname{88.0}
\expandafter\def\csname res@nnm-sscd-EfficientNetB0-hash@acc\endcsname{92.6}
\expandafter\def\csname res@nnm-sscd-EfficientNetB0-hash@acc_nn_same_photo\endcsname{93.7}
\expandafter\def\csname res@nnm-sscd-EfficientNetB0-hash@acc_nn_other_photo\endcsname{81.4}
\expandafter\def\csname res@nnm-sscd-EfficientNetB0-image@acc\endcsname{94.5}
\expandafter\def\csname res@nnm-sscd-EfficientNetB0-image@acc_nn_same_photo\endcsname{95.0}
\expandafter\def\csname res@nnm-sscd-EfficientNetB0-image@acc_nn_other_photo\endcsname{85.5}
\expandafter\def\csname res@nnm-sscd-EfficientNetB0-leak000@acc\endcsname{79.3}
\expandafter\def\csname res@nnm-sscd-EfficientNetB0-leak000@acc_nn_same_photo\endcsname{--}
\expandafter\def\csname res@nnm-sscd-EfficientNetB0-leak000@acc_nn_other_photo\endcsname{79.3}
\expandafter\def\csname res@nnm-sscd-EfficientNetB0-leak025@acc\endcsname{75.7}
\expandafter\def\csname res@nnm-sscd-EfficientNetB0-leak025@acc_nn_same_photo\endcsname{92.6}
\expandafter\def\csname res@nnm-sscd-EfficientNetB0-leak025@acc_nn_other_photo\endcsname{73.8}
\expandafter\def\csname res@nnm-sscd-EfficientNetB0-leak050@acc\endcsname{76.5}
\expandafter\def\csname res@nnm-sscd-EfficientNetB0-leak050@acc_nn_same_photo\endcsname{89.4}
\expandafter\def\csname res@nnm-sscd-EfficientNetB0-leak050@acc_nn_other_photo\endcsname{72.1}
\expandafter\def\csname res@nnm-sscd-EfficientNetB0-leak075@acc\endcsname{81.3}
\expandafter\def\csname res@nnm-sscd-EfficientNetB0-leak075@acc_nn_same_photo\endcsname{89.3}
\expandafter\def\csname res@nnm-sscd-EfficientNetB0-leak075@acc_nn_other_photo\endcsname{73.8}
\expandafter\def\csname res@nnm-sscd-EfficientNetB0-leak100@acc\endcsname{94.3}
\expandafter\def\csname res@nnm-sscd-EfficientNetB0-leak100@acc_nn_same_photo\endcsname{94.9}
\expandafter\def\csname res@nnm-sscd-EfficientNetB0-leak100@acc_nn_other_photo\endcsname{83.5}
\expandafter\def\csname res@nnm-sscd-EfficientNetB0-photo@acc\endcsname{79.3}
\expandafter\def\csname res@nnm-sscd-EfficientNetB0-photo@acc_nn_same_photo\endcsname{--}
\expandafter\def\csname res@nnm-sscd-EfficientNetB0-photo@acc_nn_other_photo\endcsname{79.3}
\expandafter\def\csname res@nnm-sscd-ResNet50-hash@acc\endcsname{93.8}
\expandafter\def\csname res@nnm-sscd-ResNet50-hash@acc_nn_same_photo\endcsname{94.8}
\expandafter\def\csname res@nnm-sscd-ResNet50-hash@acc_nn_other_photo\endcsname{82.7}
\expandafter\def\csname res@nnm-sscd-ResNet50-image@acc\endcsname{95.3}
\expandafter\def\csname res@nnm-sscd-ResNet50-image@acc_nn_same_photo\endcsname{96.0}
\expandafter\def\csname res@nnm-sscd-ResNet50-image@acc_nn_other_photo\endcsname{83.5}
\expandafter\def\csname res@nnm-sscd-ResNet50-leak000@acc\endcsname{79.8}
\expandafter\def\csname res@nnm-sscd-ResNet50-leak000@acc_nn_same_photo\endcsname{--}
\expandafter\def\csname res@nnm-sscd-ResNet50-leak000@acc_nn_other_photo\endcsname{79.8}
\expandafter\def\csname res@nnm-sscd-ResNet50-leak025@acc\endcsname{79.2}
\expandafter\def\csname res@nnm-sscd-ResNet50-leak025@acc_nn_same_photo\endcsname{91.6}
\expandafter\def\csname res@nnm-sscd-ResNet50-leak025@acc_nn_other_photo\endcsname{77.8}
\expandafter\def\csname res@nnm-sscd-ResNet50-leak050@acc\endcsname{80.8}
\expandafter\def\csname res@nnm-sscd-ResNet50-leak050@acc_nn_same_photo\endcsname{94.1}
\expandafter\def\csname res@nnm-sscd-ResNet50-leak050@acc_nn_other_photo\endcsname{76.1}
\expandafter\def\csname res@nnm-sscd-ResNet50-leak075@acc\endcsname{88.0}
\expandafter\def\csname res@nnm-sscd-ResNet50-leak075@acc_nn_same_photo\endcsname{93.1}
\expandafter\def\csname res@nnm-sscd-ResNet50-leak075@acc_nn_other_photo\endcsname{83.3}
\expandafter\def\csname res@nnm-sscd-ResNet50-leak100@acc\endcsname{90.4}
\expandafter\def\csname res@nnm-sscd-ResNet50-leak100@acc_nn_same_photo\endcsname{91.3}
\expandafter\def\csname res@nnm-sscd-ResNet50-leak100@acc_nn_other_photo\endcsname{73.8}
\expandafter\def\csname res@nnm-sscd-ResNet50-photo@acc\endcsname{79.8}
\expandafter\def\csname res@nnm-sscd-ResNet50-photo@acc_nn_same_photo\endcsname{--}
\expandafter\def\csname res@nnm-sscd-ResNet50-photo@acc_nn_other_photo\endcsname{79.8}
\expandafter\def\csname res@sim-DINOv2@cos_within_photo\endcsname{0.73}
\expandafter\def\csname res@sim-DINOv2@cos_same_class_other_photo\endcsname{0.42}
\expandafter\def\csname res@sim-DINOv2@cos_other_class\endcsname{0.28}
\expandafter\def\csname res@sim-DINOv2@silhouette_photo\endcsname{0.150}
\expandafter\def\csname res@sim-DINOv2@silhouette_class\endcsname{0.098}
\expandafter\def\csname res@sim-DINOv2@copies_closer_to_own_original\endcsname{87}
\expandafter\def\csname res@sim-BiomedCLIP@cos_within_photo\endcsname{0.76}
\expandafter\def\csname res@sim-BiomedCLIP@cos_same_class_other_photo\endcsname{0.59}
\expandafter\def\csname res@sim-BiomedCLIP@cos_other_class\endcsname{0.50}
\expandafter\def\csname res@sim-BiomedCLIP@silhouette_photo\endcsname{0.026}
\expandafter\def\csname res@sim-BiomedCLIP@silhouette_class\endcsname{0.090}
\expandafter\def\csname res@sim-BiomedCLIP@copies_closer_to_own_original\endcsname{74}
\expandafter\def\csname res@thr-names-none@n_groups\endcsname{341}
\expandafter\def\csname res@thr-names-none@max_group_size\endcsname{28}
\expandafter\def\csname res@thr-names-none@mixed\endcsname{0}
\expandafter\def\csname res@thr-names-none@test_leak\endcsname{2.0}
\expandafter\def\csname res@thr-names-none@dev_leak\endcsname{3.1}
\expandafter\def\csname res@thr-names-none@n_test_photos\endcsname{49}
\expandafter\def\csname res@thr-names-0@n_groups\endcsname{340}
\expandafter\def\csname res@thr-names-0@max_group_size\endcsname{56}
\expandafter\def\csname res@thr-names-0@mixed\endcsname{0}
\expandafter\def\csname res@thr-names-0@test_leak\endcsname{4.1}
\expandafter\def\csname res@thr-names-0@dev_leak\endcsname{2.1}
\expandafter\def\csname res@thr-names-0@n_test_photos\endcsname{47}
\expandafter\def\csname res@thr-names-2@n_groups\endcsname{338}
\expandafter\def\csname res@thr-names-2@max_group_size\endcsname{84}
\expandafter\def\csname res@thr-names-2@mixed\endcsname{0}
\expandafter\def\csname res@thr-names-2@test_leak\endcsname{0.0}
\expandafter\def\csname res@thr-names-2@dev_leak\endcsname{2.1}
\expandafter\def\csname res@thr-names-2@n_test_photos\endcsname{47}
\expandafter\def\csname res@thr-names-4@n_groups\endcsname{336}
\expandafter\def\csname res@thr-names-4@max_group_size\endcsname{84}
\expandafter\def\csname res@thr-names-4@mixed\endcsname{0}
\expandafter\def\csname res@thr-names-4@test_leak\endcsname{2.0}
\expandafter\def\csname res@thr-names-4@dev_leak\endcsname{0.0}
\expandafter\def\csname res@thr-names-4@n_test_photos\endcsname{47}
\expandafter\def\csname res@thr-names-6@n_groups\endcsname{334}
\expandafter\def\csname res@thr-names-6@max_group_size\endcsname{84}
\expandafter\def\csname res@thr-names-6@mixed\endcsname{0}
\expandafter\def\csname res@thr-names-6@test_leak\endcsname{2.0}
\expandafter\def\csname res@thr-names-6@dev_leak\endcsname{0.0}
\expandafter\def\csname res@thr-names-6@n_test_photos\endcsname{47}
\expandafter\def\csname res@thr-names-8@n_groups\endcsname{323}
\expandafter\def\csname res@thr-names-8@max_group_size\endcsname{140}
\expandafter\def\csname res@thr-names-8@mixed\endcsname{1}
\expandafter\def\csname res@thr-names-8@test_leak\endcsname{0.0}
\expandafter\def\csname res@thr-names-8@dev_leak\endcsname{0.0}
\expandafter\def\csname res@thr-names-8@n_test_photos\endcsname{49}
\expandafter\def\csname res@thr-names-10@n_groups\endcsname{296}
\expandafter\def\csname res@thr-names-10@max_group_size\endcsname{868}
\expandafter\def\csname res@thr-names-10@mixed\endcsname{3}
\expandafter\def\csname res@thr-names-10@test_leak\endcsname{0.0}
\expandafter\def\csname res@thr-names-10@dev_leak\endcsname{0.0}
\expandafter\def\csname res@thr-names-10@n_test_photos\endcsname{60}
\expandafter\def\csname res@thr-names-12@n_groups\endcsname{201}
\expandafter\def\csname res@thr-names-12@max_group_size\endcsname{3{,}304}
\expandafter\def\csname res@thr-names-12@mixed\endcsname{7}
\expandafter\def\csname res@thr-names-12@test_leak\endcsname{0.0}
\expandafter\def\csname res@thr-names-12@dev_leak\endcsname{0.0}
\expandafter\def\csname res@thr-names-12@n_test_photos\endcsname{117}
\expandafter\def\csname res@thr-names-16@n_groups\endcsname{1}
\expandafter\def\csname res@thr-names-16@max_group_size\endcsname{9{,}548}
\expandafter\def\csname res@thr-names-16@mixed\endcsname{1}
\expandafter\def\csname res@thr-hashes-0@n_groups\endcsname{7068}
\expandafter\def\csname res@thr-hashes-0@max_group_size\endcsname{14}
\expandafter\def\csname res@thr-hashes-0@mixed\endcsname{0}
\expandafter\def\csname res@thr-hashes-0@test_leak\endcsname{100.0}
\expandafter\def\csname res@thr-hashes-0@dev_leak\endcsname{100.0}
\expandafter\def\csname res@thr-hashes-0@n_test_photos\endcsname{317}
\expandafter\def\csname res@thr-hashes-2@n_groups\endcsname{6626}
\expandafter\def\csname res@thr-hashes-2@max_group_size\endcsname{16}
\expandafter\def\csname res@thr-hashes-2@mixed\endcsname{0}
\expandafter\def\csname res@thr-hashes-2@test_leak\endcsname{100.0}
\expandafter\def\csname res@thr-hashes-2@dev_leak\endcsname{100.0}
\expandafter\def\csname res@thr-hashes-2@n_test_photos\endcsname{310}
\expandafter\def\csname res@thr-hashes-4@n_groups\endcsname{6239}
\expandafter\def\csname res@thr-hashes-4@max_group_size\endcsname{21}
\expandafter\def\csname res@thr-hashes-4@mixed\endcsname{0}
\expandafter\def\csname res@thr-hashes-4@test_leak\endcsname{100.0}
\expandafter\def\csname res@thr-hashes-4@dev_leak\endcsname{100.0}
\expandafter\def\csname res@thr-hashes-4@n_test_photos\endcsname{317}
\expandafter\def\csname res@thr-hashes-6@n_groups\endcsname{5823}
\expandafter\def\csname res@thr-hashes-6@max_group_size\endcsname{26}
\expandafter\def\csname res@thr-hashes-6@mixed\endcsname{0}
\expandafter\def\csname res@thr-hashes-6@test_leak\endcsname{100.0}
\expandafter\def\csname res@thr-hashes-6@dev_leak\endcsname{100.0}
\expandafter\def\csname res@thr-hashes-6@n_test_photos\endcsname{305}
\expandafter\def\csname res@thr-hashes-8@n_groups\endcsname{5381}
\expandafter\def\csname res@thr-hashes-8@max_group_size\endcsname{28}
\expandafter\def\csname res@thr-hashes-8@mixed\endcsname{1}
\expandafter\def\csname res@thr-hashes-8@test_leak\endcsname{100.0}
\expandafter\def\csname res@thr-hashes-8@dev_leak\endcsname{100.0}
\expandafter\def\csname res@thr-hashes-8@n_test_photos\endcsname{315}
\expandafter\def\csname res@thr-hashes-10@n_groups\endcsname{4932}
\expandafter\def\csname res@thr-hashes-10@max_group_size\endcsname{31}
\expandafter\def\csname res@thr-hashes-10@mixed\endcsname{9}
\expandafter\def\csname res@thr-hashes-10@test_leak\endcsname{100.0}
\expandafter\def\csname res@thr-hashes-10@dev_leak\endcsname{100.0}
\expandafter\def\csname res@thr-hashes-10@n_test_photos\endcsname{305}
\expandafter\def\csname res@thr-hashes-12@n_groups\endcsname{4378}
\expandafter\def\csname res@thr-hashes-12@max_group_size\endcsname{317}
\expandafter\def\csname res@thr-hashes-12@mixed\endcsname{45}
\expandafter\def\csname res@thr-hashes-12@test_leak\endcsname{100.0}
\expandafter\def\csname res@thr-hashes-12@dev_leak\endcsname{100.0}
\expandafter\def\csname res@thr-hashes-12@n_test_photos\endcsname{298}
\expandafter\def\csname res@thr-hashes-16@n_groups\endcsname{1611}
\expandafter\def\csname res@thr-hashes-16@max_group_size\endcsname{6{,}580}
\expandafter\def\csname res@thr-hashes-16@mixed\endcsname{46}
\expandafter\def\csname res@thr-hashes-16@test_leak\endcsname{97.0}
\expandafter\def\csname res@thr-hashes-16@dev_leak\endcsname{99.0}
\expandafter\def\csname res@thr-hashes-16@n_test_photos\endcsname{335}
\expandafter\def\csname res@thr-main-8@n_groups\endcsname{323}
\expandafter\def\csname res@thr-main-8@max_group_size\endcsname{140}
\expandafter\def\csname res@thr-main-8@mixed\endcsname{1}
\expandafter\def\csname res@thr-main-8@test_leak\endcsname{0.0}
\expandafter\def\csname res@thr-main-8@dev_leak\endcsname{0.7}
\expandafter\def\csname res@thr-main-8@n_test_photos\endcsname{45}
\expandafter\def\csname res@thr-hashes@min_test_leak\endcsname{97.0}
\expandafter\def\csname res@cvdup@f1_drop_min\endcsname{0.4}
\expandafter\def\csname res@cvdup@f1_drop_max\endcsname{0.8}
\expandafter\def\csname res@cvdup@acc_drop_max\endcsname{0.2}
\expandafter\def\csname res@cvdup@ranking_unchanged\endcsname{unchanged}
\expandafter\def\csname res@hyb-Ensemble@accuracy\endcsname{88.9}
\expandafter\def\csname res@hyb-Ensemble@accuracy_ci\endcsname{80.0--97.8}
\expandafter\def\csname res@hyb-Ensemble@f1_macro\endcsname{89.2}
\expandafter\def\csname res@hyb-Ensemble@n_correct\endcsname{40}
\expandafter\def\csname res@hyb-Ensemble@nll\endcsname{0.396}
\expandafter\def\csname res@hyb-Ensemble@brier\endcsname{0.197}
\expandafter\def\csname res@hyb-Ensemble@p\endcsname{1.000}
\expandafter\def\csname res@hyb-DINOv2probe@accuracy\endcsname{91.1}
\expandafter\def\csname res@hyb-DINOv2probe@accuracy_ci\endcsname{82.2--97.8}
\expandafter\def\csname res@hyb-DINOv2probe@f1_macro\endcsname{91.3}
\expandafter\def\csname res@hyb-DINOv2probe@n_correct\endcsname{41}
\expandafter\def\csname res@hyb-DINOv2probe@nll\endcsname{0.245}
\expandafter\def\csname res@hyb-DINOv2probe@brier\endcsname{0.127}
\expandafter\def\csname res@hyb-DINOv2probe@p\endcsname{1.000}
\expandafter\def\csname res@hyb-EnsembleandDINOv2probe@accuracy\endcsname{88.9}
\expandafter\def\csname res@hyb-EnsembleandDINOv2probe@accuracy_ci\endcsname{79.9--97.8}
\expandafter\def\csname res@hyb-EnsembleandDINOv2probe@f1_macro\endcsname{88.3}
\expandafter\def\csname res@hyb-EnsembleandDINOv2probe@n_correct\endcsname{40}
\expandafter\def\csname res@hyb-EnsembleandDINOv2probe@nll\endcsname{0.273}
\expandafter\def\csname res@hyb-EnsembleandDINOv2probe@brier\endcsname{0.133}
\expandafter\def\csname res@hyb-EnsembleandDINOv2probe@p\endcsname{1.000}
\expandafter\def\csname res@hyb-BiomedCLIPprobe@accuracy\endcsname{86.7}
\expandafter\def\csname res@hyb-BiomedCLIPprobe@accuracy_ci\endcsname{75.6--95.6}
\expandafter\def\csname res@hyb-BiomedCLIPprobe@f1_macro\endcsname{86.8}
\expandafter\def\csname res@hyb-BiomedCLIPprobe@n_correct\endcsname{39}
\expandafter\def\csname res@hyb-BiomedCLIPprobe@nll\endcsname{0.335}
\expandafter\def\csname res@hyb-BiomedCLIPprobe@brier\endcsname{0.175}
\expandafter\def\csname res@hyb-BiomedCLIPprobe@p\endcsname{1.000}
\expandafter\def\csname res@hyb-EnsembleandBiomedCLIPprobe@accuracy\endcsname{88.9}
\expandafter\def\csname res@hyb-EnsembleandBiomedCLIPprobe@accuracy_ci\endcsname{77.8--97.8}
\expandafter\def\csname res@hyb-EnsembleandBiomedCLIPprobe@f1_macro\endcsname{88.6}
\expandafter\def\csname res@hyb-EnsembleandBiomedCLIPprobe@n_correct\endcsname{40}
\expandafter\def\csname res@hyb-EnsembleandBiomedCLIPprobe@nll\endcsname{0.339}
\expandafter\def\csname res@hyb-EnsembleandBiomedCLIPprobe@brier\endcsname{0.158}
\expandafter\def\csname res@hyb-EnsembleandBiomedCLIPprobe@p\endcsname{1.000}

\providecommand{\res}[2]{\csname res@#1@#2\endcsname}
\expandafter\def\csname res@ft-image-DINOv2ViTS@acc_internal_originals\endcsname{100.0}
\expandafter\def\csname res@ft-image-DINOv2ViTS@acc_internal_originals_frozen\endcsname{100.0}
\expandafter\def\csname res@ft-image-DINOv2ViTS@d_acc_internal_originals\endcsname{0.0}
\expandafter\def\csname res@ft-image-DINOv2ViTS@acc_unseen\endcsname{93.3}
\expandafter\def\csname res@ft-image-DINOv2ViTS@acc_unseen_frozen\endcsname{93.3}
\expandafter\def\csname res@ft-image-DINOv2ViTS@d_acc_unseen\endcsname{0.0}
\expandafter\def\csname res@ft-image-DINOv2ViTS@gap_originals\endcsname{6.7}
\expandafter\def\csname res@ft-image-DINOv2ViTS@gap_originals_frozen\endcsname{6.7}
\expandafter\def\csname res@ft-image-DINOv2ViTS@d_gap_originals\endcsname{0.0}
\expandafter\def\csname res@ft-image-EfficientNetB0@acc_internal_originals\endcsname{100.0}
\expandafter\def\csname res@ft-image-EfficientNetB0@acc_internal_originals_frozen\endcsname{98.6}
\expandafter\def\csname res@ft-image-EfficientNetB0@d_acc_internal_originals\endcsname{1.4}
\expandafter\def\csname res@ft-image-EfficientNetB0@acc_unseen\endcsname{91.1}
\expandafter\def\csname res@ft-image-EfficientNetB0@acc_unseen_frozen\endcsname{88.1}
\expandafter\def\csname res@ft-image-EfficientNetB0@d_acc_unseen\endcsname{3.0}
\expandafter\def\csname res@ft-image-EfficientNetB0@gap_originals\endcsname{8.9}
\expandafter\def\csname res@ft-image-EfficientNetB0@gap_originals_frozen\endcsname{10.5}
\expandafter\def\csname res@ft-image-EfficientNetB0@d_gap_originals\endcsname{-1.6}
\expandafter\def\csname res@ft-image-ResNet50@acc_internal_originals\endcsname{100.0}
\expandafter\def\csname res@ft-image-ResNet50@acc_internal_originals_frozen\endcsname{100.0}
\expandafter\def\csname res@ft-image-ResNet50@d_acc_internal_originals\endcsname{0.0}
\expandafter\def\csname res@ft-image-ResNet50@acc_unseen\endcsname{90.4}
\expandafter\def\csname res@ft-image-ResNet50@acc_unseen_frozen\endcsname{85.9}
\expandafter\def\csname res@ft-image-ResNet50@d_acc_unseen\endcsname{4.4}
\expandafter\def\csname res@ft-image-ResNet50@gap_originals\endcsname{9.6}
\expandafter\def\csname res@ft-image-ResNet50@gap_originals_frozen\endcsname{14.1}
\expandafter\def\csname res@ft-image-ResNet50@d_gap_originals\endcsname{-4.4}
\expandafter\def\csname res@ft-photo-DINOv2ViTS@acc_internal_originals\endcsname{98.4}
\expandafter\def\csname res@ft-photo-DINOv2ViTS@acc_internal_originals_frozen\endcsname{94.4}
\expandafter\def\csname res@ft-photo-DINOv2ViTS@d_acc_internal_originals\endcsname{4.0}
\expandafter\def\csname res@ft-photo-DINOv2ViTS@acc_unseen\endcsname{91.9}
\expandafter\def\csname res@ft-photo-DINOv2ViTS@acc_unseen_frozen\endcsname{92.6}
\expandafter\def\csname res@ft-photo-DINOv2ViTS@d_acc_unseen\endcsname{-0.7}
\expandafter\def\csname res@ft-photo-DINOv2ViTS@gap_originals\endcsname{6.6}
\expandafter\def\csname res@ft-photo-DINOv2ViTS@gap_originals_frozen\endcsname{1.9}
\expandafter\def\csname res@ft-photo-DINOv2ViTS@d_gap_originals\endcsname{4.7}
\expandafter\def\csname res@ft-photo-EfficientNetB0@acc_internal_originals\endcsname{84.1}
\expandafter\def\csname res@ft-photo-EfficientNetB0@acc_internal_originals_frozen\endcsname{84.1}
\expandafter\def\csname res@ft-photo-EfficientNetB0@d_acc_internal_originals\endcsname{0.0}
\expandafter\def\csname res@ft-photo-EfficientNetB0@acc_unseen\endcsname{88.1}
\expandafter\def\csname res@ft-photo-EfficientNetB0@acc_unseen_frozen\endcsname{86.7}
\expandafter\def\csname res@ft-photo-EfficientNetB0@d_acc_unseen\endcsname{1.5}
\expandafter\def\csname res@ft-photo-EfficientNetB0@gap_originals\endcsname{-4.0}
\expandafter\def\csname res@ft-photo-EfficientNetB0@gap_originals_frozen\endcsname{-2.5}
\expandafter\def\csname res@ft-photo-EfficientNetB0@d_gap_originals\endcsname{-1.5}
\expandafter\def\csname res@ft-photo-ResNet50@acc_internal_originals\endcsname{87.3}
\expandafter\def\csname res@ft-photo-ResNet50@acc_internal_originals_frozen\endcsname{82.5}
\expandafter\def\csname res@ft-photo-ResNet50@d_acc_internal_originals\endcsname{4.8}
\expandafter\def\csname res@ft-photo-ResNet50@acc_unseen\endcsname{87.4}
\expandafter\def\csname res@ft-photo-ResNet50@acc_unseen_frozen\endcsname{84.4}
\expandafter\def\csname res@ft-photo-ResNet50@d_acc_unseen\endcsname{3.0}
\expandafter\def\csname res@ft-photo-ResNet50@gap_originals\endcsname{-0.1}
\expandafter\def\csname res@ft-photo-ResNet50@gap_originals_frozen\endcsname{-1.9}
\expandafter\def\csname res@ft-photo-ResNet50@d_gap_originals\endcsname{1.8}
\expandafter\def\csname res@ft-image-cnn@acc_internal_originals\endcsname{100.0}
\expandafter\def\csname res@ft-image-cnn@acc_internal_originals_frozen\endcsname{99.3}
\expandafter\def\csname res@ft-image-cnn@d_acc_internal_originals\endcsname{0.7}
\expandafter\def\csname res@ft-image-cnn@acc_unseen\endcsname{90.7}
\expandafter\def\csname res@ft-image-cnn@acc_unseen_frozen\endcsname{87.0}
\expandafter\def\csname res@ft-image-cnn@d_acc_unseen\endcsname{3.7}
\expandafter\def\csname res@ft-image-cnn@gap_originals\endcsname{9.3}
\expandafter\def\csname res@ft-image-cnn@gap_originals_frozen\endcsname{12.3}
\expandafter\def\csname res@ft-image-cnn@d_gap_originals\endcsname{-3.0}
\expandafter\def\csname res@ft-photo-cnn@acc_internal_originals\endcsname{85.7}
\expandafter\def\csname res@ft-photo-cnn@acc_internal_originals_frozen\endcsname{83.3}
\expandafter\def\csname res@ft-photo-cnn@d_acc_internal_originals\endcsname{2.4}
\expandafter\def\csname res@ft-photo-cnn@acc_unseen\endcsname{87.8}
\expandafter\def\csname res@ft-photo-cnn@acc_unseen_frozen\endcsname{85.6}
\expandafter\def\csname res@ft-photo-cnn@d_acc_unseen\endcsname{2.2}
\expandafter\def\csname res@ft-photo-cnn@gap_originals\endcsname{-2.1}
\expandafter\def\csname res@ft-photo-cnn@gap_originals_frozen\endcsname{-2.2}
\expandafter\def\csname res@ft-photo-cnn@d_gap_originals\endcsname{0.2}
\expandafter\def\csname res@ft@d_unseen_cnn_min\endcsname{1.5}
\expandafter\def\csname res@ft@d_unseen_cnn_max\endcsname{4.4}
\expandafter\def\csname res@ft@n_runs\endcsname{18}
\expandafter\def\csname res@ft@n_seeds\endcsname{3}
\expandafter\def\csname res@ft@n_stage2\endcsname{18}

\providecommand{\res}[2]{\csname res@#1@#2\endcsname}
\expandafter\def\csname res@gc@n_unseen\endcsname{45}
\expandafter\def\csname res@gc@n_same_pred\endcsname{41}
\expandafter\def\csname res@gc@n_both_right\endcsname{36}
\expandafter\def\csname res@gc@n_both_wrong\endcsname{5}
\expandafter\def\csname res@gc@corr_median\endcsname{0.79}
\expandafter\def\csname res@gc@corr_q1\endcsname{0.65}
\expandafter\def\csname res@gc@corr_q3\endcsname{0.93}
\expandafter\def\csname res@tf-image@acc_unseen\endcsname{84.4}
\expandafter\def\csname res@tf-image@cos_within_photo\endcsname{0.79}
\expandafter\def\csname res@tf-image@cos_same_class_other_photo\endcsname{0.57}
\expandafter\def\csname res@tf-image@cos_other_class\endcsname{0.21}
\expandafter\def\csname res@tf-image@silhouette_photo\endcsname{-0.08}
\expandafter\def\csname res@tf-image@silhouette_class\endcsname{0.38}
\expandafter\def\csname res@tf-image@copies_closer_to_own_original\endcsname{59}
\expandafter\def\csname res@tf-photo@acc_unseen\endcsname{84.4}
\expandafter\def\csname res@tf-photo@cos_within_photo\endcsname{0.76}
\expandafter\def\csname res@tf-photo@cos_same_class_other_photo\endcsname{0.57}
\expandafter\def\csname res@tf-photo@cos_other_class\endcsname{0.24}
\expandafter\def\csname res@tf-photo@silhouette_photo\endcsname{-0.12}
\expandafter\def\csname res@tf-photo@silhouette_class\endcsname{0.35}
\expandafter\def\csname res@tf-photo@copies_closer_to_own_original\endcsname{57}

\newcommand{\Stab}[1]{Appendix Table~#1}
\newcommand{\Sfig}[1]{Appendix Fig~#1}
\let\plaintabular\tabular
\let\endplaintabular\endtabular
\newcommand{\gentable}[1]{\IfFileExists{generated/tables/#1.tex}{\begingroup
  \renewenvironment{tabular}{\begin{adjustbox}{max width=\linewidth}\plaintabular}{\endplaintabular\end{adjustbox}}%
  \input{generated/tables/#1.tex}\endgroup}{\begin{table}[!ht]\centering\fbox{Table \texttt{#1} is generated by scripts/analyze.py}\end{table}}}
\newcommand{\genfigure}[3]{\begin{figure}[!ht]\centering\includegraphics[width=#2\linewidth]{generated/figures/#1.pdf}\caption{#3}\label{fig:#1}\end{figure}}
\newcommand{\paperfigure}[3]{\begin{figure}[!ht]\centering\includegraphics[width=#2\linewidth]{figures/#1.pdf}\caption{#3}\label{fig:#1}\end{figure}}

\begin{document}
\vspace*{0.2in}

\begin{flushleft}
{\Large
\textbf{Counting photographs, not images: Duplicate-aware evaluation of deep learning for skin disease classification}
}
\newline
\\
Farzana Rahman Supti\textsuperscript{1*},
MD Mahi Sarkar\textsuperscript{2},
Farhana Rahman Elma\textsuperscript{3},
Aritra Islam Saswato\textsuperscript{1},
Ali Athar\textsuperscript{4*}
\\
\bigskip
\textbf{1} Department of Electrical and Computer Engineering, North South University, Dhaka, Bangladesh
\\
\textbf{2} Department of Electrical and Electronic Engineering, American International University-Bangladesh (AIUB), Dhaka, Bangladesh
\\
\textbf{3} Department of Computer Science and Engineering, Independent University, Bangladesh (IUB), Dhaka, Bangladesh
\\
\textbf{4} Department of Radiology, Seoul St.\ Mary's Hospital, The Catholic University of Korea, Seoul, Republic of Korea
\\
\bigskip

* farzanasupti@gmail.com (FRS); ali.athar1401@gmail.com (AA)

\end{flushleft}

\section*{Abstract}
Skin disease classifiers often do worse on new images than their reported accuracy suggests, and one common reason is copies of the same image on both sides of the train--test split. We audited a public five-class dataset of acne, hyperpigmentation, nail psoriasis, Stevens--Johnson syndrome/toxic epidermal necrolysis and vitiligo (\res{data}{n_images} images) and found that it holds only \res{data}{original_images} photographs, each stored with 27 augmented copies. None of the eight published studies and reports that train classifiers on it reports this. Every study that describes its split divided images, not photographs, and six report 95--99.9\% accuracy. We grouped images by source photograph and scored original photographs only. Scored against the filenames, neither perceptual hashes nor pretrained or copy-detection embeddings kept any photograph together with all its copies. Trained on an image-level split, three models scored \res{infl-image}{acc_internal_originals}\% on their own test photographs but \res{infl-image}{acc_unseen}\% on photographs they had never seen; split by photograph, the two agreed within a few points, and the overstatement grew with the share of test photographs whose copies were in training. We then compared a compact convolutional network, seven frozen ImageNet backbones and a three-model ensemble with five-fold grouped cross-validation. On \res{data}{n_test_images} held-out test photographs, the model ranked best in cross-validation (\bestmodel) reached \res{\bestmodel}{test_accuracy}\% accuracy (95\% CI \res{\bestmodel}{test_accuracy_ci}) and the ensemble \res{Ensemble}{test_accuracy}\% (\res{Ensemble}{test_accuracy_ci}). No architecture was significantly better than another, though a test set this small detects only large differences. Referring the 20\% most uncertain cases by the ensemble's softmax entropy raised its accuracy on the rest from \res{Ensemble}{acc_refer_det_0}\% to \res{Ensemble}{acc_refer_det_20}\%, and adding Monte Carlo dropout to the ensemble made no detectable difference. Accuracies from image-level splits of this dataset are likely to be inflated by recognition of photographs seen in training, and datasets released in pre-augmented form should say so. The code, splits and predictions are public.

\section*{Author summary}
Programs that recognise skin diseases in photographs are often reported as highly accurate, but a reported accuracy is only as good as the test behind it, and a fair test uses photographs the program has never seen. We examined a public collection of \res{data}{n_images} images of five skin conditions and found that it holds only \res{data}{original_images} distinct photographs: each also appears as 27 cropped, recoloured, flipped or resized copies. If the collection is split at random into training and test images, almost every test photograph has a near-copy in training, and a program can score well by recognising pictures it has already seen. The published studies that say how they split this collection all split it image by image, reporting up to 99.9\% accuracy. We kept each photograph and its copies together, so that programs were tested only on new photographs, and counted each photograph once. Tested this way, eight programs and a combination of three got \res{InceptionV3}{test_accuracy}--\res{Ensemble}{test_accuracy}\% of the \res{data}{n_test_images} test photographs right, and none was clearly better than another. Some mistakes were serious: two photographs of a life-threatening drug reaction were called acne. We release our code, splits and predictions, and ask dataset creators to say when their images are already augmented.

\section*{Introduction}
Skin conditions are among the most common causes of non-fatal disease burden worldwide\cite{karimkhani2017gbd}. Deep convolutional networks have matched specialists on curated skin-lesion tasks\cite{esteva2017,haenssle2018} and on differential diagnosis from clinical photographs\cite{liu2020}. Their performance often drops, however, when they meet images from new sources or patient populations\cite{daneshjou2022}. There are several reasons for this gap between reported and real-world accuracy, and one of the most avoidable is information leaking from the test set into training\cite{kapoor2023,varoquaux2022,roberts2021}.

In image classification, leakage usually happens when copies or near-copies of an image land in both the training and the test partitions. Splitting by patient prevents this when patient identifiers exist. In brain MRI, for example, splitting by slice instead of by subject inflated reported accuracy substantially\cite{yagis2021}. Public dermatology collections built from several sources contain duplicates too: an analysis of the ISIC archives found duplicated images across the training and test sets of past challenges\cite{cassidy2022}, and audits of other dermatology benchmarks, including Fitzpatrick17k and DermaMNIST, found near-duplicates and overlap between partitions\cite{groger2023,abhishek2025}. Copies of public medical imaging datasets also circulate under new names on data-sharing platforms\cite{jimenez2024copycats}. Datasets gathered partly from online sources, as many disease-specific collections are, carry the same risk, and they often have no patient metadata that could be used to remove it.

The second gap is uncertainty. A model that is accurate on average is more useful clinically if it can tell which cases it is likely to get wrong and refer them to a clinician\cite{leibig2017}. Monte Carlo (MC) dropout approximates Bayesian inference by leaving dropout switched on at test time\cite{gal2016dropout,kendall2017}. Ensembles of independently trained networks are a strong and simple alternative\cite{lakshminarayanan2017,ovadia2019}, and they are also widely used to improve accuracy in skin-lesion classification\cite{harangi2018}. Neither is worth much unless its uncertainty is actually checked: how well calibrated the probabilities are\cite{guo2017calibration}, and whether the uncertain predictions really are the wrong ones.

In this paper we study a public five-class dataset of acne, hyperpigmentation, nail psoriasis, Stevens--Johnson syndrome/toxic epidermal necrolysis (SJS-TEN) and vitiligo\cite{khushbu2024dataset}. These conditions get little attention in the melanoma-focused benchmarks that dominate the field, and the dataset has been used both to train classifiers and to benchmark dermatology foundation models. Our contributions are:
\begin{enumerate}
  \item an audit of the dataset, showing that its \res{data}{n_images} images are \res{data}{original_images} photographs, each released with 27 augmented copies;
  \item a review of the published studies and reports that train classifiers on it. Their reported accuracies reach 99.9\%, and every study that describes its split divided the data by image, which puts copies of essentially every test photograph into training;
  \item a duplicate-aware evaluation protocol for datasets without patient identifiers. It groups images by source photograph (from filenames and perceptual hashes) before grouped, stratified splitting, scores original photographs only, and reports how many duplicates it finds;
  \item a direct measurement of the inflation: the same models trained under image-level, perceptual-hash and photograph-level splits, with frozen and partially fine-tuned backbones, and at graded levels of leakage, and linear probes on frozen self-supervised and biomedical features, each scored both on its own test set and on photographs no split had used; a nearest-neighbour and feature-space analysis of how the copies give the answer away; and a benchmark of duplicate detectors scored against the filenames, with the sensitivity of our grouping to its hash threshold. Neither perceptual hashes nor pretrained image embeddings would have kept all copies of any photograph together;
  \item a benchmark under this protocol: a compact custom CNN, seven frozen ImageNet backbones and a cross-architecture ensemble, compared with five-fold grouped cross-validation, significance tests and group-bootstrap confidence intervals, together with an evaluation of Monte Carlo dropout for calibration, error detection and referral.
\end{enumerate}
Fig~\ref{fig:pipeline} summarises the protocol. We release all the code, the exact splits and every model prediction, so that anyone can regenerate each number in this paper. The pre-augmented structure of the dataset was also noticed in a public course project, which split it by photograph\cite{tiwari2026course}. We know of no peer-reviewed study that reports it. An earlier study by the first author, on a merged dataset that includes this one, is under review elsewhere.

\paperfigure{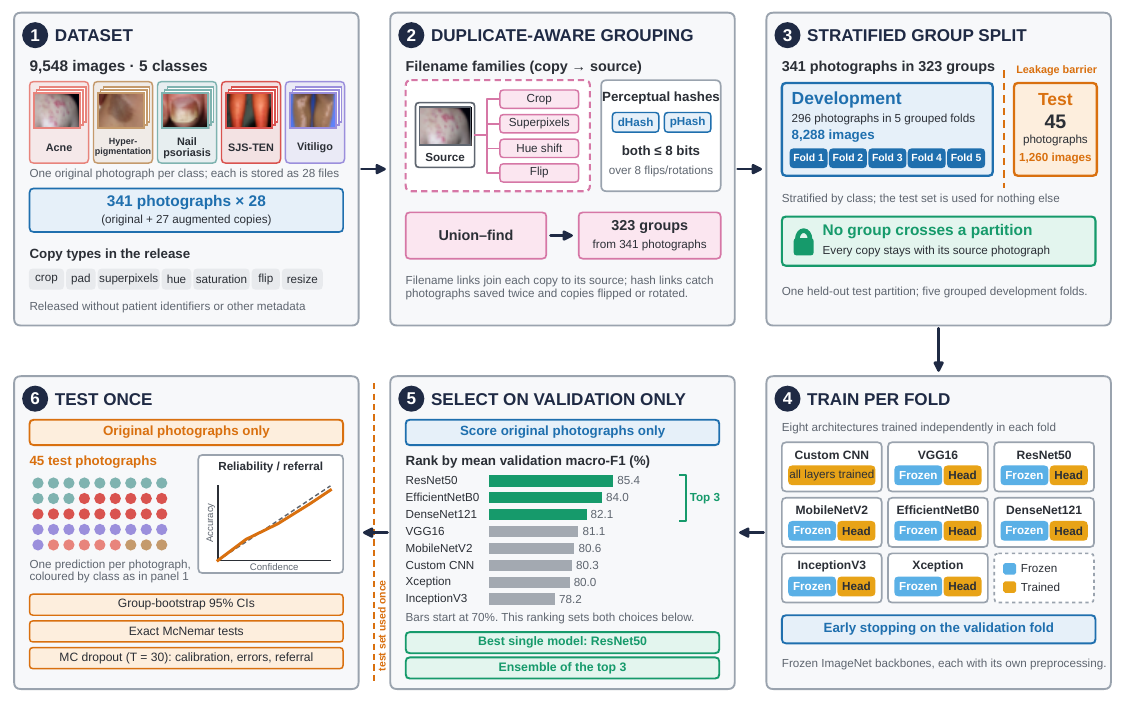}{1.0}{\textbf{Duplicate-aware evaluation protocol.} Images are grouped by source photograph before splitting, so no photograph or copy of it appears in more than one partition. Models and the ensemble are chosen on the validation folds only, and the held-out test set is scored once, on original photographs only. The split-inflation and graded-leakage experiments with their linear probes, the feature-space analysis, the duplicate-detector benchmark and the hybrid of the ensemble with a probe are separate analyses of the dataset and are not part of this protocol. Photographs in panels 1 and 2 from the Skin Disease Classification Dataset~\cite{khushbu2024dataset}, CC BY 4.0.}

\section*{Results}

\subsection*{Duplicates in the dataset}
The dataset contains \res{data}{n_images} images in \res{data}{n_classes} classes, but only \res{data}{original_images} of them are original photographs (Fig~\ref{fig:dataset_samples}). The other \res{data}{augmented_copies} are augmented copies made before the dataset was released. Each photograph appears with 27 copies that are cropped, padded, rendered as superpixels, shifted in hue or saturation, flipped or resized, and each copy is named after the photograph it came from. Grouping by source filename linked \res{data}{links_from_filenames} pairs of images, and perceptual hashing linked another \res{data}{links_from_hashes} (Methods), \res{data}{links_from_flips_rotations} of them only after one image of the pair was mirrored or rotated. \res{data}{border_cropped_images} images had a uniform frame, which we cropped before hashing. Union--find joined all \res{data}{images_in_multi_image_groups} images into \res{data}{n_groups} groups, every one holding more than one image. The two largest have \res{data}{max_group_size} images each, and one group contains images with different class labels. The hash links also put some of the \res{data}{original_images} photographs into shared groups. Among them are six of the seven pairs of originals that a later check, with a copy-detection model and by eye, showed to be one photograph saved under two names (the seventh is discussed under Limitations). The seven pairs are five photographs, four saved under two names and one under three, so the \res{data}{original_images} originals are at most 335 distinct photographs. So the duplicate problem is not a matter of a few stray copies. It is built into the dataset: 96.4\% of the images are copies of another image in it, and the real sample is \res{data}{original_images} photographs, not \res{data}{n_images} images. If the images were split at random with 70\% for training, the proportion used in two of the published studies, the chance that none of a test photograph's 27 copies would land in training is $0.3^{27}<10^{-14}$, so in practice every test image would have copies in training. The group with conflicting labels is one of the two largest. Hash links joined the copies of one vitiligo photograph to the copies of four acne photographs. On inspection, these are different photographs that look alike, not one photograph filed under two labels. We kept the group whole in development fold~2; every image kept its original label, and the group does not touch the test set. The held-out test set contains \res{data}{n_test_images} original photographs in as many groups (\res{data}{n_test_images_with_copies} images with their copies), and the five development folds together contain \res{data}{n_dev_images} (\res{data}{n_dev_images_with_copies}). No group spans two partitions.

\paperfigure{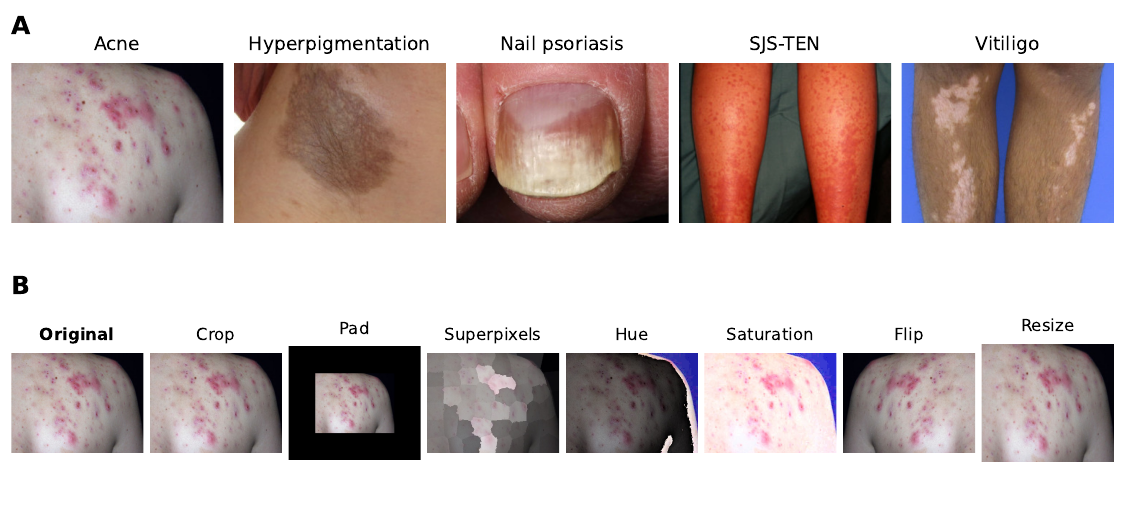}{1.0}{\textbf{The dataset is pre-augmented.} (A) One original photograph from each class. (B) An acne photograph and one copy of each of the seven augmentation types in the release. Every photograph comes with 27 such copies (five crops, five padded, five superpixel renderings, four hue and four saturation shifts, three flips and one resize). Images from the Skin Disease Classification Dataset~\cite{khushbu2024dataset}, CC BY 4.0.}

\subsection*{Published results on this dataset}
We found eight studies that train classifiers on this dataset and report their accuracy, and we could read the full text of six of them (Table~\ref{tab:published}; Methods). One of them is a report deposited on Zenodo that has not been peer reviewed. None says that the images are augmented copies of \res{data}{original_images} photographs. Two describe the images as dermatoscopic images collected from hospitals and online sources\cite{qadir2025,awal2026}, and two describe the data as provided to, or assembled specifically for, their own study\cite{surwadkar2025,surwadkar2026}. Four studies describe their split, and all four divided the data by image: two into training, validation and test sets in 70/15/15 proportions\cite{surwadkar2026,awal2026}, one in conflicting proportions in two sections of the paper\cite{surwadkar2025}, and one by stratified five-fold cross-validation over images\cite{qadir2025}. One of these states that its test set contained only ``original, non-augmented images'' and that there was no data leakage\cite{awal2026}. That would hold for the augmentation its authors added, but not for the copies already in the release, which an image-level split spreads across partitions. The study by the dataset's creators\cite{badhon2025} trained on a subset of 4{,}092 images, which is exactly 12 files of each of the \res{data}{original_images} photographs. It describes no split, so whether its evaluation kept the copies of a photograph together cannot be determined from the paper. The two studies we could only read in abstract report 98\% and 84.1\% accuracy using all \res{data}{n_images} images\cite{akter2025,palanisamy2026}. We could not determine how they split it. With a random image-level split, as we showed above, essentially every test photograph has copies in training.

The dataset is also one of the zero-shot benchmarks, under the name ``Daffodil'', for several dermatology vision--language models\cite{yan2025derm1m,li2026omake,yan2026dermfmzero}. Zero-shot evaluation involves no training on the dataset, so the duplicates cause no leakage there. Linear-probe evaluation, which one of these studies also reports\cite{yan2025derm1m}, does train on labelled images from it, and would leak unless the copies of each photograph are kept on one side of the split. The duplicates also mean that a benchmark of all \res{data}{n_images} images, or of the 1{,}910-image subset used in one of these studies\cite{yan2026dermfmzero}, rests on at most \res{data}{original_images} original photographs, so the effective sample is far smaller than the image count suggests.

\begin{table}[!ht]
\centering
\caption{\textbf{Published classifiers trained on this dataset.} Accuracy is the headline figure each study reports for its best model, on its own test or validation data.}
\label{tab:published}
\small
\begin{tabular}{p{0.23\linewidth}p{0.16\linewidth}p{0.29\linewidth}p{0.21\linewidth}}
\hline
\textbf{Study} & \textbf{Images used} & \textbf{Split as described} & \textbf{Reported accuracy} \\
\hline
Qadir 2025\cite{qadir2025} & 9{,}548 & stratified 5-fold CV over images & 99.89\% (ViT features, PCA, SVM) \\
Badhon et al.\ 2025\cite{badhon2025}$^a$ & 4{,}092; 5{,}184 after oversampling & not described & 97.07\% (VGG16) \\
Surwadkar \& Deshmukh 2025\cite{surwadkar2025} & 9{,}478 & by image, 80/20 (70/15/15 in another section) & 97\% (MobileNetV2, PCA, SVM) \\
Jannat \& Das 2026\cite{jannat2026}$^b$ & 9{,}548 & not described & 96.74\% validation (DenseNet169/201) \\
Surwadkar \& Deshmukh 2026\cite{surwadkar2026} & 9{,}478 & by image, 70/15/15 & 95.86\% (multi-scale CNN) \\
Awal et al.\ 2026\cite{awal2026} & 9{,}548 & by image, stratified by class, 70/15/15 & 86.1\% (SkinNet) \\
Akter et al.\ 2025\cite{akter2025}$^c$ & 9{,}548 & unknown & 98\% \\
Palanisamy et al.\ 2026\cite{palanisamy2026}$^c$ & 9{,}548 & unknown & 84.1\% \\
\hline
\end{tabular}
\begin{flushleft}
$^a$ By the dataset's creators. $^b$ Report deposited on Zenodo, not peer reviewed. $^c$ Abstract only; we could not obtain the full text.
\end{flushleft}
\end{table}

\subsection*{How much an image-level split inflates accuracy}
To measure the effect directly, we trained the same three models (the compact CNN, EfficientNetB0 and ResNet50) on the development data split three ways: by image, as the published studies did; by perceptual-hash groups alone; and by source photograph, as in our protocol (Methods). Each model was scored on the internal test part of its own split, which is the number a study using that split would report, and on the \res{infl}{n_unseen} held-out test photographs, which no split had used (Table~\ref{tab:inflation}). Under the image-level split, every internal-test image had its source photograph in training. The models reached \res{infl-image}{acc_internal}\% accuracy on the internal test images and \res{infl-image}{acc_internal_originals}\% on their original photographs, but \res{infl-image}{acc_unseen}\% on the unseen photographs. Comparing original photographs with original photographs, accuracy on the internal-test originals under the image-level split exceeded accuracy on the unseen photographs by \res{infl-image}{gap_originals} points on average (SD \res{infl-image}{gap_originals_sd} over three seeds and three models). ResNet50 and the compact CNN classified every internal-test original correctly in all three seeds. The unseen photographs are a different set from each split's internal test, so this gap also contains any difference in difficulty between the two. Comparing like with like, the internal-test originals scored \res{infl-image}{internal_vs_photo} points higher under the image-level split than under the photograph-level split. Grouping by perceptual hashes alone was no better. It kept none of the internal-test photographs out of training, and it overstated accuracy by \res{infl-hash}{gap_originals} points.

Under the photograph-level split, no internal-test image had its photograph in training, and accuracy on the internal-test originals (\res{infl-photo}{acc_internal_originals}\%) was close to accuracy on the unseen photographs (\res{infl-photo}{acc_unseen}\%). The image-level and hash splits put copies of all \res{infl-image}{train_photos} development photographs into training, and the photograph-level split \res{infl-photo}{train_photos} of them, so the models trained on the leaky splits also learned from more photographs. Even so, accuracy on the unseen photographs changed little with the split (\res{infl-photo}{acc_unseen}--\res{infl-image}{acc_unseen}\%). The image-level split does not make the models much better; it inflates the estimate. Scored on all its images, the photograph-level internal test gave a lower figure still (\res{infl-photo}{acc_internal}\%), presumably because augmented copies such as superpixel renderings and heavy crops are harder to classify than the photographs they were made from. This is one more reason to score original photographs only.

A linear probe shows the same pattern without training a network at all. We fitted a logistic regression to frozen DINOv2 features\cite{oquab2024dinov2} on the same splits (Methods). Under the image-level and hash splits it classified every internal-test original correctly (\res{infl-image-DINOv2probe}{acc_internal_originals}\% and \res{infl-hash-DINOv2probe}{acc_internal_originals}\%), against \res{infl-image-DINOv2probe}{acc_unseen}\% and \res{infl-hash-DINOv2probe}{acc_unseen}\% on the unseen photographs. Under the photograph-level split the two were close (\res{infl-photo-DINOv2probe}{acc_internal_originals}\% and \res{infl-photo-DINOv2probe}{acc_unseen}\%). The probe's gap under the image-level split, \res{infl-image-DINOv2probe}{gap_originals} points, was about half that of the trained networks, mainly because it did better on new photographs. On the unseen set it reached \res{infl-photo-DINOv2probe}{acc_unseen}--\res{infl-hash-DINOv2probe}{acc_unseen}\%, higher than every model in Table~\ref{tab:inflation} and in the main comparison below, although on \res{infl}{n_unseen} photographs the margin over the best of them is fewer than three photographs. A second probe, on BiomedCLIP\cite{zhang2025biomedclip}, a vision--language model pretrained on figures and captions from biomedical articles, overstated accuracy as much as the trained networks did. Under the image-level split it scored \res{infl-image-BiomedCLIPprobe}{acc_internal_originals}\% on the internal-test originals and \res{infl-image-BiomedCLIPprobe}{acc_unseen}\% on the unseen photographs, a gap of \res{infl-image-BiomedCLIPprobe}{gap_originals} points, against \res{infl-photo-BiomedCLIPprobe}{gap_originals} under the photograph-level split. On new photographs it did worse than the DINOv2 probe (\res{infl-photo-BiomedCLIPprobe}{acc_unseen}\% under the photograph-level split), so biomedical pretraining gave no advantage here.

\begin{table}[!ht]
\centering
\caption{\textbf{Accuracy under three ways of splitting the same data.} Internal test: the held-out part of each split, scored on all its images (the number a study would report) and on its original photographs only. Unseen: the original photographs of the main experiment's test set, never used in any split. Test images with photo in train: share of internal-test images whose source photograph has at least one image in training. Gap: internal test (originals) minus unseen. Mean $\pm$ SD over seeds, in \%.}
\label{tab:inflation}
\small
\begin{tabular}{llrrrrr}
\hline
& & \textbf{Test images} & \multicolumn{2}{c}{\textbf{Internal test}} & & \\
\textbf{Split} & \textbf{Model} & \textbf{with photo in train} & \textbf{All images} & \textbf{Originals} & \textbf{Unseen} & \textbf{Gap} \\
\hline
By image & CustomCNN & 100.0 & 98.8 $\pm$ 0.6 & 100.0 $\pm$ 0.0 & 85.2 $\pm$ 4.6 & 14.8 $\pm$ 4.6 \\
By image & EfficientNetB0 & 100.0 & 94.5 $\pm$ 0.3 & 98.6 $\pm$ 1.2 & 88.1 $\pm$ 1.3 & 10.5 $\pm$ 2.5 \\
By image & ResNet50 & 100.0 & 95.3 $\pm$ 0.7 & 100.0 $\pm$ 0.0 & 85.9 $\pm$ 2.6 & 14.1 $\pm$ 2.6 \\
By image & BiomedCLIP probe$^a$ & 100.0 & 89.2 $\pm$ 0.7 & 99.3 $\pm$ 1.2 & 85.2 $\pm$ 2.6 & 14.1 $\pm$ 1.4 \\
By image & DINOv2 probe$^a$ & 100.0 & 98.0 $\pm$ 0.3 & 100.0 $\pm$ 0.0 & 93.3 $\pm$ 2.2 & 6.7 $\pm$ 2.2 \\
\hline
Perceptual-hash groups & CustomCNN & 100.0 & 98.5 $\pm$ 0.9 & 99.2 $\pm$ 1.3 & 83.0 $\pm$ 1.3 & 16.3 $\pm$ 1.3 \\
Perceptual-hash groups & EfficientNetB0 & 100.0 & 92.6 $\pm$ 1.6 & 96.9 $\pm$ 1.3 & 86.7 $\pm$ 2.2 & 10.2 $\pm$ 1.3 \\
Perceptual-hash groups & ResNet50 & 100.0 & 93.8 $\pm$ 0.4 & 97.7 $\pm$ 2.3 & 85.9 $\pm$ 5.1 & 11.7 $\pm$ 7.2 \\
Perceptual-hash groups & BiomedCLIP probe$^a$ & 100.0 & 87.8 $\pm$ 1.6 & 94.6 $\pm$ 4.8 & 82.2 $\pm$ 0.0 & 12.4 $\pm$ 4.8 \\
Perceptual-hash groups & DINOv2 probe$^a$ & 100.0 & 97.0 $\pm$ 0.3 & 100.0 $\pm$ 0.0 & 94.8 $\pm$ 1.3 & 5.2 $\pm$ 1.3 \\
\hline
Source-photograph groups & CustomCNN & 0.0 & 70.2 $\pm$ 3.1 & 77.0 $\pm$ 5.5 & 80.7 $\pm$ 3.4 & $-$3.8 $\pm$ 2.5 \\
Source-photograph groups & EfficientNetB0 & 0.0 & 79.3 $\pm$ 0.6 & 84.1 $\pm$ 5.0 & 86.7 $\pm$ 2.2 & $-$2.5 $\pm$ 2.9 \\
Source-photograph groups & ResNet50 & 0.0 & 79.8 $\pm$ 4.7 & 82.5 $\pm$ 6.0 & 84.4 $\pm$ 4.4 & $-$1.9 $\pm$ 10.4 \\
Source-photograph groups & BiomedCLIP probe$^a$ & 0.0 & 80.1 $\pm$ 2.0 & 91.3 $\pm$ 2.7 & 88.9 $\pm$ 2.2 & 2.4 $\pm$ 3.5 \\
Source-photograph groups & DINOv2 probe$^a$ & 0.0 & 88.0 $\pm$ 1.9 & 94.4 $\pm$ 1.4 & 92.6 $\pm$ 1.3 & 1.9 $\pm$ 0.1 \\
\hline
\end{tabular}
\begin{flushleft}
$^a$ Logistic regression on frozen DINOv2 ViT-S/14 or BiomedCLIP ViT-B/16 features (images at 224 pixels), not a trained network; see Methods.
\end{flushleft}
\end{table}

Fine-tuning the backbones did not remove the overstatement. We repeated the image-level and photograph-level conditions with the top 30\% of the CNN backbones' layers, or the last four of the twelve DINOv2 transformer blocks, trained after the head (\Stab{I}; Methods). Fine-tuning raised the CNNs' accuracy on the unseen photographs by \res{ft}{d_unseen_cnn_min}--\res{ft}{d_unseen_cnn_max} points, to \res{ft-image-cnn}{acc_unseen}\% after training on the image-level split and \res{ft-photo-cnn}{acc_unseen}\% on the photograph-level split. Under the image-level split they still classified every internal-test original correctly, and their gap fell only from \res{ft-image-cnn}{gap_originals_frozen} to \res{ft-image-cnn}{gap_originals} points. The fine-tuned ViT did no better on the unseen photographs than the linear probe on its frozen features (\res{ft-image-DINOv2ViTS}{acc_unseen}\% and \res{ft-photo-DINOv2ViTS}{acc_unseen}\%, against \res{ft-image-DINOv2ViTS}{acc_unseen_frozen}\% and \res{ft-photo-DINOv2ViTS}{acc_unseen_frozen}\%). Under the photograph-level split it scored \res{ft-photo-DINOv2ViTS}{acc_internal_originals}\% on the internal-test originals. Its gap of \res{ft-photo-DINOv2ViTS}{gap_originals} points there amounts to about three photographs and does not come from leakage, since none of those photographs had a copy in training.

\subsection*{Accuracy at graded levels of leakage}
The image-level and hash splits are the extreme case, in which every internal-test photograph has copies in training. To see how the overstatement depends on the amount of leakage, we started again from the photograph-level splits and moved 70\% of the augmented copies of 0, 25, 50, 75 or 100\% of the internal-test photographs into training, keeping their original images in the internal test (Methods). The gap between internal-test and unseen accuracy grew with the share leaked for all four models we tested (Fig~\ref{fig:leakage}A; \Stab{F}): from \res{leak-DINOv2probe-0}{gap_originals} to \res{leak-DINOv2probe-100}{gap_originals} points for the DINOv2 probe, from \res{leak-BiomedCLIPprobe-0}{gap_originals} to \res{leak-BiomedCLIPprobe-100}{gap_originals} for the BiomedCLIP probe, from \res{leak-EfficientNetB0-0}{gap_originals} to \res{leak-EfficientNetB0-100}{gap_originals} for EfficientNetB0 and from \res{leak-ResNet50-0}{gap_originals} to \res{leak-ResNet50-100}{gap_originals} for ResNet50. With three seeds and internal test sets of about \res{leak}{n_internal_originals} original photographs, single levels are noisy and not every curve rises at every step, but every model's gap was larger at 100\% than at 0\%. The leaked copies did not make the models better on new photographs: accuracy on the unseen photographs did not rise with the share leaked.

The clearest evidence comes from within a single test set. At 25--75\% leakage, every model was more often right on the leaked originals than on the clean originals of the same internal test (Fig~\ref{fig:leakage}B): \res{leak-DINOv2probe}{leaked_mid}\% against \res{leak-DINOv2probe}{clean_mid}\% for the DINOv2 probe, \res{leak-BiomedCLIPprobe}{leaked_mid}\% against \res{leak-BiomedCLIPprobe}{clean_mid}\% for the BiomedCLIP probe, \res{leak-EfficientNetB0}{leaked_mid}\% against \res{leak-EfficientNetB0}{clean_mid}\% for EfficientNetB0 and \res{leak-ResNet50}{leaked_mid}\% against \res{leak-ResNet50}{clean_mid}\% for ResNet50. The leaked photographs were drawn at random within each class, so the difference reflects whether a model had seen copies of a photograph, not how hard the photograph was.

\genfigure{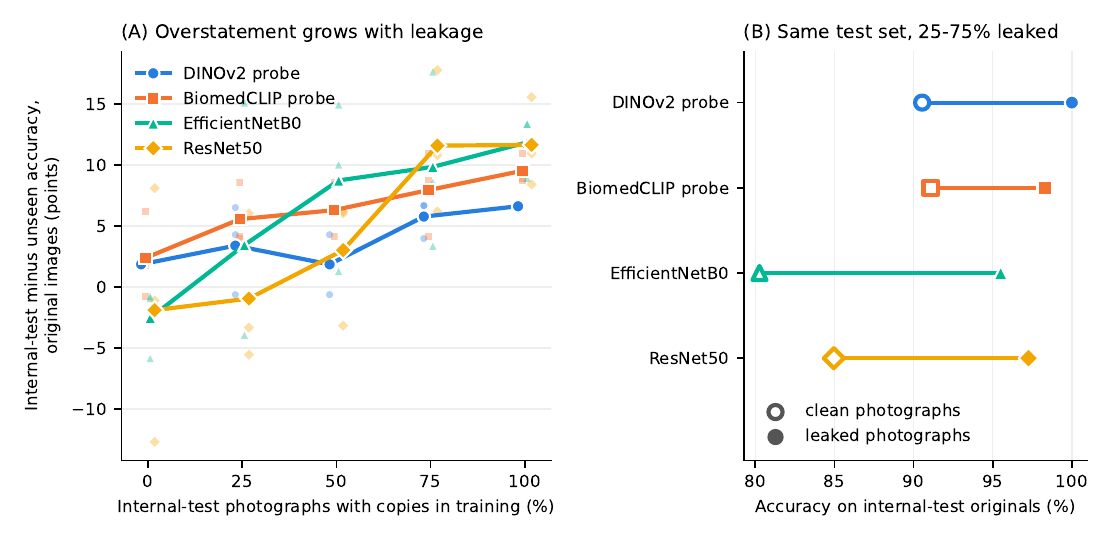}{1.0}{\textbf{Accuracy at graded levels of leakage.} (A) Accuracy on the internal-test originals minus accuracy on the unseen photographs, against the share of internal-test photographs with copies in training. Small markers: single seeds; lines: means over three seeds (offset horizontally for legibility). (B) Accuracy on the leaked and the clean originals of the same internal test sets, pooled over the 25, 50 and 75\% levels and the three seeds.}

\subsection*{How the copies give the answer away}
A nearest-neighbour search shows how directly a copy in training reveals the label of a test image. With DINOv2 features, the training image most similar to an internal-test image was a copy of the same photograph for \res{nn-dinov2-image}{nn_same_photo}\% of internal-test images under the image-level split and \res{nn-dinov2-hash}{nn_same_photo}\% under the hash split, including every internal-test original, and under the photograph-level split, by construction, for none. Copying the label of that one neighbour classified \res{nn-dinov2-image}{knn1_acc}\% of the internal-test images correctly under the image-level split, but \res{nn-dinov2-image}{knn1_acc_unseen}\% of the unseen photographs. SSCD and BiomedCLIP features gave the same picture (same-photograph nearest neighbours for \res{nn-sscd-image}{nn_same_photo}\% and \res{nn-biomedclip-image}{nn_same_photo}\% of internal-test images under the image-level split). The trained networks profited from these neighbours. At 50\% leakage, EfficientNetB0 classified \res{nnm-dinov2-EfficientNetB0-leak050}{acc_nn_same_photo}\% of the internal-test images whose nearest training image was a same-photograph copy correctly, against \res{nnm-dinov2-EfficientNetB0-leak050}{acc_nn_other_photo}\% of the others, and ResNet50 \res{nnm-dinov2-ResNet50-leak050}{acc_nn_same_photo}\% against \res{nnm-dinov2-ResNet50-leak050}{acc_nn_other_photo}\%.

In feature space, the copies of a photograph sit together (Fig~\ref{fig:feature_map}). With DINOv2 features, two images of the same photograph had a mean cosine similarity of \res{sim-DINOv2}{cos_within_photo}, against \res{sim-DINOv2}{cos_same_class_other_photo} for two photographs of the same class and \res{sim-DINOv2}{cos_other_class} for two classes, and the photograph explained the structure of the embedding better than the class did (silhouette \res{sim-DINOv2}{silhouette_photo} by photograph, \res{sim-DINOv2}{silhouette_class} by class). \res{sim-DINOv2}{copies_closer_to_own_original}\% of the augmented copies were more similar to their own original than to any other original of the same class. The superpixel renderings resemble their source least and gather in a region of the map shared by many photographs. BiomedCLIP features kept photographs less distinct (\res{sim-BiomedCLIP}{copies_closer_to_own_original}\% of copies closer to their own original; silhouette \res{sim-BiomedCLIP}{silhouette_photo} by photograph and \res{sim-BiomedCLIP}{silhouette_class} by class), yet its probe was still almost always right on leaked photographs, so the copies do not need to form tight clusters for a classifier to profit from them.

\genfigure{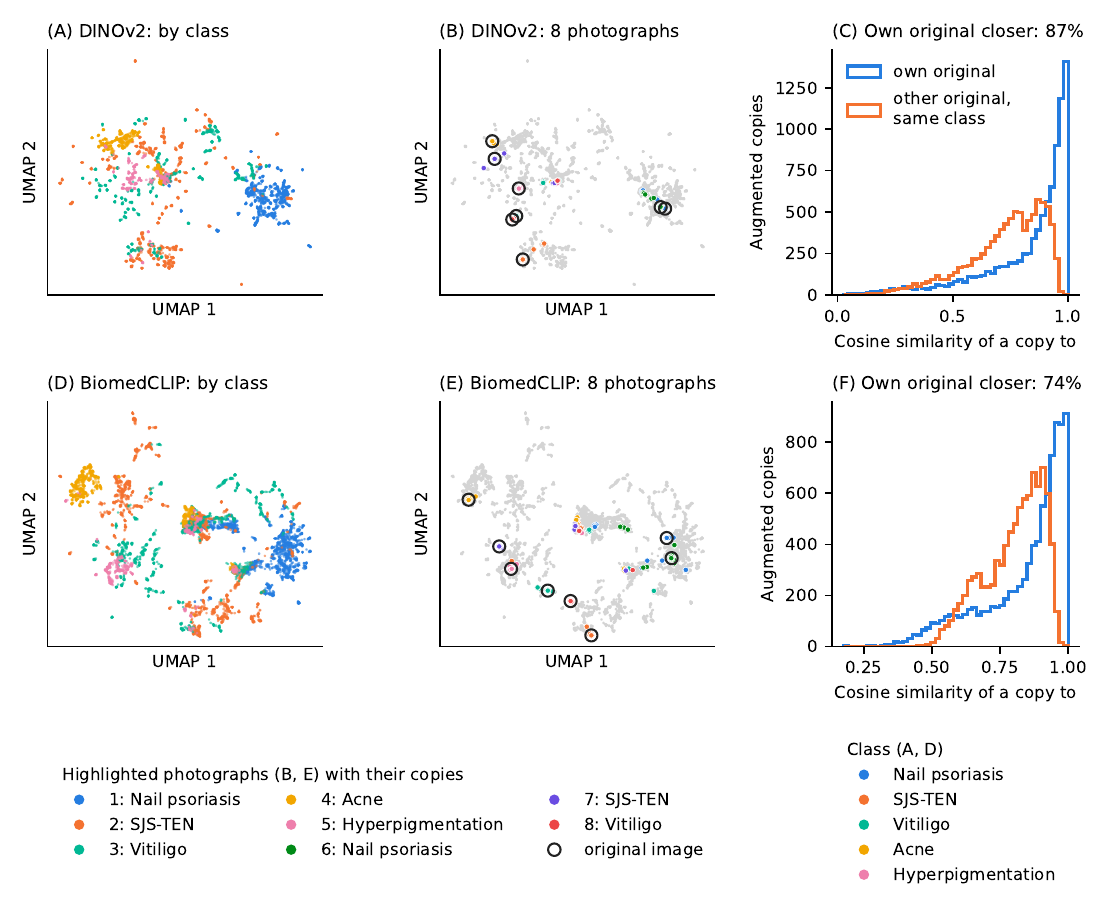}{1.0}{\textbf{The copies of a photograph sit together in feature space.} Top row: DINOv2 ViT-S/14; bottom row: BiomedCLIP. (A, D) UMAP\cite{mcinnes2018umap} of all \res{data}{n_images} images, coloured by class. (B, E) The same maps with eight photographs, chosen at random (one or two per class), coloured individually; the ring marks each original image. (C, F) For every augmented copy, its cosine similarity to its own original and to the most similar original of another photograph of the same class.}

Training on leaky data did not make the network's own features noticeably more photograph-specific. We retrained ResNet50 on the image-level and photograph-level splits of the first seed, which reproduced those runs in Table~\ref{tab:inflation} exactly, and mapped the activations of its last hidden layer (\Sfig{2}). In both models the images grouped by class rather than by photograph (silhouette \res{tf-image}{silhouette_class} and \res{tf-photo}{silhouette_class} by class, \res{tf-image}{silhouette_photo} and \res{tf-photo}{silhouette_photo} by photograph). The model trained on the image-level split kept the copies of a photograph only slightly closer together: their mean cosine similarity was \res{tf-image}{cos_within_photo} against \res{tf-photo}{cos_within_photo}, and \res{tf-image}{copies_closer_to_own_original}\% against \res{tf-photo}{copies_closer_to_own_original}\% of copies were closer to their own original than to any other of the same class. Grad-CAM\cite{selvaraju2017gradcam} did not separate the two models either (\Sfig{1}). On the \res{gc}{n_unseen} unseen photographs they made the same prediction for \res{gc}{n_same_pred}, and their maps had a median correlation of \res{gc}{corr_median} (interquartile range \res{gc}{corr_q1}--\res{gc}{corr_q3}). Both sometimes drew on the background rather than the lesion, as with the blue backdrop of the vitiligo photograph shown. Because the backbone is frozen, the copies of a photograph already lie close together in its pretrained features, so a head that is right on a training copy tends to be right on a test copy nearby without learning anything photograph-specific. On this evidence the inflation cannot be seen by inspecting the trained model; it shows only when the model is scored on photographs whose copies it has not seen.

\subsection*{Would a duplicate detector have found the copies?}
Because the filenames give the true source photograph of every image, they can be used to score the duplicate checks a careful study might have run instead (Methods; \Stab{E}). We compared the two perceptual hashes of our pipeline, alone and combined, with nearest-neighbour search on three image embeddings: the ImageNet ResNet50 backbone, self-supervised DINOv2 and SSCD, a model trained specifically for image copy detection\cite{pizzi2022sscd}. The embeddings did much better than the hashes at matching crops to their originals (top-1 retrieval \res{dedup-sscd}{crop_top1}\% for SSCD, against \res{dedup-dhash+phash}{crop_top1}\% for the combined hashes), but none of the six detectors matched more than \res{dedup-all}{max_superpixel_top1}\% of the superpixel renderings to their source. Grouping at a threshold chosen with the true labels for 99\% pair precision, a best case that a real study could not reach, every detector broke up all \res{data}{original_images} photographs, and in a grouped test split every test photograph would still have had a copy in training (\res{dedup-all}{min_test_leak}\% for all six). Scored against the 335 distinct photographs (the filename families, with the seven same-photograph pairs above merged), grouping by filename alone kept \res{dedup-filenames}{families_intact}\% of them whole (330); the other five were saved under two or three names. In a one-seventh grouped test split, \res{dedup-filenames}{test_leak}\% of the test photographs then still had a copy in training (mean over five random splits). The hash links of our pipeline joined all but one of these photographs (above).

Our own grouping depends on the 8-bit hash threshold, so we regrouped the data at thresholds from 0 to 16 bits, with and without the filename links, and split it again as in the main experiment (\Stab{G}). With the filename links, no augmented copy crossed a split at any threshold. The threshold only decided whether the seven pairs of duplicated originals were joined. With filenames alone, \res{thr-names-none}{test_leak}\% of the test images had their source photograph in the development folds, all from one such pair. Below 8 bits, up to \res{thr-names-0}{test_leak}\% did, and at 8 and 10 bits none did. Higher thresholds began to join different photographs: at 12 bits the largest group held \res{thr-names-12}{max_group_size} images and \res{thr-names-12}{mixed} groups mixed classes, and at 16 bits every image fell into one group, so no split was possible. Without the filename links, at least \res{thr-hashes}{min_test_leak}\% of the test images had their photograph in development at every threshold. The main experiment's own split had no test image whose photograph was in development, and \res{thr-main-8}{dev_leak}\% of the development images had their photograph in another fold, from the one pair of originals our grouping missed (Limitations).

\subsection*{Model comparison under cross-validation}
Table~\ref{tab:cv} and Fig~\ref{fig:cv_folds} show validation performance across the five folds. By mean macro-F1, \bestmodel{} ranked first and \worstmodel{} last (\res{\worstmodel}{cv_f1_macro}\% $\pm$ \res{\worstmodel}{cv_f1_macro_sd}\%). A Friedman test across folds, which treats the folds as independent although they share training data, did not reject the hypothesis that all models perform equally ($\chi^2_{\res{summary}{friedman_df}} = \res{summary}{friedman_chi2}$, $p = \res{summary}{friedman_p}$). The Nemenyi critical difference was \res{summary}{nemenyi_cd} rank units. That is larger than the gap between any two mean ranks, which ran from 2.4 (\bestmodel) to 5.6 (Xception), so no pair of models differed significantly. 
Mean validation macro-F1 ranged from \res{\worstmodel}{cv_f1_macro} to \res{\bestmodel}{cv_f1_macro}\%, and the fold-to-fold standard deviations (2.5--6.3 points) were about as large as the differences between models. The compact CNN, trained from scratch, reached \res{CustomCNN}{cv_f1_macro}\% $\pm$ \res{CustomCNN}{cv_f1_macro_sd}\% macro-F1. That puts it inside the range of the frozen pretrained backbones, sixth of eight. Early stopping and checkpoint selection used the same validation folds, so these figures are somewhat optimistic. We use them to rank models, not to estimate accuracy. One photograph has a version, with its copies, in each of two development folds (Limitations). Scoring the folds without it lowered each model's mean validation macro-F1 by \res{cvdup}{f1_drop_min}--\res{cvdup}{f1_drop_max} points and its accuracy by at most \res{cvdup}{acc_drop_max}, and the ranking was \res{cvdup}{ranking_unchanged}.

\begin{table}[ht]
\centering
\small
\caption{Cross-validation performance on the development folds (mean $\pm$ SD over folds). Models are ordered by mean macro-F1, the selection criterion.}\label{tab:cv}
\begin{tabular}{lcccc}
\toprule
Model & Accuracy (\%) & Balanced acc. (\%) & Macro-F1 (\%) & MCC \\
\midrule
ResNet50 & 87.2 $\pm$ 2.7 & 85.7 $\pm$ 4.7 & 85.4 $\pm$ 4.4 & 0.833 $\pm$ 0.038 \\
EfficientNetB0 & 84.4 $\pm$ 3.2 & 85.0 $\pm$ 3.3 & 84.0 $\pm$ 2.9 & 0.799 $\pm$ 0.044 \\
DenseNet121 & 84.1 $\pm$ 2.8 & 83.8 $\pm$ 4.2 & 82.1 $\pm$ 4.6 & 0.795 $\pm$ 0.036 \\
VGG16 & 82.1 $\pm$ 1.8 & 81.9 $\pm$ 3.1 & 81.1 $\pm$ 2.7 & 0.767 $\pm$ 0.027 \\
MobileNetV2 & 82.5 $\pm$ 5.8 & 80.4 $\pm$ 5.7 & 80.6 $\pm$ 6.3 & 0.772 $\pm$ 0.075 \\
CustomCNN & 81.4 $\pm$ 2.6 & 81.0 $\pm$ 3.8 & 80.3 $\pm$ 3.8 & 0.761 $\pm$ 0.034 \\
Xception & 83.1 $\pm$ 3.5 & 80.1 $\pm$ 2.3 & 80.0 $\pm$ 2.5 & 0.779 $\pm$ 0.045 \\
InceptionV3 & 80.1 $\pm$ 4.9 & 79.2 $\pm$ 6.3 & 78.2 $\pm$ 5.7 & 0.739 $\pm$ 0.067 \\
\bottomrule
\end{tabular}
\end{table}

\genfigure{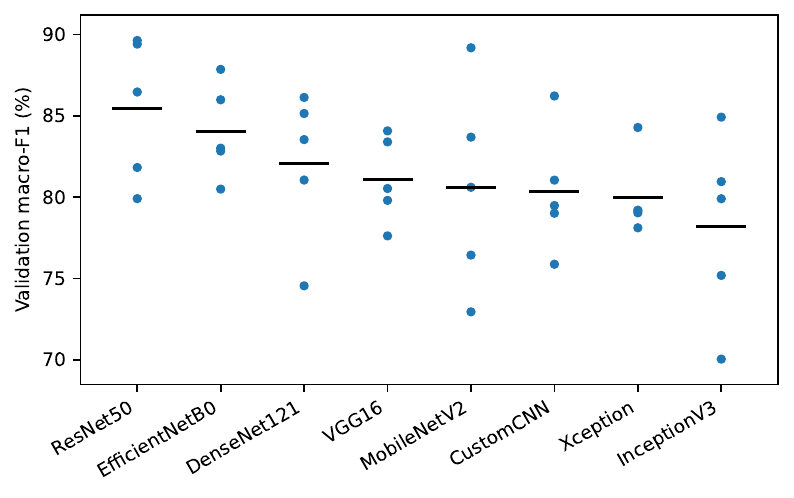}{0.7}{\textbf{Validation macro-F1 per development fold.} Each point is one model on one of the five development folds. Horizontal bars: means.}

\subsection*{Held-out test performance}
For each architecture, we averaged the outputs of its five fold models and evaluated the average once on the held-out test set (Table~\ref{tab:test}). \bestmodel{} reached \res{\bestmodel}{test_accuracy}\% accuracy (95\% CI \res{\bestmodel}{test_accuracy_ci}), \res{\bestmodel}{test_f1_macro}\% macro-F1 and an MCC of \res{\bestmodel}{test_mcc}. The ensemble of the three best architectures in cross-validation (\res{summary}{members}) reached \res{Ensemble}{test_accuracy}\% accuracy (\res{Ensemble}{test_accuracy_ci}) and \res{Ensemble}{test_f1_macro}\% macro-F1. Compared with \bestmodel{} alone, an exact McNemar test gave $p = \res{summary}{mcnemar_ens_vs_best_p_raw}$ before correction. Across all \res{summary}{n_pairs} model pairs, one had an unadjusted $p$ below 0.05 (the ensemble against Xception, $p = \res{mcnemar}{Ensemble-Xception}$), and none after Holm correction (\Stab{A}). With \res{data}{n_test_images} photographs, two models must disagree on many photographs, nearly all in one direction, before a test can tell them apart, so these results do not show that the models are equivalent. The ensemble got 40 of the 45 test photographs right, as did EfficientNetB0, and \bestmodel{} got 39.

For \bestmodel, the test result was in line with the cross-validation estimate: \res{\bestmodel}{test_accuracy}\% on test, against \res{\bestmodel}{cv_accuracy}\% $\pm$ \res{\bestmodel}{cv_accuracy_sd}\% across folds. Single-architecture test accuracy ranged from \res{InceptionV3}{test_accuracy}\% (InceptionV3 and Xception) to \res{EfficientNetB0}{test_accuracy}\% (EfficientNetB0). With \res{data}{n_test_images} test photographs, a single photograph moves accuracy by 2.2 points, and the confidence intervals of all models overlap. The order on the test set also differed from the order in cross-validation: the compact CNN, third to last across folds, matched \bestmodel{} on test (\res{CustomCNN}{test_accuracy}\%). At this sample size, rankings are not stable.

The ensemble misclassified 5 of the 45 test photographs (Table~\ref{tab:perclass-Ensemble}, Fig~\ref{fig:confusion}). It got every nail psoriasis photograph and all three hyperpigmentation photographs right. Two of the 15 SJS-TEN photographs were called acne, and three of the 10 vitiligo photographs were misclassified, two as SJS-TEN and one as acne. Acne therefore had full recall but the lowest precision (62.5\%). \bestmodel{} on its own also missed two SJS-TEN and three vitiligo photographs, plus one of the three hyperpigmentation photographs (\Stab{B}). With only three hyperpigmentation photographs in the test set, the perfect score for that class says very little.

Because the probes did well on new photographs, we also asked whether one would add to the ensemble. We fitted each probe on the training data of every development fold, as for the fold models, averaged its five test predictions, and averaged the result with the ensemble 1:1, a weighting fixed before we looked at the test set (Methods; \Stab{H}). The DINOv2 probe alone got \res{hyb-DINOv2probe}{n_correct} of the \res{data}{n_test_images} test photographs right and the BiomedCLIP probe \res{hyb-BiomedCLIPprobe}{n_correct}, against the ensemble's \res{hyb-Ensemble}{n_correct}. Combined with the ensemble, each got \res{hyb-EnsembleandDINOv2probe}{n_correct} and \res{hyb-EnsembleandBiomedCLIPprobe}{n_correct} right, so neither hybrid changed the ensemble's accuracy (McNemar $p = \res{hyb-EnsembleandDINOv2probe}{p}$ and $\res{hyb-EnsembleandBiomedCLIPprobe}{p}$). Adding the DINOv2 probe did lower the negative log-likelihood, from \res{hyb-Ensemble}{nll} to \res{hyb-EnsembleandDINOv2probe}{nll}, and the Brier score, from \res{hyb-Ensemble}{brier} to \res{hyb-EnsembleandDINOv2probe}{brier}, but with \res{data}{n_test_images} photographs we cannot tell whether the combination is better.

\begin{table}[ht]
\centering
\small
\caption{Held-out test performance. Each model's fold models are averaged; Ensemble averages the three models ranked highest in cross-validation. Brackets: 95\% group-bootstrap confidence intervals.}\label{tab:test}
\begin{tabular}{lccccc}
\toprule
Model & Accuracy (\%) & Balanced acc. (\%) & Macro-F1 (\%) & MCC & AUC (\%) \\
\midrule
ResNet50 & 86.7 [75.6, 95.6] & 84.7 & 84.3 [64.1, 95.3] & 0.827 [0.692, 0.942] & 97.6 \\
EfficientNetB0 & 88.9 [77.8, 97.8] & 86.0 & 84.3 [65.9, 96.1] & 0.857 [0.736, 0.969] & 98.2 \\
DenseNet121 & 84.4 [73.3, 93.3] & 88.3 & 86.2 [66.6, 94.5] & 0.800 [0.649, 0.916] & 97.1 \\
VGG16 & 80.0 [66.7, 91.1] & 85.3 & 78.7 [61.0, 90.3] & 0.751 [0.602, 0.888] & 98.1 \\
MobileNetV2 & 80.0 [68.8, 91.1] & 80.0 & 78.8 [56.3, 90.4] & 0.748 [0.601, 0.880] & 94.8 \\
CustomCNN & 86.7 [75.6, 95.6] & 88.7 & 85.1 [67.4, 95.2] & 0.833 [0.715, 0.943] & 95.2 \\
Xception & 75.6 [62.2, 86.7] & 80.7 & 77.1 [57.2, 86.8] & 0.690 [0.516, 0.831] & 94.2 \\
InceptionV3 & 75.6 [62.2, 86.7] & 78.7 & 74.2 [55.0, 86.6] & 0.689 [0.528, 0.831] & 95.7 \\
Ensemble & 88.9 [80.0, 97.8] & 91.3 & 89.2 [70.4, 97.3] & 0.859 [0.737, 0.970] & 98.2 \\
\bottomrule
\end{tabular}
\end{table}

\begin{table}[ht]
\centering
\small
\caption{Per-class held-out test performance of the ensemble.}\label{tab:perclass-Ensemble}
\begin{tabular}{lcccr}
\toprule
Class & Precision (\%) & Recall (\%) & F1 (\%) & Support \\
\midrule
Nail psoriasis & 100.0 & 100.0 & 100.0 & 12 \\
SJS-TEN & 86.7 & 86.7 & 86.7 & 15 \\
Vitiligo & 100.0 & 70.0 & 82.4 & 10 \\
Acne & 62.5 & 100.0 & 76.9 & 5 \\
Hyperpigmentation & 100.0 & 100.0 & 100.0 & 3 \\
\bottomrule
\end{tabular}
\end{table}

\genfigure{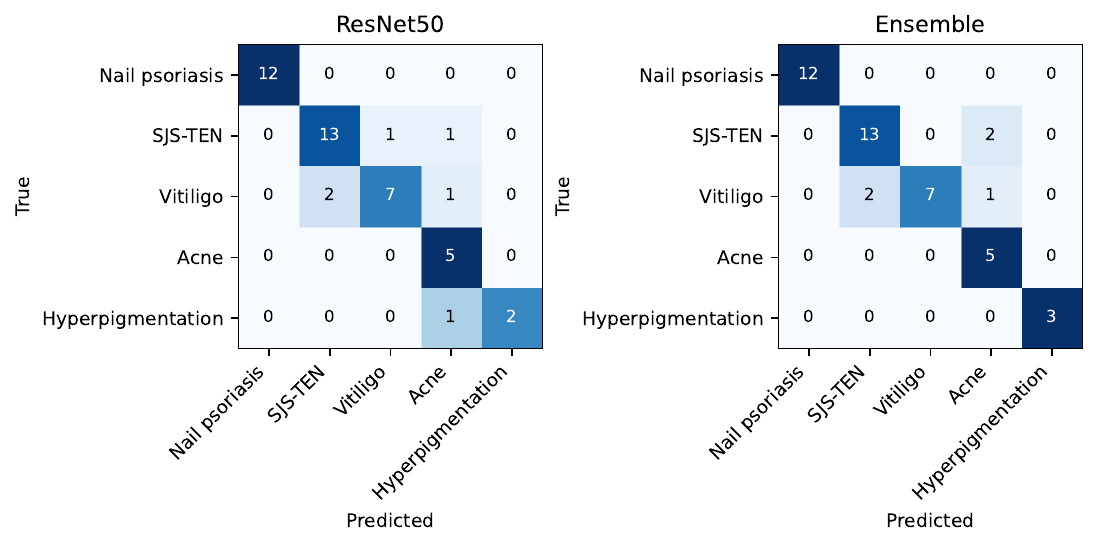}{0.95}{\textbf{Held-out test confusion matrices.} Left: the best single architecture. Right: the ensemble. Cells give counts; shading gives the row-normalised rate.}

\subsection*{Calibration and uncertainty}
Table~\ref{tab:uncertainty} compares deterministic predictions with predictions averaged over \res{data}{mc_samples} MC-dropout samples per fold model. For the ensemble, expected calibration error was \res{Ensemble}{ece_det}\% (95\% CI \res{Ensemble}{ece_det_ci}) without MC dropout and \res{Ensemble}{ece_mc}\% (\res{Ensemble}{ece_mc_ci}) with it (Fig~\ref{fig:reliability}). As a way to separate wrong predictions from correct ones, the softmax entropy of the deterministic ensemble gave an AUROC of \res{Ensemble}{err_auroc_softmax_entropy} (\res{Ensemble}{err_auroc_softmax_entropy_ci}), MC-dropout predictive entropy \res{Ensemble}{err_auroc_mc_entropy} (\res{Ensemble}{err_auroc_mc_entropy_ci}) and mutual information \res{Ensemble}{err_auroc_mutual_info} (\res{Ensemble}{err_auroc_mutual_info_ci}). Referring the cases with the highest softmax entropy raised the ensemble's accuracy on the cases kept from \res{Ensemble}{acc_refer_det_0}\% (no referral) to \res{Ensemble}{acc_refer_det_10}\% at 10\% referral and \res{Ensemble}{acc_refer_det_20}\% at 20\%. Ranking by MC-dropout entropy instead gave \res{Ensemble}{acc_refer_10}\% and \res{Ensemble}{acc_refer_20}\% (Fig~\ref{fig:referral}).

Against the deterministic ensemble, MC dropout made no detectable difference. Paired over the same bootstrap resamples, it changed expected calibration error by \res{mcdiff}{ece} points (95\% CI \res{mcdiff}{ece_ci}), the Brier score by \res{mcdiff}{brier} (\res{mcdiff}{brier_ci}), negative log-likelihood by \res{mcdiff}{nll} (\res{mcdiff}{nll_ci}), the error-detection AUROC by \res{mcdiff}{auroc_mutual_info} with mutual information (\res{mcdiff}{auroc_mutual_info_ci}) and by \res{mcdiff}{auroc_mc_entropy} with predictive entropy (\res{mcdiff}{auroc_mc_entropy_ci}), and accuracy after 20\% referral by \res{mcdiff}{refer20} points (\res{mcdiff}{refer20_ci}). Every interval includes zero (\Stab{C} and \Stab{D}). For single models the picture was mixed. MC dropout lowered calibration error for six of the eight architectures (for \bestmodel, from \res{\bestmodel}{ece_det}\% to \res{\bestmodel}{ece_mc}\%) but raised it for VGG16 and InceptionV3. With \res{data}{n_test_images} test photographs in 15 calibration bins, most bins hold only a few photographs, and the intervals are wide: for \bestmodel{} they overlap (\res{\bestmodel}{ece_det_ci} and \res{\bestmodel}{ece_mc_ci}). MC dropout also changes some predictions. \bestmodel{} was right on \res{\bestmodel}{accuracy_mc}\% of test photographs with it and \res{\bestmodel}{test_accuracy}\% without, which is why its referral curve starts lower. Ranked by softmax entropy, referring 20\% of cases (9 photographs) removed three of the ensemble's five errors, and referring 30\% (14 photographs) removed all five, which is why accuracy on the cases kept reached \res{Ensemble}{acc_refer_det_30}\%. One of the two misclassified SJS-TEN photographs was the 4th most uncertain of the 45, but the other was the 14th, so it was referred only at 30\%.

\begingroup\renewenvironment{tabular}{\begin{adjustbox}{max width=\linewidth}\plaintabular}{\endplaintabular\end{adjustbox}}%
\begin{table}[ht]
\centering
\small
\caption{Calibration and uncertainty on the held-out test set. ECE in \%. AUROC$_\text{err}$: how well each score separates wrong from correct predictions (softmax H: deterministic; MC H and MI: MC dropout). Last column: accuracy on the 80\% of cases kept after referring the 20\% with the highest MC-dropout entropy; the same with deterministic softmax entropy is in Appendix Table D.}\label{tab:uncertainty}
\begin{tabular}{lcccccccc}
\toprule
Model & ECE det. & ECE MC & NLL det. & NLL MC & AUROC$_\text{err}$ softmax H & AUROC$_\text{err}$ MC H & AUROC$_\text{err}$ MI & Acc. @20\% referred \\
\midrule
ResNet50 & 14.5 & 9.4 & 0.598 & 0.439 & 0.791 & 0.861 & 0.816 & 91.7 \\
EfficientNetB0 & 8.2 & 6.0 & 0.466 & 0.454 & 0.780 & 0.791 & 0.795 & 88.9 \\
DenseNet121 & 14.5 & 10.2 & 0.508 & 0.453 & 0.801 & 0.805 & 0.812 & 88.9 \\
VGG16 & 8.3 & 14.8 & 0.459 & 0.411 & 0.944 & 0.943 & 0.919 & 94.4 \\
MobileNetV2 & 21.1 & 18.1 & 0.751 & 0.712 & 0.657 & 0.648 & 0.688 & 77.8 \\
CustomCNN & 14.9 & 11.5 & 0.529 & 0.526 & 0.701 & 0.697 & 0.675 & 91.7 \\
Xception & 13.6 & 13.1 & 0.657 & 0.611 & 0.703 & 0.727 & 0.757 & 75.0 \\
InceptionV3 & 11.3 & 17.4 & 0.587 & 0.590 & 0.773 & 0.743 & 0.695 & 80.6 \\
Ensemble & 10.3 & 11.4 & 0.396 & 0.384 & 0.855 & 0.835 & 0.865 & 91.7 \\
\bottomrule
\end{tabular}
\end{table}
\endgroup
\genfigure{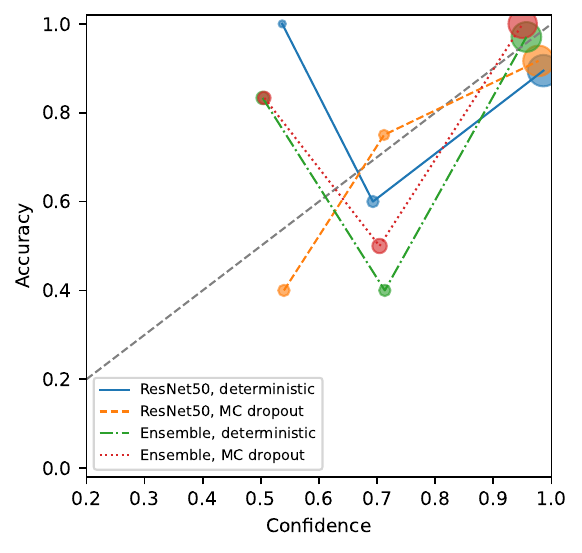}{0.5}{\textbf{Reliability diagram on the held-out test set.} A perfectly calibrated model lies on the diagonal. Five equal-width confidence bins, for legibility; the calibration errors in the text use 15. Marker area is proportional to the number of photographs in each bin.}
\genfigure{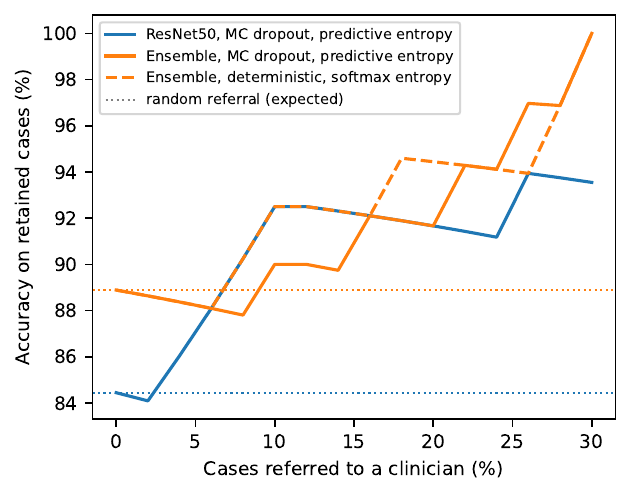}{0.55}{\textbf{Uncertainty-based referral.} Accuracy on the cases kept as the most uncertain cases are referred. Solid: \bestmodel{} and the ensemble with MC dropout, ranked by predictive entropy. Dashed: the deterministic ensemble, ranked by softmax entropy. Dotted: expected accuracy when cases are referred at random, which equals accuracy without referral (deterministic ensemble, orange; \bestmodel{} with MC dropout, blue). Each MC-dropout curve starts from that model's MC-dropout accuracy (\res{\bestmodel}{accuracy_mc}\% for \bestmodel, against \res{\bestmodel}{test_accuracy}\% deterministic).}

\subsection*{Model size and cost}
Table~\ref{tab:efficiency} lists parameter counts, training time and inference time. The custom CNN has \res{CustomCNN}{params_trainable} trainable parameters. The frozen backbones only train their classifier heads, but they still carry their full ImageNet weights at inference. In absolute terms, the cost differences were small: every model classified an image in 1.05--2.26\,ms when run in batches on the GPU. The compact CNN, with \res{CustomCNN}{params_total_m}\,M parameters in total, was the smallest model and the fastest at inference (1.05\,ms per image). It matched \bestmodel{} (\res{\bestmodel}{params_total_m}\,M) on the test set, but it ranked lower across folds and took the longest to train, because all of its layers are trained. Among the backbones, EfficientNetB0 (\res{EfficientNetB0}{params_total_m}\,M) offered the best balance: second across folds, the highest single-model test accuracy, and one of the fastest to train.

\begin{table}[ht]
\centering
\small
\caption{Model size and cost. Training time and best epoch are means over folds; inference time is the median over folds of batched prediction (batch 32) on the training GPU.}\label{tab:efficiency}
\begin{tabular}{lrrrrr}
\toprule
Model & Trainable params & Total params (M) & Train time (min) & Best epoch & Inference (ms/img) \\
\midrule
ResNet50 & 1,182,725 & 24.77 & 7.7 & 14 & 2.08 \\
EfficientNetB0 & 659,461 & 4.71 & 3.8 & 6 & 1.50 \\
DenseNet121 & 657,413 & 7.69 & 7.6 & 9 & 2.17 \\
VGG16 & 395,269 & 15.11 & 5.6 & 7 & 2.02 \\
MobileNetV2 & 658,437 & 2.92 & 2.4 & 2 & 1.26 \\
CustomCNN & 819,573 & 0.82 & 9.7 & 26 & 1.05 \\
Xception & 1,052,677 & 21.92 & 7.4 & 14 & 2.26 \\
InceptionV3 & 1,051,653 & 22.85 & 7.8 & 32 & 1.65 \\
\bottomrule
\end{tabular}
\end{table}

\section*{Discussion}
The main finding of this study is about the data, not the models. The dataset's \res{data}{n_images} images come down to \res{data}{original_images} original photographs, because each photograph was released with 27 augmented copies. Splitting by image would put copies of essentially every test photograph into training, and a model could then score well by recognising photographs it had already seen instead of recognising disease. Grouping by source photograph closes that route, but it also shrinks the test set to \res{data}{n_test_images} photographs, and the cost is wide confidence intervals: the ensemble's 95\% interval for accuracy spans \res{Ensemble}{test_accuracy_ci}\%. We think those intervals, more than the point estimates, are the appropriate summary of what this dataset can show. Datasets released in pre-augmented form should say so, and they should keep the link between each copy and its source so that users can split by source.

This matters beyond our own results. Every published study that describes how it split this dataset divided it by image, and the dataset page does not mention the augmentation. Where a study split this dataset by image, its reported accuracy is likely to reflect, to a large extent, recognition of photographs seen in training, and should not be read as performance on new photographs or patients. Where a study does not describe its split, we cannot tell. Our own numbers are not directly comparable with theirs, because the models, input resolutions and training differ. Training the same models under all three splits measured the inflation directly. An image-level split overstated accuracy on new photographs by about \res{infl-image}{gap_originals} points, and grouping by perceptual hash, a common remedy for duplicates, removed almost none of it (\res{infl-hash}{gap_originals} points remained). Scored against the filenames, pretrained and copy-detection embeddings retrieved crops well but kept no photograph whole, because none links the superpixel renderings to their source. A linear probe on frozen features, which cannot adapt its features to the training images, still scored perfectly on internal-test photographs whose copies it had seen. The graded-leakage experiment shows that the overstatement scales with the amount of leakage, and within one test set the leaked photographs were classified correctly more often than the clean ones. The nearest-neighbour analysis shows why so little learning is needed: for nearly every test image under an image-level split, the most similar training image is a copy of the same photograph, and a classifier that only copies that image's label scores almost perfectly. An image-level split makes near-perfect accuracy easy to reach on this dataset, but it does not guarantee it: one study that split by image reported 86.1\%\cite{awal2026}. In either case, the figure says little about new photographs. A public course project that split by photograph and fine-tuned ResNet50 at $224\times224$ pixels reached 94.2\% on 52 test photographs\cite{tiwari2026course}, which is inside the ensemble's confidence interval in our study. Because the filenames record each copy's source, grouping by filename is a cheap safeguard for anyone using this dataset, and our benchmark suggests that generic duplicate detection is not a substitute for it.

Evaluated this way, no architecture was significantly better than another. No pair was separated across folds, and no pair differed on the test set after correction. This is an absence of evidence, not evidence of equivalence: \res{data}{n_test_images} test photographs can only reveal large differences. The compact CNN, trained from scratch at $128\times128$ pixels, fell inside the range of the frozen ImageNet backbones: sixth of eight across folds, and within one photograph of the best single model on test. At this resolution and data size, frozen pretrained features gave no clear advantage. Fine-tuning helped somewhat: in the split-inflation experiment, EfficientNetB0 and ResNet50 fine-tuned on photograph-level splits reached \res{ft-photo-cnn}{acc_unseen}\% on the test photographs, against \res{ft-photo-cnn}{acc_unseen_frozen}\% with frozen backbones. Better pretrained features at a higher resolution may matter more. With self-supervised features computed at 224 pixels, a linear classifier trained on the development data of the split-inflation experiment reached \res{infl-photo-DINOv2probe}{acc_unseen}--\res{infl-hash-DINOv2probe}{acc_unseen}\% on the same \res{data}{n_test_images} test photographs (\res{hyb-DINOv2probe}{accuracy}\% when averaged over probes fitted on the five cross-validation folds, \Stab{H}), against the ensemble's \res{Ensemble}{test_accuracy}\%, a difference of fewer than three photographs. Its resolution and training data differ from our models', so the comparison is indicative only. Fine-tuning the ViT itself did not improve on the probe. A probe on BiomedCLIP, pretrained on biomedical figures, did not do better than one on the general-purpose DINOv2 features, and averaging either probe with the ensemble left its test accuracy unchanged. DINOv2 was also pretrained on images retrieved from the web, and this dataset was partly collected online, so some of its photographs may have been in the pretraining data. The accuracies in our benchmark are what these architectures reach under our settings, not a ceiling for the dataset.

The ensemble was about as good as the best single models, not better. It was right on one more test photograph than \bestmodel{} (McNemar $p=\res{summary}{mcnemar_ens_vs_best_p}$) and on as many as EfficientNetB0. Its real advantages were elsewhere. It had the lowest negative log-likelihood (\res{Ensemble}{nll_det}) and Brier score (\res{Ensemble}{brier_det}) of all the deterministic predictions (\Stab{C}), and its uncertainty separated errors from correct predictions well (AUROC \res{Ensemble}{err_auroc_softmax_entropy} from softmax entropy alone). On top of the ensemble, MC dropout made no detectable difference for calibration, error detection or referral: every paired interval included zero, and ranking by MC-dropout entropy referred slightly worse than the ensemble's own softmax entropy. That null result fits with reports that deep ensembles give uncertainty estimates at least as good as MC dropout\cite{lakshminarayanan2017,ovadia2019}. It is also unsurprising here, because dropout only acts on the classifier heads of frozen backbones. For single models, MC dropout lowered calibration error in six of eight architectures, though with wide intervals, and the deterministic ensemble reached the lowest negative log-likelihood and Brier score without any sampling.

Clinically, the errors that matter most are the two missed SJS-TEN photographs, which the ensemble called acne. SJS-TEN is a dermatological emergency, and labelling it as acne could delay treatment. Uncertainty-based referral would have caught both photographs only at 30\% referral, not at 20\%. A system meant for triage would need a higher referral rate or a decision threshold that leans towards SJS-TEN, as well as clinical validation. Vitiligo was the other weak class, with three of its ten photographs misclassified. The hyperpigmentation results rest on three test photographs, and we would not read anything into them.

\subsection*{Limitations}
The dataset has no patient identifiers. Grouping by filename and perceptual hash removes exact and near-exact copies, but it cannot guarantee that different photographs of the same patient stay in one partition, so our estimates may still be optimistic for truly unseen patients. The dataset holds only \res{data}{original_images} original photographs, and at most 335 distinct ones. The test set therefore has \res{data}{n_test_images}, and the smallest class, hyperpigmentation, has only three, so the confidence intervals are wide and the per-class results for the small classes are anecdotal. A later check with a copy-detection model found seven pairs of originals that are one photograph saved under two names. Our grouping kept six of them together. The seventh, a hyperpigmentation photograph, has its two versions, each with its copies, in development folds 3 and 5, so it can affect cross-validation but not the test set. Leaving it out lowered each model's mean validation macro-F1 by at most \res{cvdup}{f1_drop_max} points and did not change the ranking. Perceptual hashing also joined some different photographs taken in similar settings (bare backs against a dark background, close-ups of nails). That keeps them in one partition and cannot cause leakage, but it slightly reduces the number of independent groups. Thresholds of 8 and 10 bits kept every test photograph out of development; lower ones missed some of the duplicated originals, and higher ones began to merge classes (\Stab{G}). The hashes also miss copies that were cropped heavily or rotated by angles other than multiples of $90^\circ$. Everything was evaluated on one dataset, collected from hospitals and online sources with unknown acquisition protocols, demographics and skin-tone distribution. There is no external test set, and we do not know how the models would do on other populations\cite{daneshjou2022}. We downsampled the images to $128\times128$ pixels and kept the pretrained backbones frozen in the main benchmark, and both choices may understate what these architectures can do: in the split-inflation experiment, partial fine-tuning raised two of the backbones' accuracy on the test photographs by \res{ft}{d_unseen_cnn_min}--\res{ft}{d_unseen_cnn_max} points. MC dropout only acts on the classifier heads, so it captures uncertainty in those layers and not in the frozen feature extractors. Model selection, early stopping and checkpoint choice all used the validation folds, so the cross-validation estimates are somewhat optimistic, and the Friedman and Nemenyi tests treat folds that share training data as independent. We used a single held-out test split of \res{data}{n_test_images} photographs; repeated or nested grouped cross-validation over all \res{data}{original_images} photographs would give tighter estimates. The split-inflation experiment used three of the eight architectures, three seeds and one internal split per seed, and its unseen set is the same \res{data}{n_test_images} test photographs, so its gaps are only accurate to a few points. The same holds for the graded-leakage experiment, which used two networks and two probes, and whose single levels differ by a few points between seeds. Our review of published results covers the studies we could find and read. It may have missed some, and two were read in abstract only. Finally, this is a research benchmark. It has not been evaluated prospectively or against clinicians.

\section*{Conclusion}
The \res{data}{n_images} images in this dataset come from only \res{data}{original_images} photographs, and any valid evaluation has to group them by photograph. The published studies that describe their split did not, and their accuracies of up to 99.9\% are unlikely to reflect performance on new photographs. Trained on an image-level split, the same kinds of model overstated their accuracy on new photographs by about \res{infl-image}{gap_originals} points, still about \res{ft-image-cnn}{gap_originals} with fine-tuned backbones, and neither perceptual hashes nor image embeddings would have grouped all the copies. Split by photograph, a compact CNN, frozen ImageNet backbones and a three-model ensemble reached test accuracies of \res{InceptionV3}{test_accuracy}--\res{Ensemble}{test_accuracy}\% with overlapping confidence intervals, and none was significantly better than another, though the test set can only reveal large differences. MC dropout made no detectable difference to the ensemble's calibration, error detection or referral. A reliable comparison will need more independent photographs, ideally with patient identifiers, and an external test set.

\section*{Materials and methods}

\subsection*{Dataset}
We used version 1 of the Skin Disease Classification Dataset\cite{khushbu2024dataset}. It has five classes: acne (1{,}148 images), hyperpigmentation (700), nail psoriasis (2{,}520), SJS-TEN (3{,}164) and vitiligo (2{,}016). The images were collected from hospitals and online sources, and the dataset provides no patient identifiers or other metadata. The release is already augmented: it holds \res{data}{original_images} original photographs, and each appears with 27 copies whose filenames record the operation and the photograph they came from (for example, \texttt{Crop-0350\_03003227} is a crop of photograph \texttt{3227}). We used the archive from Mendeley Data, in which each class is a nested zip file. For Kaggle, we unpacked these into one folder per class without changing any image, and loaded all \res{data}{n_images} images. Images were read in RGB colour order and resized to $128\times128$ pixels with area interpolation. The models received raw pixel values in $[0,255]$, and each applies its own input normalisation (below). This study involved only secondary analysis of this publicly released dataset (CC BY 4.0), which contains no patient identifiers or other metadata. We collected no new data and had no contact with patients, so informed consent was not required and no additional ethical approval was sought.

\subsection*{Duplicate-aware grouping}
We assigned each image to a group with a union--find procedure over two kinds of link. (i) \emph{Filename links}: images in the same class whose filenames reduce to the same source stem after removing the extension, export-tool suffixes of the form \texttt{\_jpg.rf.<hash>}, and the augmentation prefix (\texttt{Crop-}, \texttt{padd-}, \texttt{superpixels-}, \texttt{hue-}, \texttt{saturation-}, \texttt{flip-} or \texttt{Resize-} with its numeric parameters). Because the parameters run straight into the source name, we matched a prefixed name to the longest original filename in its class that it ends with. These links turned out to be essential. Crops and superpixel renderings of a photograph do not resemble it closely enough for a perceptual hash, and an earlier run of this study that grouped by hashes alone left every one of the 341 photographs with copies on both sides of the train--test split. (ii) \emph{Hash links}: images that look the same once re-encoding, resizing, recolouring, padding, mirroring and rotation are allowed for. We converted each image to greyscale and cropped any uniform frame around it, so that a copy shrunk onto a black canvas is compared by its content. We then computed two 64-bit perceptual hashes\cite{zauner2010}, a difference hash and a discrete-cosine-transform hash, for each of the eight flips and $90^\circ$ rotations of the cropped image. Two images were linked when, for the stored form of one and some flip or rotation of the other, both hashes differed in at most 8 of 64 bits. Requiring both hashes to agree matters. In a pilot on this dataset, the difference hash alone linked unrelated black-padded and smooth images, and union--find chained those links into a single group of 561 images spanning all five classes. Hash links are made across classes, so a copy filed under two labels is caught as well. Linked images form one group, and a group is never split between partitions. We set the threshold to err towards merging, because a spurious link only keeps two unrelated images in the same partition, while a missed link lets a copy of a training image into evaluation.

\subsection*{Splits}
A stratified group split (scikit-learn \texttt{StratifiedGroupKFold}, seed 42) set aside one of seven stratified group folds (\res{data}{n_test_images} of the \res{data}{n_groups} groups, that is \res{data}{n_test_images} of the \res{data}{original_images} photographs and \res{data}{n_test_images_with_copies} of the \res{data}{n_images} images, about 13\%) as a held-out test set. We divided the remaining development set into five grouped, stratified folds, numbered 1--5 here and 0--4 in the released split file. The test set played no part in training, model selection, early stopping or any hyperparameter choice. Models were trained, and stopped early, on all images in their partitions, augmented copies included, but every validation and test metric counts original photographs only. The copies of one photograph are not independent cases, and scoring them would weight each photograph 28 times over and narrow the confidence intervals without adding any evidence. The split of every image is released with the code.

\subsection*{Models}
The custom CNN has four blocks of two $3\times3$ convolutions (16, 32, 64 and 192 filters), each followed by batch normalisation\cite{ioffe2015batchnorm} and a LeakyReLU activation (slope 0.1), with $2\times2$ max pooling after each block. We added batch normalisation after a pilot run in which one of five folds never got past the trivial solution without it. The head is global average pooling, a 1{,}536-unit dense layer with LeakyReLU, dropout (rate 0.4) and a five-way softmax. Its inputs are scaled to $[0,1]$.

The seven transfer models use ImageNet-pretrained\cite{deng2009imagenet} VGG16\cite{simonyan2015vgg}, ResNet50\cite{he2016resnet}, MobileNetV2\cite{sandler2018mobilenetv2}, EfficientNetB0\cite{tan2019efficientnet}, DenseNet121\cite{huang2017densenet}, InceptionV3\cite{szegedy2016inception} and Xception\cite{chollet2017xception} backbones without their top layers. The backbones are frozen and run in inference mode, so their batch-normalisation statistics stay fixed\cite{ioffe2015batchnorm}. Each backbone gets the preprocessing its weights were trained with: RGB-to-BGR conversion and ImageNet mean subtraction for VGG16 and ResNet50, scaling to $[-1,1]$ for MobileNetV2, InceptionV3 and Xception, ImageNet mean and standard-deviation normalisation for DenseNet121, and raw $[0,255]$ input for EfficientNetB0, which rescales internally. Each backbone is followed by global average pooling and a trainable head of one or two ReLU dense layers (512, or 512 and 256 units) with dropout (0.3--0.5). For ResNet50, EfficientNetB0 and Xception, batch normalisation follows the first dense layer. The exact heads are in the released code. All dense layers carry an L2 weight penalty of $10^{-4}$.

\subsection*{Training}
We trained the models with Adam\cite{kingma2015adam} (learning rate $10^{-3}$, batch size 32) to minimise categorical cross-entropy, with class weights inversely proportional to class frequency in the training folds. Augmentation was applied on the fly to training images only: random horizontal and vertical flips, rotation up to $\pm20^\circ$, translation up to $\pm20\%$ and zoom up to $\pm20\%$. Training ran for at most 150 epochs for the custom CNN and 50 for the transfer models. The learning rate was halved after 10 epochs without improvement in validation loss (minimum $10^{-7}$), training stopped after 20 such epochs, and we kept the weights from the epoch with the lowest validation loss. Each fold used its own fixed random seed, shared by all architectures so that they see the same augmentation stream. The experiments ran in Keras~3 with the TensorFlow backend on a Kaggle NVIDIA Tesla T4 GPU (16\,GB) with mixed precision.

\subsection*{Split-inflation experiment}
To measure how much the split changes the reported accuracy, we split the \res{data}{n_dev_images} development photographs and their copies three ways, leaving the held-out test set untouched: by image, stratified by class at random, which divides the data by image as the published studies did; by groups formed from hash links alone, with the hashes and threshold above but without filename links; and by the source-photograph groups of the main experiment. Each split set aside one seventh of its images or groups as an internal test set and one sixth of the rest for validation (about 71/14/14\%, close to the 70/15/15 of the published studies), using \texttt{StratifiedGroupKFold}. For each split and each of \res{infl}{n_seeds} seeds we trained the compact CNN, EfficientNetB0 and ResNet50 as described under Training, stopping early on the split's own validation set, as a study using that split would. We did not use Monte Carlo dropout here. Each model was scored on its internal test set, on all images and on original photographs only, and on the original photographs of the held-out test set, which stand in for new photographs. For each split we also recorded the share of internal-test images whose source photograph had at least one image in training. These \res{infl}{n_runs} runs used Keras~3 with the PyTorch backend, in full precision, on a local NVIDIA GeForce GTX 1650 GPU (4\,GB). The three splits are compared with one another within this setup. Its photograph-level condition is not meant to reproduce the main benchmark, which used other hardware and precision and averaged five fold models per architecture.

We also fitted a linear probe on the same splits. Each image was resized, keeping its aspect ratio, to a short side of 224 pixels with both sides rounded to multiples of 14, normalised with the ImageNet mean and standard deviation, and passed through a frozen DINOv2 ViT-S/14\cite{oquab2024dinov2}. The L2-normalised class-token embedding (384 dimensions) was the feature vector. On the training part of each split we fitted multinomial logistic regressions with balanced class weights (scikit-learn) for $C \in \{10^{-2}, 10^{-1}, \dots, 10^{4}\}$, kept the one with the lowest log-loss on the split's validation images, and scored it as above. We repeated the probe with BiomedCLIP\cite{zhang2025biomedclip}, a ViT-B/16 image encoder trained contrastively on 15 million figure--caption pairs from PubMed Central articles, using its own preprocessing (short side 224 pixels with bicubic resampling, centre crop and CLIP normalisation) and its L2-normalised 512-dimensional image embedding. Features were computed once, on a CPU.

To test whether frozen backbones explain the gaps, we repeated the image-level and photograph-level conditions with partial fine-tuning, on the same splits and seeds. EfficientNetB0 and ResNet50 were first trained as above with the backbone frozen. Training then continued from the weights with the lowest validation loss, with the top 30\% of the backbone's layers trainable (batch normalisation stayed frozen), at a learning rate of $10^{-5}$ for up to 30 epochs, stopping after 10 epochs without improvement in validation loss. The weights kept were those of the fine-tuning stage with the lowest validation loss. For a transformer we fine-tuned DINOv2 ViT-S/14\cite{oquab2024dinov2} in PyTorch, following the same recipe as closely as possible: images resized to $224\times224$ pixels with ImageNet normalisation, the same augmentation, class-weighted cross-entropy and Adam with batch size 32. A linear head on the class token concatenated with the mean patch token was trained with the backbone frozen (learning rate $10^{-3}$, up to 30 epochs), and then the last four of the twelve transformer blocks and the final layer normalisation were trained with it (learning rate $10^{-5}$, up to 30 epochs), in mixed precision. All \res{ft}{n_runs} runs kept weights from the fine-tuning stage and ran on the same GTX 1650.

\subsection*{Graded leakage}
To fill in the levels between the image-level and photograph-level splits, we started from the photograph-level split of each seed and chose a share $f \in \{0, 0.25, 0.5, 0.75, 1\}$ of its internal-test photographs, at random within each class. For each chosen photograph we moved 70\% of its augmented copies, the training share of an image-level split, from the internal test into training. Its original image and remaining copies stayed in the internal test, so every internal-test photograph was still scored, and the validation set and the unseen photographs were unchanged. The levels were nested: the photographs leaked at 25\% were also leaked at 50\%. On these splits we fitted both linear probes as above and trained EfficientNetB0 and ResNet50 as in the split-inflation experiment, with three seeds each (the 0\% level is the photograph-level split itself, so its network runs are those of that experiment). Each model was scored on the internal-test originals, on the leaked and the clean ones separately, and on the unseen photographs.

\subsection*{Nearest-neighbour and feature-space analysis}
For every split of the two experiments above and for three frozen feature spaces (DINOv2, SSCD and BiomedCLIP, each L2-normalised), we found each internal-test image's most cosine-similar training image and recorded whether it came from the same source photograph. A 1-nearest-neighbour classifier, which takes that image's label, was scored on the internal test and on the unseen photographs. For each trained model and probe we also compared its accuracy on internal-test images whose nearest training image was a same-photograph copy with its accuracy on the others. On all \res{data}{n_images} images we computed the mean cosine similarity between images of the same photograph, between photographs of the same class and between classes, and the cosine silhouette score with photographs and with classes as the clusters (on a random sample of 4{,}000 images). For each augmented copy we compared its similarity to its own original with its similarity to the most similar original of another photograph of the same class. The two-dimensional maps are UMAP embeddings\cite{mcinnes2018umap} (30 neighbours, minimum distance 0.1, cosine metric), used for display only.

To see whether training on a leaky split changes what a network learns, we retrained ResNet50 on the image-level and photograph-level splits of the first seed as in the split-inflation experiment and kept the weights; both runs reproduced the earlier ones exactly. For every image we took the activations of the last hidden layer (256 units, the input to the softmax layer), L2-normalised them, and computed the same similarities, silhouette scores and UMAP maps as for the frozen features. For Grad-CAM\cite{selvaraju2017gradcam} we took the gradient of the predicted class's logit with respect to the output of the last $8\times8$ stage of the backbone (\texttt{conv4\_block6\_out}; the final stage is only $4\times4$ at 128 pixels), averaged it over space to weight the channels, kept the positive part of the weighted sum and scaled each map to $[0,1]$. Maps were computed for all unseen photographs and compared between the two models by Pearson correlation. The photographs shown, one per class, were drawn at random before any map was computed.

\subsection*{Duplicate-detector benchmark}
To test whether generic duplicate detection would have found the copies, we scored six detectors against the filename families as ground truth: the difference and DCT hashes of our pipeline (after border cropping, best of the eight flips and $90^\circ$ rotations), their combination as used for our hash links, and the cosine similarity of three embeddings. These were the pooled features of the ImageNet ResNet50 backbone, the class token of DINOv2 ViT-S/14\cite{oquab2024dinov2} and SSCD, a ResNet50 descriptor trained for image copy detection\cite{pizzi2022sscd}. Each detector was scored on all pairs of the \res{data}{n_images} images by average precision and ROC AUC for same-photograph pairs; by retrieval, whether each augmented copy's own original was its nearest image of another file; and by grouping. For grouping, we formed union--find groups at the similarity that gives 99\% pair precision, chosen with the true labels and so a best case for each detector, and at 8 bits for the hashes. We then counted the photographs kept whole and, for a one-seventh grouped test split, the test photographs that had another image of the same photograph in training. The benchmark runs on a CPU, and its code and outputs are released with the rest.

To test how our own grouping depends on its threshold, we regrouped all images at hash thresholds of 0, 2, 4, 6, 8, 10, 12 and 16 bits, with and without the filename links (and with filename links alone), and split each grouping as in the main experiment (same procedure, folds and seed). As ground truth we took the filename families with the seven same-photograph pairs of originals merged, and counted the test images whose source photograph also had an image in the development folds, and the development images whose photograph had an image in another fold. Rerun on our local machine, the split at 8 bits did not reproduce the main experiment's test set exactly (\res{thr-names-8}{n_test_photos} test photographs against \res{data}{n_test_images}), probably because of differences in library versions or image decoding, so we also scored the main experiment's actual split. To check the cross-validation results, we rescored each fold without the photograph whose two versions sit in different development folds.

\subsection*{Ensembling and model selection}
For each architecture, we averaged the softmax outputs of its five fold models to get one test prediction. We ranked the architectures by mean validation macro-F1 across folds, reported the top-ranked one as the best single model, and formed the ensemble from the top three, again by averaging probabilities. The test set played no part in either choice. For the hybrid with a foundation model, we fitted the DINOv2 and BiomedCLIP probes described above once per development fold, on all images of the other four folds, chose $C$ by log-loss on the fold's validation originals, and averaged the five probes' test probabilities. The hybrid is the mean of the ensemble's and the probe's probabilities, a 1:1 weighting fixed in advance. We compared it with the ensemble by an exact McNemar test.

\subsection*{Monte Carlo dropout and uncertainty}
At inference, we kept the dropout layers active while batch normalisation and augmentation stayed in inference mode, and sampled each fold model $T=\res{data}{mc_samples}$ times\cite{gal2016dropout}. Pooling the samples over fold models (and over ensemble members) gave a predictive distribution $\bar p$. From it we computed the predictive entropy $H[\bar p]$ and the mutual information $H[\bar p] - \frac{1}{S}\sum_{s=1}^{S} H[p_s]$, where $p_1,\dots,p_S$ are the $S$ pooled samples ($T$ per fold model), which is the epistemic part of the uncertainty\cite{kendall2017}. We measured calibration by expected calibration error (15 equal-width confidence bins)\cite{guo2017calibration}, negative log-likelihood and the multi-class Brier score, and error detection by the AUROC of each uncertainty score for separating misclassified from correctly classified test photographs. For referral, we sorted the test photographs by uncertainty and recomputed accuracy on the photographs kept as the most uncertain 0--30\% were removed\cite{leibig2017} (rounded to whole photographs: 5, 9 and 14 of the 45 at 10, 20 and 30\%), ranking either the MC-dropout prediction by its predictive entropy or the deterministic prediction by its softmax entropy. Confidence intervals for the calibration and error-detection metrics, and for the paired differences between MC-dropout and deterministic predictions, come from the same group bootstrap as the accuracy intervals.

\subsection*{Metrics and statistics}
We report accuracy, balanced accuracy, macro-F1, Matthews correlation coefficient\cite{chicco2020mcc} and macro one-vs-rest AUC. Weighted-F1 and Cohen's $\kappa$ are in the released results. Test-set confidence intervals are 95\% percentile intervals from 2{,}000 bootstrap resamples of \emph{groups}, not images\cite{efron1993}. For cross-validation comparisons we used the Friedman test on per-fold validation macro-F1, with mean ranks and the Nemenyi critical difference ($\alpha=0.05$)\cite{demsar2006}. With only five folds, these tests have limited power. Pairwise comparisons on the test set used exact McNemar tests on per-photograph correctness\cite{dietterich1998}. We report unadjusted and Holm-corrected $p$ values over all \res{summary}{n_pairs} pairs\cite{holm1979}. Reporting follows the TRIPOD+AI checklist where it applies\cite{collins2024tripod}.

\subsection*{Review of published results}
On 23 November 2026 we searched OpenAlex and Semantic Scholar for works that cite the dataset's DOI or the dataset creators' own study\cite{badhon2025}, and searched the web for works that name all five classes together. The searches and the extraction of study details were assisted by an AI tool (see Use of AI-assisted tools below). We included studies that train a classifier on this dataset and report its accuracy. We identified eleven candidate studies. We excluded two preprints on SSRN whose full text and abstract we could not open, so their methods and results could not be checked, and one study that classified only two of the five classes, which left eight. We read six of them in full. The other two are paywalled conference papers, which we could read in abstract only (Table~\ref{tab:published}). For each study we recorded the number of images used, the split as described and the headline accuracy. We counted a split as image-level only when the text describes dividing images without grouping them, and as not described when the text gives no split. Vision--language models that use the dataset only as a zero-shot benchmark were listed separately.

\subsection*{Use of AI-assisted tools}
\label{sec:ai-tools}
An AI assistant (Claude Opus 5.5 and Claude Sonnet 5.5, Anthropic, used through the Claude Code command-line tool) was used under the authors' direction in four parts of this study. (i) Code: it helped write and test the analysis code, including data loading, duplicate grouping, model training and evaluation, statistical tests and the figure scripts. Every number, table and figure in this paper is produced by running the released code on the released splits. (ii) Dataset audit: it helped inspect the dataset for duplicate images and propose the filename and perceptual-hash grouping rules (Dataset and splits). The groups were checked against the filenames, with the SSCD copy-detection model, and by viewing montages of the matched images. (iii) Review of published results: it helped search for studies that use the dataset and extract the number of images, the split and the headline accuracy from each. Each extracted item was checked a second time against the full text or abstract, and each reference against its DOI, publisher or arXiv record; the authors reviewed these checks and the final table. (iv) Writing: it helped draft and edit the text of this manuscript. The assistant did not supply data, labels or images, and no model, threshold or hyperparameter was chosen on the test set. The authors take full responsibility for the content.

\section*{Funding}
The authors received no specific funding for this work.

\section*{Competing interests}
The authors have declared that no competing interests exist.

\section*{Data availability}
The dataset is publicly available from Mendeley Data (\url{https://doi.org/10.17632/3hckgznc67.1}). The split we used lists every image with its duplicate group, partition, original/copy flag and perceptual hash. It is archived on Zenodo together with every model's validation and test predictions and the aggregated results; the splits, per-run summaries and predictions of the split-inflation, graded-leakage and fine-tuning experiments; the duplicate-detector benchmark; the image features, nearest-neighbour, threshold, hybrid and Grad-CAM analyses; and a snapshot of the code (\url{https://doi.org/10.5281/zenodo.25227455}). The code, the Kaggle notebook that produced the results and the scripts that generate every table and figure are at \url{https://github.com/farzanasupti/skin-disease-classification}.

\section*{Acknowledgments}
We thank the co-authors of the earlier study for their contributions to that work.

\bibliography{references}

\clearpage
\appendix
\section*{Appendix: supplementary tables}
\setcounter{table}{0}\renewcommand{\thetable}{\Alph{table}}
\begin{table}[ht]
\centering
\small
\caption{Pairwise exact McNemar tests on held-out test predictions: unadjusted p and Holm-corrected p over all 36 pairs.}\label{tab:mcnemar}
\begin{tabular}{llrrrr}
\toprule
Model A & Model B & A only correct & B only correct & p & p (Holm) \\
\midrule
ResNet50 & EfficientNetB0 & 1 & 2 & 1.000 & 1.000 \\
ResNet50 & DenseNet121 & 4 & 3 & 1.000 & 1.000 \\
ResNet50 & VGG16 & 4 & 1 & 0.375 & 1.000 \\
ResNet50 & MobileNetV2 & 5 & 2 & 0.453 & 1.000 \\
ResNet50 & CustomCNN & 3 & 3 & 1.000 & 1.000 \\
ResNet50 & Xception & 8 & 3 & 0.227 & 1.000 \\
ResNet50 & InceptionV3 & 9 & 4 & 0.267 & 1.000 \\
ResNet50 & Ensemble & 2 & 3 & 1.000 & 1.000 \\
EfficientNetB0 & DenseNet121 & 3 & 1 & 0.625 & 1.000 \\
EfficientNetB0 & VGG16 & 5 & 1 & 0.219 & 1.000 \\
EfficientNetB0 & MobileNetV2 & 4 & 0 & 0.125 & 1.000 \\
EfficientNetB0 & CustomCNN & 3 & 2 & 1.000 & 1.000 \\
EfficientNetB0 & Xception & 7 & 1 & 0.070 & 1.000 \\
EfficientNetB0 & InceptionV3 & 8 & 2 & 0.109 & 1.000 \\
EfficientNetB0 & Ensemble & 1 & 1 & 1.000 & 1.000 \\
DenseNet121 & VGG16 & 3 & 1 & 0.625 & 1.000 \\
DenseNet121 & MobileNetV2 & 3 & 1 & 0.625 & 1.000 \\
DenseNet121 & CustomCNN & 3 & 4 & 1.000 & 1.000 \\
DenseNet121 & Xception & 5 & 1 & 0.219 & 1.000 \\
DenseNet121 & InceptionV3 & 6 & 2 & 0.289 & 1.000 \\
DenseNet121 & Ensemble & 0 & 2 & 0.500 & 1.000 \\
VGG16 & MobileNetV2 & 2 & 2 & 1.000 & 1.000 \\
VGG16 & CustomCNN & 2 & 5 & 0.453 & 1.000 \\
VGG16 & Xception & 5 & 3 & 0.727 & 1.000 \\
VGG16 & InceptionV3 & 5 & 3 & 0.727 & 1.000 \\
VGG16 & Ensemble & 0 & 4 & 0.125 & 1.000 \\
MobileNetV2 & CustomCNN & 3 & 6 & 0.508 & 1.000 \\
MobileNetV2 & Xception & 4 & 2 & 0.688 & 1.000 \\
MobileNetV2 & InceptionV3 & 4 & 2 & 0.688 & 1.000 \\
MobileNetV2 & Ensemble & 0 & 4 & 0.125 & 1.000 \\
CustomCNN & Xception & 6 & 1 & 0.125 & 1.000 \\
CustomCNN & InceptionV3 & 8 & 3 & 0.227 & 1.000 \\
CustomCNN & Ensemble & 2 & 3 & 1.000 & 1.000 \\
Xception & InceptionV3 & 5 & 5 & 1.000 & 1.000 \\
Xception & Ensemble & 0 & 6 & 0.031 & 1.000 \\
InceptionV3 & Ensemble & 1 & 7 & 0.070 & 1.000 \\
\bottomrule
\end{tabular}
\end{table}

\begin{table}[ht]
\centering
\small
\caption{Per-class held-out test performance of ResNet50.}\label{tab:perclass-ResNet50}
\begin{tabular}{lcccr}
\toprule
Class & Precision (\%) & Recall (\%) & F1 (\%) & Support \\
\midrule
Nail psoriasis & 100.0 & 100.0 & 100.0 & 12 \\
SJS-TEN & 86.7 & 86.7 & 86.7 & 15 \\
Vitiligo & 87.5 & 70.0 & 77.8 & 10 \\
Acne & 62.5 & 100.0 & 76.9 & 5 \\
Hyperpigmentation & 100.0 & 66.7 & 80.0 & 3 \\
\bottomrule
\end{tabular}
\end{table}

\begin{table}[ht]
\centering
\small
\caption{Calibration on the held-out test set with 95\% group-bootstrap confidence intervals. ECE: expected calibration error (15 equal-width bins); Brier: multi-class Brier score; NLL: negative log-likelihood. det.: deterministic; MC: Monte Carlo dropout.}\label{tab:calibration-ci}
\begin{tabular}{lcccccc}
\toprule
Model & ECE det. (\%) & ECE MC (\%) & Brier det. & Brier MC & NLL det. & NLL MC \\
\midrule
ResNet50 & 14.5 [7.1, 24.1] & 9.4 [5.4, 20.3] & 0.231 [0.087, 0.407] & 0.220 [0.092, 0.382] & 0.598 [0.160, 1.194] & 0.439 [0.167, 0.794] \\
EfficientNetB0 & 8.2 [5.1, 18.5] & 6.0 [5.7, 18.1] & 0.226 [0.104, 0.384] & 0.228 [0.112, 0.376] & 0.466 [0.211, 0.803] & 0.454 [0.231, 0.747] \\
DenseNet121 & 14.5 [8.7, 26.2] & 10.2 [6.1, 22.4] & 0.268 [0.120, 0.447] & 0.249 [0.119, 0.406] & 0.508 [0.223, 0.861] & 0.453 [0.231, 0.734] \\
VGG16 & 8.3 [5.7, 19.0] & 14.8 [9.5, 22.6] & 0.229 [0.106, 0.375] & 0.221 [0.109, 0.357] & 0.459 [0.194, 0.786] & 0.411 [0.213, 0.659] \\
MobileNetV2 & 21.1 [13.3, 32.7] & 18.1 [12.8, 30.9] & 0.364 [0.200, 0.564] & 0.359 [0.202, 0.552] & 0.751 [0.408, 1.195] & 0.712 [0.403, 1.111] \\
CustomCNN & 14.9 [10.6, 25.6] & 11.5 [9.4, 23.5] & 0.249 [0.124, 0.396] & 0.250 [0.126, 0.395] & 0.529 [0.270, 0.852] & 0.526 [0.272, 0.845] \\
Xception & 13.6 [10.1, 29.3] & 13.1 [9.4, 27.3] & 0.385 [0.227, 0.570] & 0.364 [0.222, 0.528] & 0.657 [0.401, 0.959] & 0.611 [0.395, 0.867] \\
InceptionV3 & 11.3 [9.8, 26.3] & 17.4 [11.5, 28.7] & 0.347 [0.216, 0.503] & 0.340 [0.226, 0.474] & 0.587 [0.373, 0.849] & 0.590 [0.408, 0.808] \\
Ensemble & 10.3 [6.7, 19.6] & 11.4 [7.5, 20.3] & 0.197 [0.088, 0.332] & 0.193 [0.093, 0.317] & 0.396 [0.178, 0.683] & 0.384 [0.193, 0.631] \\
\bottomrule
\end{tabular}
\end{table}

\begin{table}[ht]
\centering
\small
\caption{Error detection on the held-out test set: AUROC of each uncertainty score for separating misclassified from correctly classified photographs, with 95\% group-bootstrap confidence intervals, and accuracy on the cases kept after referring the 20\% most uncertain, ranked by softmax entropy (det.) or MC-dropout predictive entropy (MC).}\label{tab:errdetect-ci}
\begin{tabular}{lccccc}
\toprule
Model & Softmax entropy (det.) & Predictive entropy (MC) & Mutual information (MC) & Acc. @20\% det. & Acc. @20\% MC \\
\midrule
ResNet50 & 0.791 [0.581, 0.951] & 0.861 [0.710, 0.980] & 0.816 [0.665, 0.939] & 91.7 & 91.7 \\
EfficientNetB0 & 0.780 [0.628, 0.909] & 0.791 [0.643, 0.913] & 0.795 [0.628, 0.940] & 91.7 & 88.9 \\
DenseNet121 & 0.801 [0.668, 0.915] & 0.805 [0.673, 0.922] & 0.812 [0.658, 0.940] & 88.9 & 88.9 \\
VGG16 & 0.944 [0.850, 1.000] & 0.943 [0.835, 1.000] & 0.919 [0.811, 0.991] & 94.4 & 94.4 \\
MobileNetV2 & 0.657 [0.494, 0.814] & 0.648 [0.484, 0.803] & 0.688 [0.528, 0.833] & 77.8 & 77.8 \\
CustomCNN & 0.701 [0.405, 0.939] & 0.697 [0.405, 0.939] & 0.675 [0.430, 0.886] & 91.7 & 91.7 \\
Xception & 0.703 [0.531, 0.846] & 0.727 [0.568, 0.864] & 0.757 [0.608, 0.889] & 75.0 & 75.0 \\
InceptionV3 & 0.773 [0.627, 0.897] & 0.743 [0.591, 0.877] & 0.695 [0.500, 0.862] & 80.6 & 80.6 \\
Ensemble & 0.855 [0.721, 0.955] & 0.835 [0.703, 0.939] & 0.865 [0.722, 0.976] & 94.4 & 91.7 \\
\bottomrule
\end{tabular}
\end{table}

\begin{table}[!ht]
\centering
\caption{\textbf{Could a duplicate detector have found the copies?} The filenames give the true photograph of every image, so each detector can be scored against them. Pairs: average precision (AP) and ROC AUC for telling pairs from the same photograph from all other pairs. Top-1: share of crops and of superpixel renderings whose own original is the detector's nearest image. Grouping: union--find groups at the threshold giving 99\% pair precision (chosen with the true labels, so a best case), as a splitting pipeline would form them; share of photographs kept whole, and share of a one-seventh grouped test split whose photograph also has an image in training.}
\label{tab:dedup}
\small
\begin{tabular}{lrrrrrr}
\hline
& \multicolumn{2}{c}{\textbf{Pairs}} & \multicolumn{2}{c}{\textbf{Top-1 (\%)}} & \multicolumn{2}{c}{\textbf{Grouping (\%)}} \\
\textbf{Detector} & \textbf{AP} & \textbf{AUC} & \textbf{Crops} & \textbf{Superpixels} & \textbf{Kept whole} & \textbf{Test leaked} \\
\hline
dHash & 0.12 & 0.68 & 20.4 & 2.9 & 0.0 & 100.0 \\
pHash & 0.19 & 0.67 & 20.1 & 7.9 & 0.0 & 100.0 \\
dHash + pHash$^a$ & 0.20 & 0.68 & 20.1 & 11.6 & 0.0 & 100.0 \\
ResNet50 (ImageNet) & 0.22 & 0.87 & 58.7 & 0.3 & 0.0 & 100.0 \\
DINOv2 ViT-S/14 & 0.34 & 0.93 & 78.1 & 3.0 & 0.0 & 100.0 \\
SSCD (copy detection) & 0.45 & 0.95 & 94.8 & 3.6 & 0.0 & 100.0 \\
\hline
\end{tabular}
\begin{flushleft}
$^a$ The rule of the main pipeline's hash links (both hashes agree).
\end{flushleft}
\end{table}

\begin{table}[!ht]
\centering
\caption{\textbf{Accuracy at graded levels of leakage.} Photograph-level splits in which a share of the internal-test photographs (Leaked) have 70\% of their augmented copies moved into training; their original images stay in the test set. Internal test, leaked and clean: original images only. Unseen: the original photographs of the main experiment's test set. Gap: internal test minus unseen. Mean $\pm$ SD over three seeds (leaked and clean: mean), in \%.}
\label{tab:leakage}
\small
\begin{tabular}{lrrrrrr}
\hline
\textbf{Model} & \textbf{Leaked (\%)} & \textbf{Internal test} & \textbf{Leaked} & \textbf{Clean} & \textbf{Unseen} & \textbf{Gap} \\
\hline
DINOv2 probe & 0 & 94.4 $\pm$ 1.4 & -- & 94.4 & 92.6 $\pm$ 1.3 & 1.9 $\pm$ 0.1 \\
 & 25 & 95.2 $\pm$ 4.1 & 100.0 & 93.6 & 91.9 $\pm$ 1.3 & 3.4 $\pm$ 3.7 \\
 & 50 & 94.4 $\pm$ 3.6 & 100.0 & 88.0 & 92.6 $\pm$ 1.3 & 1.9 $\pm$ 2.5 \\
 & 75 & 97.6 $\pm$ 4.1 & 100.0 & 90.0 & 91.9 $\pm$ 2.6 & 5.8 $\pm$ 1.6 \\
 & 100 & 99.2 $\pm$ 1.4 & 99.2 & -- & 92.6 $\pm$ 1.3 & 6.6 $\pm$ 0.1 \\
\hline
BiomedCLIP probe & 0 & 91.3 $\pm$ 2.7 & -- & 91.3 & 88.9 $\pm$ 2.2 & 2.4 $\pm$ 3.5 \\
 & 25 & 94.4 $\pm$ 1.4 & 97.6 & 93.5 & 88.9 $\pm$ 2.2 & 5.6 $\pm$ 2.6 \\
 & 50 & 94.4 $\pm$ 1.4 & 98.2 & 89.8 & 88.1 $\pm$ 2.6 & 6.3 $\pm$ 2.2 \\
 & 75 & 96.8 $\pm$ 1.4 & 99.0 & 90.0 & 88.9 $\pm$ 2.2 & 7.9 $\pm$ 3.5 \\
 & 100 & 98.4 $\pm$ 1.4 & 98.4 & -- & 88.9 $\pm$ 2.2 & 9.5 $\pm$ 1.2 \\
\hline
EfficientNetB0 & 0 & 84.1 $\pm$ 5.0 & -- & 84.1 & 86.7 $\pm$ 2.2 & -2.5 $\pm$ 2.9 \\
 & 25 & 84.9 $\pm$ 9.9 & 96.7 & 80.8 & 81.5 $\pm$ 6.4 & 3.4 $\pm$ 10.2 \\
 & 50 & 86.5 $\pm$ 3.6 & 95.0 & 76.7 & 77.8 $\pm$ 5.9 & 8.7 $\pm$ 6.9 \\
 & 75 & 92.1 $\pm$ 7.7 & 94.8 & 83.3 & 82.2 $\pm$ 3.8 & 9.8 $\pm$ 7.2 \\
 & 100 & 100.0 $\pm$ 0.0 & 100.0 & -- & 88.1 $\pm$ 2.6 & 11.9 $\pm$ 2.6 \\
\hline
ResNet50 & 0 & 82.5 $\pm$ 6.0 & -- & 82.5 & 84.4 $\pm$ 4.4 & -1.9 $\pm$ 10.4 \\
 & 25 & 85.7 $\pm$ 4.1 & 96.7 & 81.7 & 86.7 $\pm$ 2.2 & -1.0 $\pm$ 6.1 \\
 & 50 & 89.7 $\pm$ 3.6 & 98.2 & 79.9 & 86.7 $\pm$ 2.2 & 3.0 $\pm$ 5.4 \\
 & 75 & 96.0 $\pm$ 3.6 & 96.9 & 93.3 & 84.4 $\pm$ 2.2 & 11.6 $\pm$ 5.8 \\
 & 100 & 96.8 $\pm$ 3.6 & 96.8 & -- & 85.2 $\pm$ 1.3 & 11.6 $\pm$ 3.6 \\
\hline
\end{tabular}
\end{table}

\begin{table}[!ht]
\centering
\caption{\textbf{Sensitivity of the grouping to the hash threshold.} The data regrouped at each threshold (bits out of 64; both hashes must agree), with and without filename links, and split again as in the main experiment. Mixed: groups holding more than one class. Same-photo pairs: of the seven pairs of originals that are one photograph saved under two names, those put in one group. Test in dev: test images whose source photograph also has an image in the development folds. Dev across folds: the same between development folds. Source photographs are the filename families with the seven pairs merged. The last row scores the main experiment's actual split.}
\label{tab:threshold}
\small
\begin{tabular}{llrrrcrr}
\hline
& \textbf{Threshold} & & \textbf{Largest} & & \textbf{Same-photo} & \textbf{Test in} & \textbf{Dev across} \\
\textbf{Grouping} & \textbf{(bits)} & \textbf{Groups} & \textbf{group} & \textbf{Mixed} & \textbf{pairs} & \textbf{dev (\%)} & \textbf{folds (\%)} \\
\hline
Filenames + hashes & filenames only & 341 & 28 & 0 & 0/7 & 2.0 & 3.1 \\
Filenames + hashes & 0 & 340 & 56 & 0 & 1/7 & 4.1 & 2.1 \\
Filenames + hashes & 2 & 338 & 84 & 0 & 4/7 & 0.0 & 2.1 \\
Filenames + hashes & 4 & 336 & 84 & 0 & 6/7 & 2.0 & 0.0 \\
Filenames + hashes & 6 & 334 & 84 & 0 & 6/7 & 2.0 & 0.0 \\
Filenames + hashes & 8 & 323 & 140 & 1 & 6/7 & 0.0 & 0.0 \\
Filenames + hashes & 10 & 296 & 868 & 3 & 7/7 & 0.0 & 0.0 \\
Filenames + hashes & 12 & 201 & 3{,}304 & 7 & 7/7 & 0.0 & 0.0 \\
Filenames + hashes & 16 & 1 & 9{,}548 & 1 & 7/7 & \multicolumn{2}{c}{no split possible} \\
\hline
Hashes only & 0 & 7{,}068 & 14 & 0 & 1/7 & 100.0 & 100.0 \\
Hashes only & 2 & 6{,}626 & 16 & 0 & 1/7 & 100.0 & 100.0 \\
Hashes only & 4 & 6{,}239 & 21 & 0 & 5/7 & 100.0 & 100.0 \\
Hashes only & 6 & 5{,}823 & 26 & 0 & 6/7 & 100.0 & 100.0 \\
Hashes only & 8 & 5{,}381 & 28 & 1 & 6/7 & 100.0 & 100.0 \\
Hashes only & 10 & 4{,}932 & 31 & 9 & 6/7 & 100.0 & 100.0 \\
Hashes only & 12 & 4{,}378 & 317 & 45 & 7/7 & 100.0 & 100.0 \\
Hashes only & 16 & 1{,}611 & 6{,}580 & 46 & 7/7 & 97.0 & 99.0 \\
\hline
Main experiment's split & 8 & 323 & 140 & 1 & 6/7 & 0.0 & 0.7 \\
\hline
\end{tabular}
\end{table}

\begin{table}[!ht]
\centering
\caption{\textbf{Adding a foundation-model probe to the ensemble.} Held-out test set, original photographs. Probe: logistic regression on frozen features, fitted on each development fold's training data and averaged over the five folds. Ensemble + probe: the two averaged 1:1, fixed in advance. 95\% CIs from the group bootstrap. $p$: exact McNemar test against the ensemble, unadjusted.}
\label{tab:hybrid}
\small
\begin{tabular}{lrrrrrr}
\hline
\textbf{Model} & \textbf{Correct} & \textbf{Accuracy (95\% CI)} & \textbf{Macro-F1} & \textbf{NLL} & \textbf{Brier} & $p$ \\
\hline
Ensemble & 40/45 & 88.9 (80.0--97.8) & 89.2 & 0.396 & 0.197 & -- \\
DINOv2 probe & 41/45 & 91.1 (82.2--97.8) & 91.3 & 0.245 & 0.127 & 1.000 \\
Ensemble + DINOv2 probe & 40/45 & 88.9 (79.9--97.8) & 88.3 & 0.273 & 0.133 & 1.000 \\
BiomedCLIP probe & 39/45 & 86.7 (75.6--95.6) & 86.8 & 0.335 & 0.175 & 1.000 \\
Ensemble + BiomedCLIP probe & 40/45 & 88.9 (77.8--97.8) & 88.6 & 0.339 & 0.158 & 1.000 \\
\hline
\end{tabular}
\end{table}

\begin{table}[!ht]
\centering
\caption{\textbf{Frozen against partially fine-tuned backbones in the split-inflation experiment.} Same splits and seeds as Table~2. Frozen: the backbone fixed and only the head trained (for the ViT, the linear probe). Fine-tuned: the top 30\% of backbone layers (ViT: last 4 of 12 blocks) trained after the head. Internal test: original photographs of the split's own internal test. Unseen: the held-out test photographs. Gap: internal test minus unseen. Mean $\pm$ SD over seeds, in \%.}
\label{tab:finetune}
\small
\begin{tabular}{llrrrrrr}
\hline
& & \multicolumn{2}{c}{\textbf{Internal test}} & \multicolumn{2}{c}{\textbf{Unseen}} & \multicolumn{2}{c}{\textbf{Gap}} \\
\textbf{Split} & \textbf{Model} & \textbf{Frozen} & \textbf{Fine-tuned} & \textbf{Frozen} & \textbf{Fine-tuned} & \textbf{Frozen} & \textbf{Fine-tuned} \\
\hline
By image & EfficientNetB0 & 98.6 $\pm$ 1.2 & 100.0 $\pm$ 0.0 & 88.1 $\pm$ 1.3 & 91.1 $\pm$ 0.0 & 10.5 $\pm$ 2.5 & 8.9 $\pm$ 0.0 \\
By image & ResNet50 & 100.0 $\pm$ 0.0 & 100.0 $\pm$ 0.0 & 85.9 $\pm$ 2.6 & 90.4 $\pm$ 3.4 & 14.1 $\pm$ 2.6 & 9.6 $\pm$ 3.4 \\
By image & DINOv2 ViT-S/14$^a$ & 100.0 $\pm$ 0.0 & 100.0 $\pm$ 0.0 & 93.3 $\pm$ 2.2 & 93.3 $\pm$ 2.2 & 6.7 $\pm$ 2.2 & 6.7 $\pm$ 2.2 \\
\hline
Source-photograph groups & EfficientNetB0 & 84.1 $\pm$ 5.0 & 84.1 $\pm$ 7.3 & 86.7 $\pm$ 2.2 & 88.1 $\pm$ 1.3 & $-$2.5 $\pm$ 2.9 & $-$4.0 $\pm$ 6.1 \\
Source-photograph groups & ResNet50 & 82.5 $\pm$ 6.0 & 87.3 $\pm$ 2.7 & 84.4 $\pm$ 4.4 & 87.4 $\pm$ 2.6 & $-$1.9 $\pm$ 10.4 & $-$0.1 $\pm$ 2.7 \\
Source-photograph groups & DINOv2 ViT-S/14$^a$ & 94.4 $\pm$ 1.4 & 98.4 $\pm$ 1.4 & 92.6 $\pm$ 1.3 & 91.9 $\pm$ 5.1 & 1.9 $\pm$ 0.1 & 6.6 $\pm$ 3.8 \\
\hline
\end{tabular}
\begin{flushleft}
$^a$ Images at 224 pixels; the CNNs at 128 pixels, as in the main experiment.
\end{flushleft}
\end{table}

\clearpage
\section*{Appendix: supplementary figures}
\begin{figure}[!ht]\centering\includegraphics[width=0.62\linewidth]{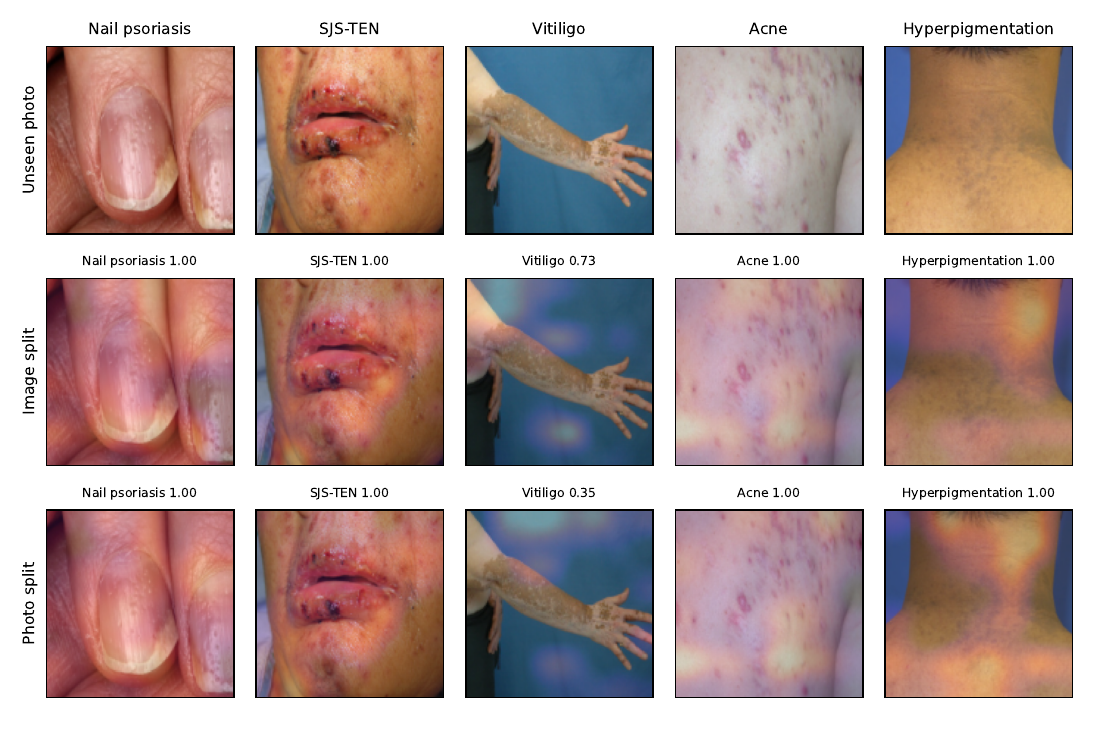}\caption*{\textbf{Appendix Fig 1. Grad-CAM of ResNet50 trained on an image-level and on a photograph-level split.} One unseen test photograph per class, drawn at random. Top row: the image as the network saw it ($128\times128$ pixels). Middle and bottom rows: Grad-CAM of each model's predicted class, overlaid, with the prediction and its probability.}\end{figure}
\begin{figure}[!ht]\centering\includegraphics[width=\linewidth]{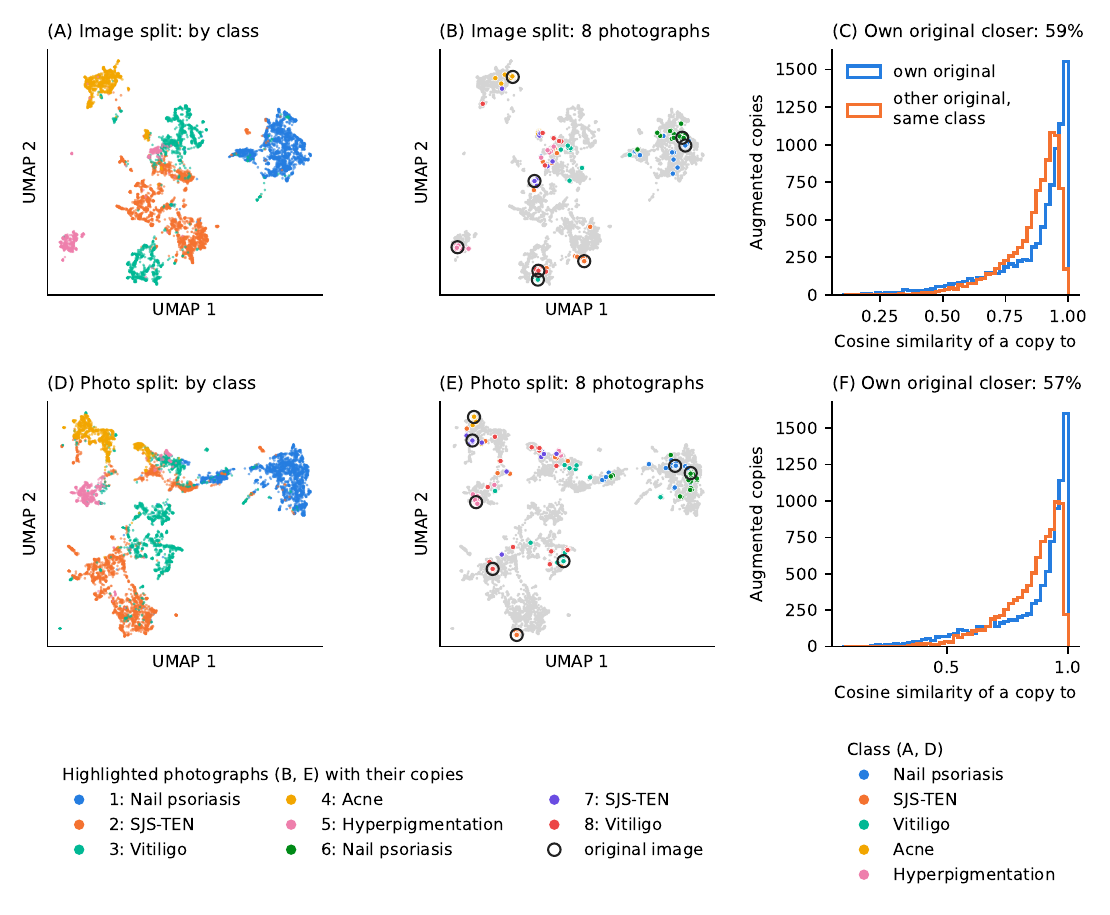}\caption*{\textbf{Appendix Fig 2. Learned features of ResNet50 trained on an image-level (top) and a photograph-level split (bottom).} Activations of the last hidden layer for all \res{data}{n_images} images; panels as in Fig~\ref{fig:feature_map}.}\end{figure}

\end{document}